\documentclass[12pt]{report}

\usepackage[
  letterpaper,
  left=1.5in,
  right=1in,
  top=1in,
  bottom=1in
]{geometry}

\usepackage[T1]{fontenc}
\usepackage[utf8]{inputenc}
\usepackage{newtxtext,newtxmath}
\usepackage{natbib}
\renewcommand\cite{\citep}
\usepackage{setspace}
\usepackage{graphicx}
\usepackage{etoolbox}
\usepackage{booktabs}
\usepackage{amsmath}
\usepackage{microtype}
\usepackage{url}
\usepackage{enumitem}
\usepackage[table,dvipsnames]{xcolor}
\usepackage{hyperref}
\usepackage{multirow}
\usepackage{arydshln}
\usepackage{caption}
\usepackage{subcaption}
\usepackage{floatrow}
\usepackage{listings}
\usepackage[most]{tcolorbox}

\ifdefined\pdftexversion
\fi

\usepackage{soul}
\usepackage{pifont}
\usepackage{import}
\usepackage{titletoc}

\usepackage{titlesec}
\titleformat{\chapter}[display]
  {\normalfont\bfseries\Large}
  {Chapter \thechapter}
  {0.5em}
  {\Large}

\AtBeginEnvironment{table}{\singlespacing}
\AtBeginEnvironment{table*}{\singlespacing}
\AtBeginEnvironment{figure}{\singlespacing}
\AtBeginEnvironment{figure*}{\singlespacing}

\newsavebox{\thesisgraphicbox}
\newsavebox{\thesistablebox}
\newcommand{\thesisfloatheight}{0.78\textheight}
\newcommand{\thesisfitbox}[1]{%
  \ifdim\wd#1>\linewidth
    \sbox{#1}{\resizebox{\linewidth}{!}{\usebox{#1}}}%
  \fi
  \ifdim\dimexpr\ht#1+\dp#1\relax>\thesisfloatheight
    \sbox{#1}{\resizebox*{!}{\thesisfloatheight}{\usebox{#1}}}%
  \fi
  \usebox{#1}%
}
\newenvironment{thesisfittable}[1][0.78]
  {\def\thesisfloatheight{#1\textheight}\singlespacing\begin{lrbox}{\thesistablebox}}
  {\end{lrbox}\thesisfitbox{\thesistablebox}}

\let\thesisoriginalincludegraphics\includegraphics
\renewcommand{\includegraphics}[2][]{%
  \begingroup
  \sbox{\thesisgraphicbox}{\thesisoriginalincludegraphics[#1]{#2}}%
  \thesisfitbox{\thesisgraphicbox}%
  \endgroup
}

\newsavebox{\thesisuncroppedgraphic}
\newcommand{\thesisgraphicpanel}[6][\linewidth]{%
  \begingroup
  \sbox{\thesisuncroppedgraphic}{\thesisoriginalincludegraphics{#6}}%
  \edef\thesispaneloptions{width=#1,clip,trim={%
    \the\dimexpr#2\wd\thesisuncroppedgraphic\relax\space
    \the\dimexpr#3\ht\thesisuncroppedgraphic\relax\space
    \the\dimexpr#4\wd\thesisuncroppedgraphic\relax\space
    \the\dimexpr#5\ht\thesisuncroppedgraphic\relax}}%
  \expandafter\includegraphics\expandafter[\thesispaneloptions]{#6}%
  \endgroup
}

\newenvironment{thesisdisplay}[1]
  {\par\addvspace{\intextsep}\noindent
   \begin{minipage}{\linewidth}\centering\captionsetup{type=#1}}
  {\end{minipage}\par\addvspace{\intextsep}}

\hypersetup{
  colorlinks=true,
  allcolors=black
}

\newcommand{\cmark}{\ding{51}}
\newcommand{\xmark}{\ding{55}}
\definecolor{ForestGreen}{RGB}{20,150,20}

\definecolor{LightGray}{gray}{0.96}
\definecolor{HeaderGray}{gray}{0.90}
\definecolor{PromptNeutral}{RGB}{248,248,248}
\definecolor{ProtocolStatic}{RGB}{76,120,168}
\definecolor{ProtocolFull}{RGB}{245,133,24}
\definecolor{ProtocolPartial}{RGB}{84,162,75}
\definecolor{ProtocolOracle}{RGB}{178,121,162}

\newcommand{\staticprotocol}{\texorpdfstring{\textcolor{ProtocolStatic}{\textsc{Static}}}{Static}}
\newcommand{\fullprotocol}{\texorpdfstring{\textcolor{ProtocolFull}{\textsc{Full}}}{Full}}
\newcommand{\partialprotocol}{\texorpdfstring{\textcolor{ProtocolPartial}{\textsc{Partial}}}{Partial}}
\newcommand{\oracleprotocol}{\texorpdfstring{\textcolor{ProtocolOracle}{\textsc{None}}}{None}}

\newtcblisting{promptbox}{
    colback=PromptNeutral,
    colframe=black!35,
    boxrule=0.4pt,
    borderline={0.4pt}{0pt}{black!35,dashed},
    arc=2pt,
    left=1.2mm,right=1.2mm,top=1.2mm,bottom=1.2mm,
    breakable,
    enhanced,
    width=\textwidth,
    listing only,
    listing options={
        basicstyle=\ttfamily\footnotesize,
        breaklines=true,
        breakatwhitespace=false,
        columns=fullflexible,
        keepspaces=true,
        showstringspaces=false
    }
}

\newtcblisting{promptboxonecol}{
    colback=PromptNeutral,
    colframe=black!35,
    boxrule=0.4pt,
    borderline={0.4pt}{0pt}{black!35,dashed},
    arc=2pt,
    left=1.2mm,right=1.2mm,top=1.2mm,bottom=1.2mm,
    breakable,
    enhanced,
    width=\linewidth,
    listing only,
    listing options={
        basicstyle=\ttfamily\scriptsize,
        breaklines=true,
        breakatwhitespace=false,
        columns=fullflexible,
        keepspaces=true,
        showstringspaces=false
    }
}

\newtcblisting{staticpromptbox}{
    colback=ProtocolStatic!8,
    colframe=ProtocolStatic!70,
    boxrule=0.5pt,
    arc=3pt,
    left=1.2mm,right=1.2mm,top=1.2mm,bottom=1.2mm,
    breakable,
    enhanced,
    width=\textwidth,
    listing only,
    listing options={
        basicstyle=\ttfamily\footnotesize,
        breaklines=true,
        breakatwhitespace=false,
        columns=fullflexible,
        keepspaces=true,
        showstringspaces=false
    }
}

\newtcblisting{fullpromptbox}{
    colback=ProtocolFull!8,
    colframe=ProtocolFull!70,
    boxrule=0.5pt,
    arc=3pt,
    left=1.2mm,right=1.2mm,top=1.2mm,bottom=1.2mm,
    breakable,
    enhanced,
    width=\textwidth,
    listing only,
    listing options={
        basicstyle=\ttfamily\footnotesize,
        breaklines=true,
        breakatwhitespace=false,
        columns=fullflexible,
        keepspaces=true,
        showstringspaces=false
    }
}

\newtcblisting{partialpromptbox}{
    colback=ProtocolPartial!8,
    colframe=ProtocolPartial!70,
    boxrule=0.5pt,
    arc=3pt,
    left=1.2mm,right=1.2mm,top=1.2mm,bottom=1.2mm,
    breakable,
    enhanced,
    width=\textwidth,
    listing only,
    listing options={
        basicstyle=\ttfamily\footnotesize,
        breaklines=true,
        breakatwhitespace=false,
        columns=fullflexible,
        keepspaces=true,
        showstringspaces=false
    }
}

\newtcblisting{oraclepromptbox}{
    colback=ProtocolOracle!8,
    colframe=ProtocolOracle!70,
    boxrule=0.5pt,
    arc=3pt,
    left=1.2mm,right=1.2mm,top=1.2mm,bottom=1.2mm,
    breakable,
    enhanced,
    width=\textwidth,
    listing only,
    listing options={
        basicstyle=\ttfamily\footnotesize,
        breaklines=true,
        breakatwhitespace=false,
        columns=fullflexible,
        keepspaces=true,
        showstringspaces=false
    }
}

\newcommand{\paperprefix}{}
\newcommand{\setpaperprefix}[1]{\gdef\paperprefix{#1}}
\newcommand{\clearpaperprefix}{\gdef\paperprefix{}}

\makeatletter
\newcommand{\thesis@label}[1]{%
  \edef\thesis@target{\paperprefix#1}%
  \expandafter\thesis@origlabel\expandafter{\thesis@target}%
}
\newcommand{\thesis@ref}[1]{%
  \expandafter\thesis@origref\expandafter{\paperprefix#1}%
}
\newcommand{\thesis@pageref}[1]{%
  \expandafter\thesis@origpageref\expandafter{\paperprefix#1}%
}
\newcommand{\crossref}[1]{\thesis@origref{#1}}
\AtBeginDocument{%
  \let\thesis@origlabel\label
  \let\thesis@origref\ref
  \let\thesis@origpageref\pageref
  \let\label\thesis@label
  \let\ref\thesis@ref
  \let\pageref\thesis@pageref
  \@ifundefined{ltx@label}{}{\let\ltx@label\thesis@label}%
}
\makeatother

\newcommand{\beginchapterappendix}{%
  \clearpage
  \suppressfloats[t]%
  \phantomsection
  \section*{\Large Appendix}%
  \addcontentsline{toc}{section}{\textbf{Appendix}}%
  \setcounter{section}{0}%
  \setcounter{subsection}{0}%
  \setcounter{subsubsection}{0}%
  \renewcommand{\thesection}{\thechapter.\Alph{section}}%
  \renewcommand{\thesubsection}{\thesection.\arabic{subsection}}%
  \renewcommand{\thesubsubsection}{\thesubsection.\arabic{subsubsection}}%
  \renewcommand{\theHsection}{\theHchapter.appendix.\Alph{section}}%
  \renewcommand{\theHsubsection}{\theHsection.\arabic{subsection}}%
  \renewcommand{\theHsubsubsection}{\theHsubsection.\arabic{subsubsection}}%
}

\newcommand{\finishchapterappendix}{%
  \setcounter{section}{0}%
  \setcounter{subsection}{0}%
  \setcounter{subsubsection}{0}%
  \renewcommand{\thesection}{\thechapter.\arabic{section}}%
  \renewcommand{\thesubsection}{\thesection.\arabic{subsection}}%
  \renewcommand{\thesubsubsection}{\thesubsection.\arabic{subsubsection}}%
  \renewcommand{\theHsection}{\theHchapter.\arabic{section}}%
  \renewcommand{\theHsubsection}{\theHsection.\arabic{subsection}}%
  \renewcommand{\theHsubsubsection}{\theHsubsection.\arabic{subsubsection}}%
}

\newcommand{\ThesisTitle}{Human-Centered Evaluation of Large Language Models}
\newcommand{\ThesisSubtitle}{Multi-Problem Reasoning, Writing Competence, and Visual Referential Communication}
\newcommand{\FullDissertationTitle}{\ThesisTitle:\\ \ThesisSubtitle}
\newcommand{\StudentName}{Zhengxiang Wang}
\newcommand{\Degree}{Doctor of Philosophy}
\newcommand{\DegreeProgram}{Linguistics}
\newcommand{\University}{Stony Brook University}
\newcommand{\GraduationMonth}{December}
\newcommand{\GraduationYear}{2026}
\renewcommand{\contentsname}{Table of Contents}

\begin{document}

\newgeometry{margin=1in}
\hypersetup{pageanchor=false}
\begin{titlepage}
    \centering
    \thispdfpagelabel{Title}
    \setlength{\parskip}{\baselineskip}
    \textbf{\FullDissertationTitle}\par
    A Dissertation Presented\par
    by\par
    \textbf{\StudentName}\par
    to\par
    The Graduate School\par
    in Partial Fulfillment of the\par
    Requirements\par
    for the Degree of\par
    \textbf{\Degree}\par
    in\par
    \textbf{\DegreeProgram}\par
    \addvspace{2\baselineskip}
    \University\par
    \addvspace{2\baselineskip}
    \textbf{\GraduationMonth\space\GraduationYear}\par
\end{titlepage}

\thispagestyle{empty}
\thispdfpagelabel{Copyright}
\null
\vfill
\begin{center}
    Copyright by\\
    \StudentName\par
    \vspace{\baselineskip}
    \GraduationYear
\end{center}
\vspace*{0.2in}

\clearpage
\pagenumbering{roman}
\setcounter{page}{2}
\hypersetup{pageanchor=true}
\thispagestyle{plain}
\begingroup
\centering

\textbf{\University}\par
\vspace{\baselineskip}
The Graduate School\par
\vspace{2\baselineskip}
\textbf{\StudentName}\par
\vspace{2\baselineskip}

We, the dissertation committee for the above candidate for the\par
\vspace{\baselineskip}
Doctor of Philosophy degree, hereby recommend\par
\vspace{\baselineskip}
Acceptance of this dissertation.\par
\vspace{2\baselineskip}

{\bfseries
Owen Rambow -- Dissertation Advisor\par
Professor, Department of Linguistics\par
and Institute for Advanced Computational Science\par
\vspace{2\baselineskip}

Jeffrey Heinz -- Chairperson of Defense\par
Professor, Department of Linguistics\par
and Institute for Advanced Computational Science\par
\vspace{2\baselineskip}

Jordan Kodner\par
Assistant Professor, Department of Linguistics\par
\vspace{2\baselineskip}

Niranjan Balasubramanian\par
Associate Professor, Department of Computer Science\par
}
\vspace{3\baselineskip}

This dissertation is accepted by the Graduate School\par
\vspace{2\baselineskip}
Celia Marshik\par
Dean of the Graduate School\par
\endgroup

\clearpage

\phantomsection
\pdfbookmark[0]{Abstract of the Dissertation}{dissertation-abstract}
\begingroup
    \centering
    \setlength{\parskip}{2pt}
    Abstract of the Dissertation\par
    \textbf{\FullDissertationTitle}\par
    by\par
    \textbf{\StudentName}\par
    \textbf{\Degree}\par
    in\par
    \textbf{\DegreeProgram}\par
    \University\par
    \textbf{\GraduationYear}\par
\endgroup
\vspace{\baselineskip}
\begingroup
    \setlength{\baselineskip}{13pt}
    \begingroup
\setlength{\emergencystretch}{1em}
Evaluation is essential to understanding the capabilities and limitations of large language models (LLMs) and their multimodal variants. Yet reliable assessment remains challenging when benchmark success does not reflect the demands of real-world language use and potential data contamination complicates its interpretation. This dissertation advances \emph{human-centered evaluation} by introducing tasks and evaluation frameworks that target everyday yet foundational capabilities in human language use. Six studies are presented in five empirical chapters across three parts.

\textbf{Part I} examines multi-problem reasoning by testing how LLMs handle multiple classification or reasoning problems in a single prompt and how their performance changes under task reformulations. Drawing on 18 existing benchmarks, it varies how problems are combined and how answers must be returned. Models can often handle multiple problems from a single source with little accuracy loss. For classification, batching also reduces input and output tokens per problem, used as a proxy for inference cost. Combining classification with index selection or mixing reasoning problems from different sources exposes limitations largely invisible under one-problem-at-a-time evaluation.

\textbf{Part II} evaluates writing competence through two studies. The first examines LLM-generated scores and feedback for L2 graduate-level literature reviews and introduces a problem-focused framework for analyzing the writing problems identified in feedback comments. We find that LLMs can provide reasonably good and generally reliable assessments across multiple criteria. The second study examines whether LLMs can imitate an everyday author's implicit writing style given a content summary and a few samples of the author's writing. Providing these samples improves stylistic fidelity, but models still struggle to reproduce individual writing styles, particularly in blog and forum posts.

\textbf{Part III} examines visual referential communication, evaluating large vision-language models (LVLMs) as ``overhearers'' of spontaneous human referential exchanges and as active participants. Models show no consistent benefit from additional overheard dialogue as human partners establish common ground. Active clarification can improve grounding when an initial description is available, but proactive question-driven grounding remains difficult under a protocol with restricted answers.

Across these three parts, this dissertation contributes (i) task formulations, benchmarks, and corpora motivated by human language use, (ii) scalable and interpretable evaluation frameworks tailored to each setting, and (iii) comparative evidence of model capabilities and limitations across diverse tasks and conditions. Together, these contributions broaden LLM evaluation to everyday yet foundational language activities, revealing capabilities and limitations that conventional benchmark scores leave unexplored.
\endgroup
\par
\endgroup

\clearpage
\pdfbookmark[0]{\contentsname}{dissertation-contents}
\tableofcontents

\clearpage
\phantomsection
\addcontentsline{toc}{chapter}{List of Figures}
\listoffigures

\clearpage
\phantomsection
\addcontentsline{toc}{chapter}{List of Tables}
\listoftables

\chapter*{Acknowledgements}
\addcontentsline{toc}{chapter}{Acknowledgements}
Coming from the humanities and social sciences, I never imagined that I would one day find myself doing research in computational linguistics and artificial intelligence. I had never taken a single math course in college, and until 2020, I didn’t even know how to code. I feel fortunate to have witnessed the AI revolution firsthand during my PhD, often a few steps behind. ChatGPT was there for over 90 percent of my doctoral journey, evolving from GPT-3.5 to GPT-6.3 while my coding and writing skills somehow went from 6.3 to 3.5. It was my greatest source of nonhuman support. Back in college, writing was one of my strengths, and I even won a few creative writing awards. These acknowledgements are my attempt at a comeback, this time with more than a little help from ChatGPT. If the writing falls short, I blame ChatGPT, though it would probably blame me for poor prompting.

Of course, I couldn’t have done this PhD without a great deal of human support. For me, that began with Owen Rambow, the person I already hoped would be my advisor when I applied to Stony Brook. As soon as he heard I had been admitted, he arranged a late-night Zoom call to persuade me to come. He probably had less persuading to do than he thought. Over the years, Owen guided me patiently and gave me room to follow my curiosity, both in academia and in industry. It takes a generous advisor to say yes to five internships. I’m grateful for his trust and for the freedom he gave me to find my own direction as a researcher.

I thank Jeffrey Heinz, Jordan Kodner, and Niranjan Balasubramanian for serving on my dissertation committee and for the time and care they devoted to my dissertation and defense. Jeff’s course on learnability sparked my interest in explainability in AI, and what he taught me about designing controlled experiments carried over into my research on large language models. I’m especially grateful to have had him as my co-advisor for a year. I loved taking Jordan’s class and seeing how he could find a fresh angle on a familiar question. He helped shape three of my papers and was the only faculty member who saw me through both my qualifying papers and my dissertation defense. It meant a lot to have him there each time. I got to know Niranjan through the NLP reading group he organized with Andrew Schwartz and was delighted to have him on my committee.

Before coming to Stony Brook, I spent a year working as a research assistant with Veronika Makarova and my master’s advisor, Zhi Li, on a joint project at the University of Saskatchewan. I’m grateful that what began as a research assistantship grew into a collaboration that continued throughout my PhD and led to several papers, one of which is included in this dissertation. I also thank them for their support and guidance during my master’s studies, when they both served on my thesis committee.

At Stony Brook, Susan Brennan welcomed me into the NSF Research Traineeship program, Detecting and Addressing Bias in Data, Humans, and Institutions. Working with her over the years was a wonderful learning experience, and I continue to admire the depth of her knowledge and the enthusiasm she brings to research. Jiawei Zhou guided me through the research that led to one of the papers in this dissertation. I learned a great deal from his thoughtful feedback and came to admire his research taste. I was also fortunate to work with Weiling Li, Panagiotis Kaliosis, Peter Zeng, Amie J. Paige, Dimitris Samaras, Gregory Zelinsky, and Tengfei Ma. I also thank my collaborators outside Stony Brook, including Nafis Irtiza Tripto, Jerry Wang, Weizhi Zhang, Yi Chen, and Hongtao Hao. Thank you for what we accomplished together and for everything you taught me.

I thank Utkarsh Singh, Yuyang Gao, and Casey Devaux for guiding me through my first internship at The Home Depot, and Shenghong Wang, Tao Liu, and Ruilin Li for mentoring me at Meta in 2026. Each of you helped me grow as a researcher, and I’m glad I got to spend part of my PhD working with you.

I’m grateful to the Institute for Advanced Computational Science (IACS) for the Junior Researcher Award and the OpenAI credits that supported my experiments. At IACS, Chelsey Dollinger, Sarena Romano, Jennifer McCauley, and Ann DeGregorio Gardner made the day-to-day work easier. In the Department of Linguistics, I was lucky to have the one and only Michelle Carbone. A PhD generates a surprising amount of paperwork, and I seem to have generated more than my share. Michelle handled my many requests with remarkable care. Thomas Graf and Jiwon Yun answered my questions during their respective terms as graduate program directors, and Alissa Chomicki in Visa and Immigration Services was patient every time I turned up with another question. Thank you all. You were the heroes behind the scenes.

The friends I made during my PhD are a big part of why I look back on those years so fondly. Among them are Salam Khalifa, William Oliver, Maria Elizabeth Garza, Elnaz Azimi, Weimin Lyu, Zeyu Dong, Bulin Li, Yongjun Zhang, Hao Lin, Lu Chen, Wenhan Gao, John Murzaku, Hongji Gao, Chao Zhang, Sijia Yu, and Varun Chotalia. Thank you for making graduate school feel like more than just graduate school.

My internships brought more good friends into my life, including Zechen Li, Hins Hu, Yuchun Zhou, Hongfu Liu, Jiacheng Liang, Yi Chen, Chengkai Liu, and Zichao Li. I met Nafis Irtiza Tripto during my first internship. We became good friends and eventually co-authored a paper that is part of this dissertation. I still think fondly of the evening he invited me to his home for a Bangladeshi meal. I got to know Weizhi Zhang because I accidentally sat in his seat during my summer internship in 2025. We went on many adventures together after that, and though he is much younger than me, he taught me quite a few things I wish I had learned earlier in life. I’m glad I picked the wrong seat that day.

I also met many wonderful people through the hobbies I picked up on a whim: rock climbing, sailing, ice skating, pickleball, badminton, table tennis, and volleyball. My enthusiasm for most of them lasted only a few months. If I’d been good enough to make a living at any of them, I might have skipped the PhD altogether. Thank you for the good company and for making life outside research so much fun.

Finally, thank you to my parents. In my master’s thesis, I wrote that we were more than 10,000 km apart. My PhD took me even farther away, but after graduation, I’ll be moving about 2,000 km closer to home. I’m counting that as progress. Thank you for always listening, caring, and believing in me. Through all these years apart, your love has been a constant. I wouldn’t have made it this far without it. I love you both.

\clearpage
\section*{Research Support}

Portions of the research reported in this dissertation were supported by the Defense Advanced Research Projects Agency (DARPA) under Contracts No. HR01121C0186 and No. HR001120C0037 and PR No. HR0011154158. Research reported in this dissertation was also supported by the National Science Foundation (NSF) under Grant No. 2125295 and by a seed grant from Stony Brook University. The writing project described in Chapter 5 was supported by the Social Sciences and Humanities Research Council of Canada (SSHRC) under Insight Development Grant No. 430-2020-00179. The views expressed in this dissertation are those of the authors of the respective studies and do not necessarily reflect the views of DARPA or NSF.

\restoregeometry
\pagenumbering{arabic}

\chapter{Introduction}
\begingroup
\setlength{\emergencystretch}{1em}
\noindent
\begin{flushright}
\emph{``Datasets are the telescopes of our field.''}\\
--- Aravind Joshi \citep[quoted in][]{potts2021benchmarkdatasets}
\end{flushright}

\section{Evaluation in the Era of Large Language Models}

Evaluation is essential to understanding the capabilities and limitations of language technologies. Shared tasks and benchmark datasets allow researchers to compare systems, reproduce findings, and direct attention toward important research problems. From early evaluation campaigns such as TREC and WMT to contemporary model leaderboards, benchmarks have provided a common basis for measuring progress in natural language processing (NLP). Their influence extends to both research and model development: choosing what to evaluate helps determine which capabilities are prioritized for improvement.

Reliably evaluating large language models (LLMs) and their multimodal variants presents new challenges. The same model can attempt a wide range of tasks through prompting and often performs well on established benchmarks without task-specific training \citep{brown2020language,zeroShotCoT,wei2023chainofthought}. At the same time, internet-scale pretraining makes it difficult to establish whether a model has already encountered the evaluation materials.

The range of activities that LLMs can support also raises a question about what to evaluate. A benchmark may cover many subjects and include difficult problems while leaving some of the demands of everyday language use unexplored. For example, a writer may ask an LLM to clarify a passage while preserving the writer's own style. A general assessment of the quality of the revised passage may tell us little about how closely it resembles the author's writing.

This dissertation examines how well models meet such demands through six studies of multi-problem reasoning, writing competence, and visual referential communication.

\section{Human-Centered Evaluation}

We use \emph{human-centered evaluation} to mean evaluation that takes human uses and needs as the starting point for choosing tasks and defining success. This orientation connects the activity a model is expected to support with the evidence used to assess its performance.

We focus on everyday yet foundational capabilities in \emph{human language use}. How people formulate a request, what they expect in response, and what they can take for granted in communicating with one another all affect the demands of a language task.

Some of these tasks have objectively verifiable answers, while others are open-ended and admit several equally appropriate responses. What constitutes successful performance also depends on the intended use of the model's response. For tasks with verifiable answers, users may be interested in both the correctness of the answer and the explanation provided. For open-ended tasks, such as providing feedback on an essay or drafting an email in a particular author's style, the response itself is often the primary object of evaluation.

\paragraph{Specialized Tasks in LLM Evaluation.} Many recent benchmarks evaluate LLMs on specialized tasks with verifiable outcomes. In tool use, AppWorld \citep{trivedi-etal-2024-appworld} checks whether an agent makes the requested changes across applications and avoids unintended changes. In programming and related terminal tasks, Terminal-Bench \citep{merrill2026terminalbench} uses automated tests to verify task completion. BrowseComp \citep{wei2025browsecomp} evaluates web search using questions with short, verifiable answers. FrontierMath \citep{glazer2024frontiermath} evaluates advanced mathematical reasoning on problems whose answers can be verified computationally.

These benchmarks evaluate capabilities of considerable practical interest. In each case, the final answer or the resulting state of the environment provides a basis for verifying task success automatically and at scale.

These evaluations are only partly human-centered in the sense defined here, since the outcome alone may reveal little about how well a model addresses the user's information needs. Successful task execution in AppWorld or Terminal-Bench provides limited evidence of how well a model can elicit a missing requirement. BrowseComp supplies the question, whereas a person seeking information may need help formulating it. Similarly, a correct answer to a mathematics problem tells us little about how well a model can explain a step that a student finds difficult.

In this sense, human-centered evaluation can apply to both specialized and everyday tasks, whether their outcomes are readily verifiable or open-ended. Its distinguishing feature lies in the extent to which task design and evaluation criteria are informed by human language use and needs.

\paragraph{Guiding Principles.} Of the four principles guiding this dissertation, the first concerns the relationship between the evaluation and the intended use. The other three concern the quality of the evidence we obtain and the conclusions we can draw from it.

\begin{enumerate}
    \item \textbf{Ecological relevance.} Evaluation tasks and success criteria should reflect meaningful demands of human language use. Controlled tasks can preserve selected requirements of an activity while allowing us to study them systematically (see \citealp{liu2025understanding} on ecological validity).
    \item \textbf{Credibility.} Evaluation should provide trustworthy evidence of model capabilities. The choice of materials and procedures should minimize potential sources of bias, including data contamination, that may compromise the interpretation of the results.
    \item \textbf{Interpretability.} Evaluation should help explain how and under what conditions model performance varies. Task design and evaluation measures should allow us to relate differences in performance to particular task demands.
    \item \textbf{Generalizability and scalability.} Evaluation frameworks should support efficient testing across a wide range of models, materials, and conditions. Such coverage helps establish which findings recur and how broadly they apply.
\end{enumerate}

\paragraph{Scope of Human-Centered Evaluation.} While ecological relevance guides task design throughout this dissertation, establishing the \emph{ecological validity} of the findings requires evidence of how well they generalize to actual use. A controlled task may capture some demands of an activity while leaving others unexplored, particularly when people's information needs develop over the course of an interaction.

For example, a student who asks for feedback on a literature review may initially want to know how well the review integrates its sources. On learning that a claim lacks support, the student may want help deciding whether to qualify the claim or supply additional evidence. An evaluation of the initial feedback can examine whether the model identifies the passage and explains the problem. To assess how well the model helps the student pursue the emerging question, we would need to follow the exchange further and examine the resulting revision.

Interaction also gives people opportunities to shape the information available to a model. In visual reference, we can study whether a model benefits from asking a simulated partner for clarification. A human partner may anticipate a misunderstanding, volunteer information, or adapt a description to the listener's questions. The extent to which a model's questions help the two partners reach a shared understanding depends in part on how the partner responds.

\paragraph{The Role of Evaluation in This Dissertation.} Our emphasis is on relative assessment. In most studies, we ask how the performance of the same model changes as we vary a task requirement or the information available to it. These comparisons help us identify the conditions under which models can meet a particular demand of language use and those under which they struggle.

Absolute levels of performance provide a reference for interpreting these differences. A substantial improvement over a baseline may still leave a model with low accuracy. Conversely, a small difference between two conditions may reflect high accuracy in both. We therefore consider the level of performance in each condition when interpreting the magnitude of a change.

\section{Overview of the Dissertation}

Figure~\ref{fig:dissertation-overview} presents the dissertation's three research areas and six studies across five empirical chapters. Chapter~3 brings together the two studies of multi-problem reasoning. The remaining four chapters each present one study.

\newpage
\begin{figure}[!htbp]
    \centering
    \includegraphics[width=\textwidth]{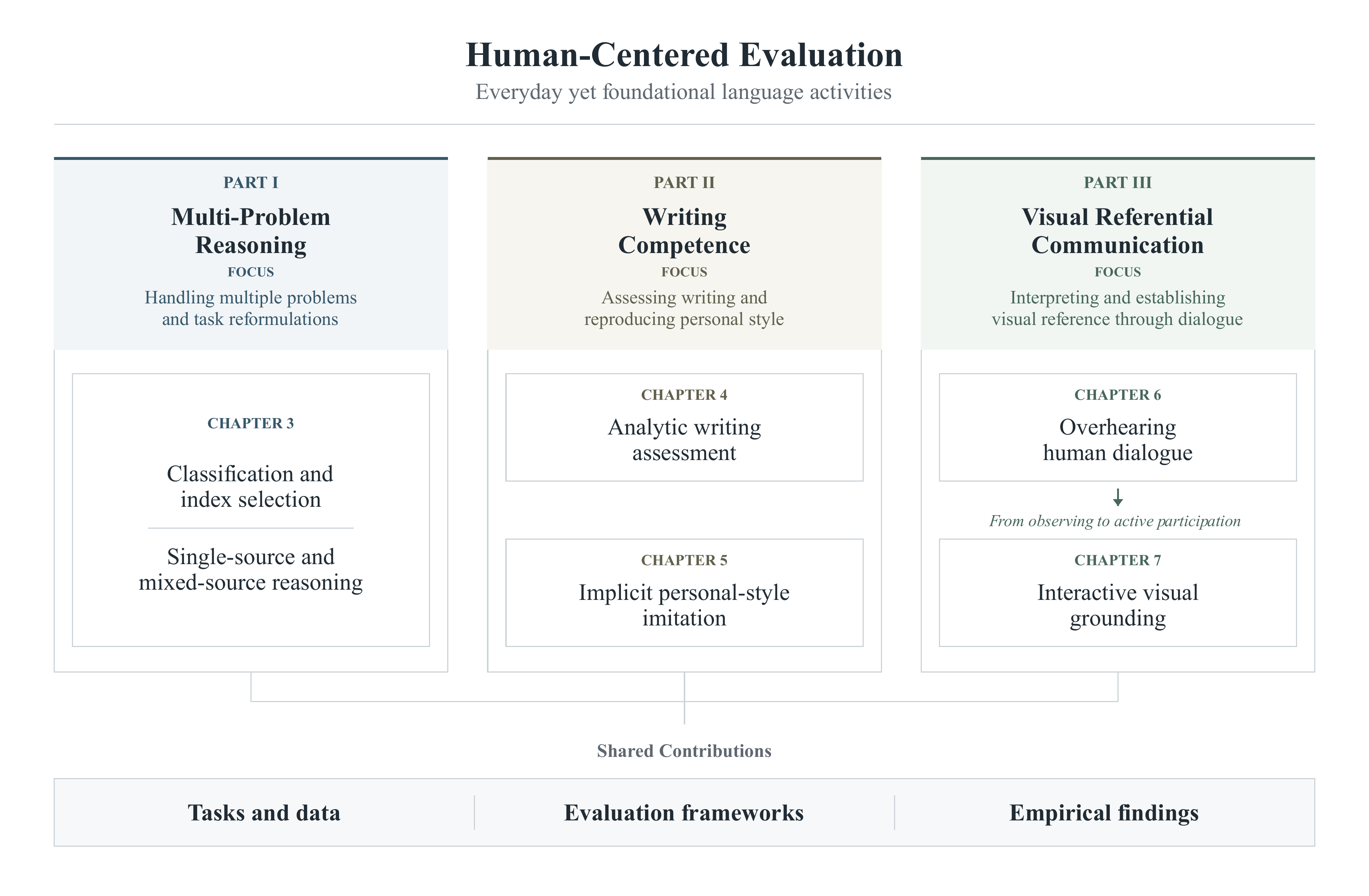}
    \caption[Research areas, empirical chapters, and shared contributions]{Overview of the dissertation's three research areas and five empirical chapters. Each column maps a research area to its empirical chapters. The arrow in Part~III marks the shift from overhearing human dialogue to participating in it. The bottom band lists the contributions shared across the three parts.}
    \label{fig:dissertation-overview}
\end{figure}

\subsection{Part I: Multi-Problem Reasoning}

A request may contain several texts to classify or several questions to answer. In either case, the model must address each problem and keep its answers aligned with the corresponding inputs.

Chapter~3 examines how answering several problems in a single prompt (\emph{multi-problem prompting}) affects classification accuracy and the estimated inference cost per problem. For the same set of texts, it compares assigning a label to each text with returning the indices of the texts belonging to each class. For reasoning, it examines how performance varies when the questions in a prompt come from one benchmark or from several benchmarks.

\subsection{Part II: Writing Competence}

Writing assistance connects language generation to the needs of particular writers and tasks. Academic assessment calls for judgments across several criteria and feedback that addresses the text being evaluated. Personalized drafting calls for attention to the author's individual style. These requirements motivate two complementary studies of writing competence: multi-dimensional analytic assessment and implicit personal-style imitation.

Chapter~4 evaluates LLM-generated scores and feedback on literature reviews written by second-language (L2) graduate students. It uses nine analytic criteria covering dimensions such as source use, organization, coherence, grammar, and vocabulary.

Chapter~5 turns from assessing writing to generating text in an author's style. Models receive a content summary and a few prior writing samples, and must infer the author's stylistic choices without explicit style instructions. Experiments cover emails, blogs, news articles, and online forums.

\subsection{Part III: Visual Referential Communication}

Visual referential communication extends the investigation to language grounded in a shared visual environment and a history of interaction.

Chapter~6 evaluates large vision-language models (LVLMs) as ``overhearers'' of spontaneous human referential exchanges. Models match object images to descriptions in the transcripts. By varying how much preceding dialogue is available, the study examines whether accumulated conversational information helps models interpret references as the human partners establish common ground and shorten their descriptions.

Chapter~7 moves from interpreting other people's exchanges to actively acquiring information through questions. It introduces a controlled framework for interactive visual grounding, comparing static matching from an informative description with three interactive protocols. In the interactive protocols, the model starts with the same description, one extracted attribute, or no description. It can then question a simulated Director who knows the identity of the target object.

\section{Contributions}

The main contributions of this dissertation fall into three categories.

\begin{enumerate}
    \item \textbf{Task formulations, benchmarks, and corpora motivated by human language use.} Chapter~3 introduces ZeMPE, a benchmark of multi-problem prompts constructed from six classification and twelve reasoning benchmarks. In writing, Chapter~4 contributes a collection of graduate students' literature reviews for evaluating scores and feedback. In visual communication, Chapter~6 contributes a collection of spontaneous dialogues in which human partners repeatedly match the same objects.
    \item \textbf{Scalable and interpretable evaluation frameworks.} The automatic construction of multi-problem prompts in Chapter~3 allows us to vary problem composition and answer format systematically. Chapter~4 introduces ProEval, a framework for analyzing feedback in terms of the writing problems identified, their specificity, and the suggestions or corrections offered. Chapter~5 combines authorship attribution and verification with stylistic measures and AI-generated text detection to examine different aspects of personal-style imitation. The interactive grounding framework in Chapter~7 distinguishes the opportunity to clarify a description from the amount of information available initially.
    \item \textbf{Comparative evidence of model capabilities and limitations.} Chapter~3 finds that models can retain much of their accuracy when answering several problems from the same benchmark together, while mixing reasoning problems from different benchmarks reduces accuracy. In writing, models can produce generally reliable assessments of the literature reviews studied in Chapter~4, and Chapter~5 finds that reproducing an individual author's style remains difficult even with writing samples. In visual matching, Chapter~6 finds no consistent improvement when models can read more of the preceding human dialogue. Chapter~7 finds that follow-up questions can improve matching when models start with an informative description.
\end{enumerate}

\section{Bibliographic Notes}

The thesis builds on the following peer-reviewed first-authored publications, listed in chapter order:

\begin{enumerate}[noitemsep]
    \item \textbf{Zhengxiang Wang}, Jordan Kodner, and Owen Rambow. 2025. \textit{Exploring Limitations of LLM Capabilities with Multi-Problem Evaluation}. In The Sixth Workshop on Insights from Negative Results in NLP, pages 121--140, Albuquerque, New Mexico. Association for Computational Linguistics. (Chapter~3).\nocite{wang-etal-2025-exploring}
    \item \textbf{Zhengxiang Wang}, Jordan Kodner, and Owen Rambow. 2025. \textit{Evaluating LLMs with Multiple Problems at once}. In Proceedings of the Fourth Workshop on Generation, Evaluation and Metrics (GEM$^2$), pages 178--199, Vienna, Austria and virtual meeting. Association for Computational Linguistics. (Chapter~3).\nocite{wang-etal-2025-evaluating}
    \item \textbf{Zhengxiang Wang}, Veronika Makarova, Zhi Li, Jordan Kodner, and Owen Rambow. 2025. \textit{LLMs can Perform Multi-Dimensional Analytic Writing Assessments: A Case Study of L2 Graduate-Level Academic English Writing}. In Proceedings of the 63rd Annual Meeting of the Association for Computational Linguistics (Volume 1: Long Papers), pages 8637--8663, Vienna, Austria. Association for Computational Linguistics. (Chapter~4).\nocite{wang-etal-2025-llms-perform}
    \item \textbf{Zhengxiang Wang}, Nafis Irtiza Tripto, Solha Park, Zhenzhen Li, and Jiawei Zhou. 2025. \textit{Catch Me If You Can? Not Yet: LLMs Still Struggle to Imitate the Implicit Writing Styles of Everyday Authors}. In Findings of the Association for Computational Linguistics: EMNLP 2025, pages 10040--10055, Suzhou, China. Association for Computational Linguistics. (Chapter~5).\nocite{wang-etal-2025-catch}
    \item \textbf{Zhengxiang Wang}, Weiling Li, Panagiotis Kaliosis, Owen Rambow, and Susan Brennan. 2025. \textit{LVLMs are Bad at Overhearing Human Referential Communication}. In Proceedings of the 2025 Conference on Empirical Methods in Natural Language Processing, pages 16758--16782, Suzhou, China. Association for Computational Linguistics. (Chapter~6).\nocite{wang-etal-2025-lvlms}
    \item \textbf{Zhengxiang Wang} and Owen Rambow. 2026. \textit{When Seeing Is Not Enough: Benchmarking Interactive Visual Grounding in LVLMs}. In Proceedings of the 2026 Conference on Empirical Methods in Natural Language Processing, pages 11212--11240, Budapest, Hungary. Association for Computational Linguistics. (Chapter~7).\nocite{wang-rambow-2026-seeing}
\end{enumerate}

\noindent Additional work undertaken during the PhD but not treated as thesis chapters includes:

\begin{enumerate}
    \item \textbf{Zhengxiang Wang}. 2022. \textit{Linguistic Knowledge in Data Augmentation for Natural Language Processing: An Example on Chinese Question Matching}. In Proceedings of the 5th International Conference on Natural Language and Speech Processing (ICNLSP 2022), pages 40--49, Trento, Italy. Association for Computational Linguistics.\nocite{wang-2022-linguistic}
    \item \textbf{Zhengxiang Wang}. 2022. \textit{Random Text Perturbations Work, but not Always}. In Proceedings of the 3rd Workshop on Evaluation and Comparison of NLP Systems, pages 51--57, Online. Association for Computational Linguistics.\nocite{wang-2022-random}
    \item Hongtao Hao, Yumian Cui, \textbf{Zhengxiang Wang}, and Yea-Seul Kim. 2023. \textit{Thirty-Two Years of IEEE VIS: Authors, Fields of Study and Citations}. \textit{IEEE Transactions on Visualization and Computer Graphics} 29(1):1016--1025. First published online in 2022.\nocite{hao2023thirtytwo}
    \item Zhi Li, Veronika Makarova, and \textbf{Zhengxiang Wang}. 2023. \textit{Developing Literature Review Writing and Citation Practices through an Online Writing Tutorial Series: Corpus-Based Evidence}. \textit{Frontiers in Communication} 8:1035394.\nocite{li2023developing}
    \item \textbf{Zhengxiang Wang}. 2023. \textit{Learning Transductions and Alignments with RNN Seq2seq Models}. In Proceedings of the 16th International Conference on Grammatical Inference, volume 217 of Proceedings of Machine Learning Research, pages 223--249. PMLR.\nocite{pmlr-v217-wang23a}
    \item \textbf{Zhengxiang Wang}. 2024. \textit{Probabilistic Linguistic Knowledge and Token-Level Text Augmentation}. In \textit{Practical Solutions for Diverse Real-World NLP Applications}, pages 1--20. Springer, Cham.\nocite{wang2024probabilistic}
    \item Zhi Li, Veronika Makarova, and \textbf{Zhengxiang Wang}. 2023. \textit{Assessment of Academic ESL Writing in an Online Tutorial for Graduate Students}. In Proceedings of the 22nd European Conference on e-Learning (ECEL 2023), pages 165--173. Academic Conferences International Limited.\nocite{li2023assessment}
    \item \textbf{Zhengxiang Wang} and Owen Rambow. 2024. \textit{Clustering Document Parts: Detecting and Characterizing Influence Campaigns from Documents}. In Proceedings of the Sixth Workshop on Natural Language Processing and Computational Social Science (NLP+CSS 2024), pages 132--143.\nocite{wang-rambow-2024-clustering}
    \item Veronika Makarova, Zhi Li, and \textbf{Zhengxiang Wang}. 2024. \textit{Can ChatGPT Grade Non-Native Academic English Writing?}. In \textit{AI Approaches to Literacy in Higher Education}, pages 97--116. IGI Global Scientific Publishing.\nocite{makarova2024can}
    \item \textbf{Zhengxiang Wang} and Zeyu Dong. 2026. \textit{Measuring Iterative Temporal Reasoning with Time Puzzles}. In Findings of the Association for Computational Linguistics: IJCNLP-AACL 2026, pages 683--694, Hengqin, China. Association for Computational Linguistics.\nocite{wang-dong-2026-measuring}
    \item Peter Zeng, Weiling Li, Amie J. Paige, \textbf{Zhengxiang Wang}, Panagiotis Kaliosis, Dimitris Samaras, Gregory Zelinsky, Susan E. Brennan, and Owen Rambow. 2026. \textit{LVLMs and Humans Ground Differently in Referential Communication}. In Proceedings of the 64th Annual Meeting of the Association for Computational Linguistics (Volume 1: Long Papers), pages 9061--9087, San Diego, California, United States. Association for Computational Linguistics.\nocite{zeng2026lvlmshumansgrounddifferently}
    \item \textbf{Zhengxiang Wang}, Randy Cogill, and Hooshang Nayyeri. 2026. \textit{Exploring the Modality Gap in LALMs via Task-Specific Fine-Tuning}. Manuscript under legal review at Amazon.\nocite{wang2026modalitygap}
    \item Weizhi Zhang, Wei-Chieh Huang, Yueqing Liang, Liwei Jiang, \textbf{Zhengxiang Wang}, et al. 2026. \textit{JARVIS-Bench: Benchmarking Personal Intelligence Agents on Long-Horizon Real-User Daily Traces}. In \href{https://neurips.cc/virtual/2026/poster/138895}{Fortieth Annual Conference on Neural Information Processing Systems (NeurIPS 2026), Evaluations \& Datasets Track}.\nocite{zhang2026jarvisbench}
    \item Jerry Wang, \textbf{Zhengxiang Wang}, Ting Yu Liu, Hsin-Ling Hsu, Yi-Cheng Lai, and Tengfei Ma. 2026. \textit{Do LLMs Understand Sequential Structure? A Controlled Study of Inference and Generation}. Preprint. arXiv:2610.04977.\nocite{wang2026sequentialstructure}
    \item Yi Chen, \textbf{Zhengxiang Wang}, Ruilin Li, and Ramya Korlakai Vinayak. 2026. \textit{Palimpsest: Bidirectional Scoring for Span-Level Hallucination Detection}. Submitted manuscript.
    \item Chengkai Liu, Jiaxin Liu, Xiaokai Wei, Jiajun Wu, \textbf{Zhengxiang Wang}, Da Long, Rithwik Seth, James Caverlee, Michelle Gong, and Gungor Polatkan. 2026. \textit{Latency Is Only Half the Story: Evaluating Efficient Attention for Generative Recommendation}. Submitted manuscript.
    \item \textbf{Zhengxiang Wang}, Shitai Chen, Mingrui Lyu, Yi Chen, Chengkai Liu, Zichao Li, Bin Wang, Chengyi Nie, Chen Wang, Phani Harish Wajjala, Xiaokai Wei, Mohammad H. Taghavi, and Foad Dabiri. 2026. \textit{Many Decisions, One Interface: Evaluating and Adapting Multimodal Decision Models for Industrial Classification}. Preprint. \href{https://arxiv.org/abs/2612.08250}{arXiv:2612.08250}.\nocite{wang2026decisionsinterfaceevaluatingadapting}
\end{enumerate}
\endgroup

\chapter{Background}
\begingroup
\setlength{\emergencystretch}{1em}
This chapter relates the evaluation principles introduced in Chapter~1 to research on measurement validity, communicative competence, and controlled behavioral testing. We then review the background on multi-problem reasoning, writing competence, and visual reference. Each empirical chapter reviews prior work specific to its tasks and methods.

\section{Background on LLM Evaluation}

\subsection{Benchmarks and Evaluation Design}

Benchmarks provide shared tasks, data, and scoring procedures for comparing language technologies. Their value depends on the relationship between what a task asks a system to do and the properties its measures capture. Research on measurement validity emphasizes the importance of aligning an assessment with its intended target and supporting the interpretation of its scores \citep{cronbachMeehl1955,messick1989meaning,kane2013validating}. For language technologies, interpreting a score requires specifying which aspects of language use the materials, instructions, and scoring criteria capture.

A broad benchmark can cover many topics, while a targeted evaluation can examine a particular behavior in greater detail. Research on benchmarking has highlighted the need to specify which tasks and populations an evaluation represents and to examine how its design shapes the resulting observations \citep{rajiEtAl2021everything,bowmanDahl2021benchmarking}.

The emphasis on human language use in Chapter~1 draws on research on communicative competence and language assessment. Communicative competence includes using linguistic resources appropriately for a purpose and situation \citep{hymes1972communicative,canaleSwain1980communicative}. Language-assessment research similarly relates performance to task characteristics and conditions of use \citep{bachmanPalmer1996,bachman2002task}. These perspectives inform our principle of ecological relevance. They direct attention to what people use language to accomplish and the conditions under which they do so.

\subsection{Data Contamination and Controlled Behavioral Testing}

Internet-scale pretraining complicates the separation of training and evaluation data. Public benchmark items or their solutions may occur in a model's training corpus, and access to those corpora is often limited. Research on data contamination therefore examines potential exposure and the procedures used to create and maintain evaluation sets \citep{jacovi-etal-2023-stop,sainz-etal-2023-nlp,roberts2023datacontaminationlenstime,xu2024benchmarkingbenchmarkleakagelarge,Changmao2024}. Data provenance and clear reporting are important when interpreting performance on established benchmarks or constructing new evaluations from existing resources.

Even when prior exposure to benchmark items cannot be ruled out, varying how the items are presented or what the model is asked to do with them can reveal how well its performance carries over to a new formulation. Controlled behavioral testing provides methods for examining such variation. CheckList organizes tests around specified capabilities and behavioral expectations \citep{ribeiroEtAl2020checklist}. Targeted syntactic evaluations and linguistic minimal pairs use carefully designed contrasts to examine particular properties of language processing \citep{marvinLinzen2018targeted,warstadtEtAl2020blimp}. More broadly, research on generalization motivates testing systematic variation in the conditions under which a model is evaluated \citep{linzen2020generalization}.

\section{Language Understanding and Reasoning in Multi-Problem Settings}

A single request may call for several judgments about the same text or the same judgment about several texts. In the former case, a writer may ask for feedback on the organization, coherence, and grammar of an essay. In the latter, a user may ask which of several sentences are grammatically acceptable. Requests of this second kind occur in public LLM chat logs \citep{kolawole2025parallelprompt}.

Prior work uses batch prompting to improve inference efficiency by sharing instructions and exemplars across several problems \citep{cheng-etal-2023-batch,lin2024batchpromptaccomplish}. Multi-problem evaluation (MPE) uses this approach to examine how well models handle several problems in a single response. Along with context length, the number and types of problems and the way the answers must be organized can affect the demands of the task.

Work on the compositionality gap examines cases where a model can answer component questions but struggles to combine their answers into a solution \citep{pressEtAl2023compositionality}. In the MPE tasks studied in Chapter~3, each problem requires its own answer and can be solved independently of the others. We can thus compare performance on the same problems presented individually and together.

\section{Writing Assessment and Personal-Style Imitation}

\subsection{Analytic Assessment and Feedback}

Writing quality depends on rhetorical purpose, linguistic choices, and the expectations of a discourse community \citep{swales1990genre,hyland2004genre}. A literature review must organize and evaluate prior research as well as present grammatical sentences. Research on dissertation literature reviews describes recurring rhetorical organization and the ways writers relate sources to their own research \citep{kwan2006schematic}. This makes the genre a useful setting for studying assessment across several dimensions of writing.

Analytic assessment represents these dimensions through separate criteria, allowing judgments about particular aspects of a text \citep{weigle2002assessing}. Criteria can address source use, organization, coherence, and linguistic form, giving assessors a structured basis for evaluating performance. This structure also supports systematic comparison of judgments across assessors and assessment conditions.

Automated writing evaluation encompasses both scoring and feedback \citep{Hockly2019}. Scoring research examines how automated judgments relate to human assessments, while feedback research considers the content of comments and how writers interpret and act on them \citep{hylandHyland2006feedback}. Recent resources extend feedback generation to argumentation and organization as well as local errors \citep{behzad-etal-2024-leaf}. A comment may identify a problem, explain why it matters, or propose a revision. These functions motivate analysis of feedback specificity, relevance, and the suggestions or corrections provided to the writer.

\subsection{Personal Style and Its Evaluation}

Personalized generation concerns resemblance to an individual writer's language use. Register, genre, and individual style provide related perspectives on textual variation. Registers associate linguistic features with situations of use, while genres foreground conventional purposes and organization \citep{biber1988variation,biberConrad2009register}. Individual style involves recurring choices through which writers can be distinguished, and those choices can vary with audience and context \citep{bell1984audience}. In implicit personal-style imitation, a model must infer these preferences from samples of the author's writing and apply them to new content. The relevant choices may involve vocabulary, syntax, and punctuation.

Authorship research provides methods for examining these patterns. Authorship attribution predicts which candidate author produced a text; authorship verification examines whether texts share an author. Surveys describe the textual features and modeling approaches used for these tasks \citep{stamatatos2009survey}. Research on topic sensitivity further shows why subject matter needs attention when analyzing author identity in naturally occurring corpora \citep{sari2018topic}. A writer's recurring topics and stylistic choices can both contribute to computational judgments.

Computational style research also examines multiple stylistic attributes and their interactions through classification, correlation analysis, and controlled generation \citep{kang2021style}. Authorship measures indicate how readily a generated text can be associated with the intended author, while stylistic measures allow us to examine which linguistic features the model reproduces. AI-generated text detection provides a complementary comparison. A detector may classify a generated text as human-written even when the text bears little stylistic resemblance to the intended author's writing.

\newpage
\section{Visual Reference, Common Ground, and Interaction}

\subsection{Reference and Shared Conversational Experience}

Research on grounded language emphasizes the relationship between linguistic meaning, perception, and interaction \citep{biskEtAl2020experience}. Visual reference connects language with objects in a perceptual environment. A speaker selects an expression that helps a listener distinguish the intended target from alternatives. Research on referring-expression generation relates the adequacy of a description to the hearer, the available distractors, and the task \citep{krahmerVanDeemter2012reg}. Interpretation likewise depends on the scene and on information that interlocutors treat as mutually known \citep{clark1981definite}.

Conversational reference develops through joint activity. Speakers offer descriptions, addressees provide evidence of understanding or request clarification, and the participants can revise an expression as they establish common ground \citep{Clark1986,clark1991grounding,clark1996using}. Grounding in this conversational sense concerns how participants establish sufficient mutual understanding for the activity at hand. It complements visual grounding, which concerns identifying a visual target from linguistic information.

Repeated reference games make the development of shared experience observable. Partners can reuse descriptions and increasingly abbreviated expressions after earlier exchanges establish their interpretation. Memory-based accounts explain how partner identity and previous episodes affect access to shared information \citep{hortonGerrig2005common}. Partner-specific effects also arise when previously established expressions are replaced \citep{METZING2003201}. Dialogue history thus provides information about how descriptions were formed and understood within a particular pair.

\subsection{Overhearing and Active Participation}

Participation role affects access to this shared experience. An addressee can signal understanding, ask questions, and influence a description, while an overhearer observes an exchange designed for someone else. Research on human reference shows that addressees understand partner-designed descriptions better than overhearers \citep{Schober1989}. This distinction motivates examining how a model interprets references established through another pair's interaction, as in the overhearing evaluation in Chapter~\crossref{p05:ch:overheard-visual-reference}.

Active participation introduces the opportunity to acquire information. Conventional referring-expression comprehension typically supplies a description and evaluates the selection or localization of its visual target \citep{kazemzadeh-etal-2014-referitgame,yu2016modelingcontextreferringexpressions}. Interactive visual grounding extends the exchange across turns: a listener can ask for clarification or obtain details needed to distinguish the target. Prior work on visual question-driven identification and interactive grounding provides settings for studying these exchanges \citep{Vries2017CVPR,INGRESS2020,zhang2023invigbenchmarkinginteractivevisual}.

Interactive grounding brings visual matching together with information seeking and synthesis. Varying the initial target information, as in Chapter~\crossref{p06:ch:interactive-visual-grounding}, changes how much the listener must acquire through questions.

\endgroup

\part{Multi-Problem Reasoning}

\setpaperprefix{p02:}
\chapter{Evaluating LLMs with Multiple Problems at Once}
\label{ch:multi-problem-evaluation}

\section{Related Work\label{sec:literatureReview}}

Surveys of LLM evaluation have examined topics such as hallucination \citep{huang2023survey,rawte2023survey}, bias and fairness \citep{gallegos2024bias,li2024survey}, and alignment \citep{wang2023aligning,liu2024trustworthy}. LLM evaluation has predominantly focused on performance on single-problem prompts. Each such prompt presents a single problem and expects one answer, which may \textit{implicitly} require multi-hop reasoning or multi-step task solving.

In few-shot batch prompting, \citet{cheng-etal-2023-batch} group problems from a single source and precede each batch with exemplars batched at the same size. They find that this approach improves inference efficiency while retaining downstream performance for small batches. To support larger batches, \citet{lin2024batchpromptaccomplish} take a majority vote over repeated permutations of the inputs.

\citet{son-etal-2024-multi-task} use exemplars to prompt LLMs to solve several related tasks based on a shared problem setup, with an explicit instruction for each task. They find that instructing LLMs to solve all the tasks at once outperforms solving the individual tasks one by one or in a batch. In a zero-shot setting, \citet{laskar-etal-2023-systematic} find that instruction-tuned GPT models can answer five short questions drawn from two open-domain QA benchmarks in one prompt. The base models struggle under the same setup.

The classification study incorporated into this chapter \citep{wang-etal-2025-exploring} systematically evaluated zero-shot multiple problem handling on six classification benchmarks. Models could usually classify several texts in a single prompt with accuracy comparable to classifying them one by one, but performance declined when the prompt asked for the indices of texts belonging to each class. Related studies show that variations on familiar tasks can expose limits that standard benchmark scores obscure \citep{wu-etal-2024-reasoning,mirzadeh2024gsmsymbolic}. The combined evaluation examines changes to both answer format and problem composition, including mixtures of reasoning problems from different benchmarks.

\section{Multi-Problem Evaluation \label{sec:mpe}}

\subsection{Single- and Multi-Problem Evaluation}

\begin{figure}[!htbp]
    \centering
    \includegraphics[width=0.96\linewidth]{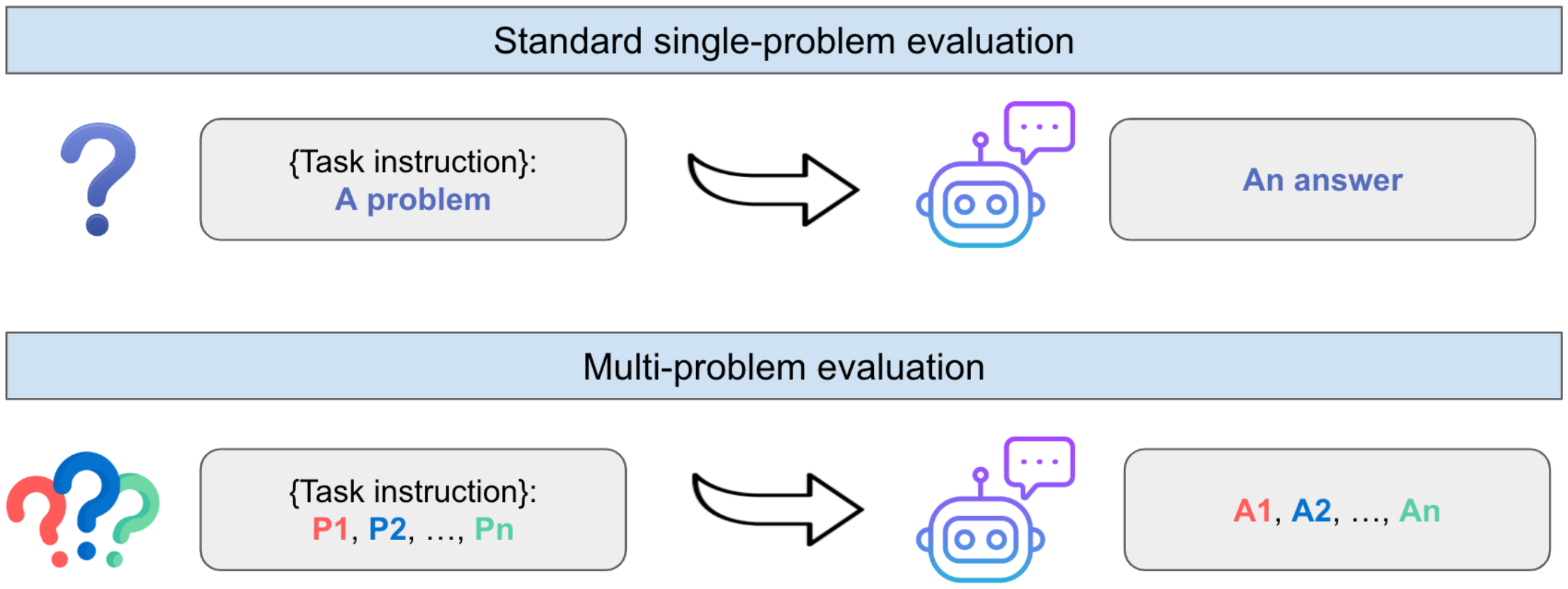}
    \caption[Single-problem and multi-problem evaluation]{Two ways to evaluate a language model on the same problems. Top, single-problem evaluation sends one problem per prompt and scores its answer. Bottom, multi-problem evaluation sends problems $P_1,\ldots,P_n$ in one prompt and scores each answer $A_i$ against the corresponding problem $P_i$.}
    \label{fig:mpp-illustration}
\end{figure}

Figure~\ref{fig:mpp-illustration} illustrates the two evaluation setups. \emph{Single-problem evaluation} (SPE) measures how well the model answers problems presented one at a time through single-problem prompting (SPP). \emph{Multi-problem evaluation} (MPE) measures how well the model answers each problem in a shared prompt and keeps the answers aligned with their inputs. The corresponding prompting setup is called multi-problem prompting (MPP). For example, a prompt may ask the model to label several texts or answer several questions in a single response.

\subsection{Benefits of MPE}

MPE has at least three advantages over SPE.

\paragraph{Lesser Data Contamination Concerns} First, it is less likely for LLMs to encounter exact multi-problem prompts during pre-training because of the combinatory nature of constructing prompts from multiple problems. The individual problems may still have occurred in pretraining. Recombination therefore addresses one aspect of data contamination \citep{jacovi-etal-2023-stop, sainz-etal-2023-nlp}.

\paragraph{Improved Controllability and Interpretability of Evaluation} Second, since we can manipulate \textit{what kind of problems} and \textit{how many problems} to include, we know exactly which problem an LLM gets wrong or right across positions in the prompts. This enables us to construct a well controlled and easily interpretable evaluation.

\paragraph{High Feasibility and Adaptability} Third, our study demonstrates that leveraging the rich existing benchmarks to create a new multi-problem task is \textit{cheap}, \textit{easy to implement}, and \textit{highly adaptable}. The most laborious component is the prompt design, which, once done, can easily be applied to a set of benchmarks with minimal adaptation.

\subsection{ZeMPE}

We describe how we construct ZeMPE as well as how we evaluate LLMs on it.

\subsubsection{Data}

We use 6 classification and 12 reasoning benchmarks, as described and referenced in Table~\ref{tab:benchmarksIntro}, to ensure a comprehensive and systematic evaluation.








\begin{table*}[!htbp]
    \centering
    \small
    \setlength{\tabcolsep}{4pt}
    \begin{thesisfittable}
    \begin{tabular}{@{}p{.142\linewidth}p{.163\linewidth}p{.280\linewidth}p{.100\linewidth}p{.241\linewidth}@{}}
    \toprule
    Problem Type  & Input/Output Format & Benchmark & \shortstack[l]{\#\\Examples} & Objective \\ \midrule

    Classification & Single-text input & SST-2 \citep{sst-2} & 1,821 & Sentiment analysis \\

     &  & CoLA \cite{cola} & 1,043 & Grammatical acceptability \\
     &  & AGNews \citep{AGNews} & 1,000 & Topic classification \\

     & Text-pair input & MRPC \citep{mrpc} & 1,725 & Paraphrase detection \\
     &  & SNLI \citep{snli} & 1,000 & Natural language inference \\

     &  & WiC \citep{wic} & 1,400 & Word sense disambiguation \\
     \midrule


    Reasoning & Yes/no output & StrategyQA \citep{geva-etal-2021-aristotle} & 2,288
 & Commonsense reasoning \\
     &  & Coin Flips \citep{wei2023chainofthought} & 500 & Symbolic reasoning \\

      & Multi-choice output & AQuA \citep{aqua} & 254 &  Arithmetic reasoning \\
     &  & CommonsenseQA \citep{talmor-etal-2019-commonsenseqa} & 1,221
& Commonsense reasoning \\
     & & Object tracking \citep{srivastava2023imitation} & 750 & Commonsense reasoning \\
     & & Bigbench date \citep{srivastava2023imitation} & 363 & Commonsense reasoning  \\

     & Free-response output & Last Letters \citep{wei2023chainofthought} & 500 & Symbolic reasoning  \\
     &  & SVAMP \citep{patel-etal-2021-nlp} &  1,000 & Arithmetic reasoning \\
     &  & GSM8K \citep{roy-roth-2015-solving} & 1,319
 & Arithmetic reasoning\\
     &  & MultiArith \citep{patel-etal-2021-nlp} & 600 &  Arithmetic reasoning \\
     &  & AddSub \citep{hosseini-etal-2014-learning} &  395 & Arithmetic reasoning \\
     &  & SingleEq \citep{koncel-kedziorski-etal-2015-parsing} &  508 & Arithmetic reasoning \\

    \bottomrule
    \end{tabular}
    \end{thesisfittable}

    \caption[Classification and reasoning benchmarks used to construct ZeMPE]{Sources of the six classification and twelve reasoning tasks in Zero-shot Multi-Problem Evaluation (ZeMPE). Counts refer to individual examples before batching. We use development splits for CoLA, StrategyQA, and CommonsenseQA and test splits elsewhere, sampling 1,000 test examples each from AGNews and SNLI.}

\label{tab:benchmarksIntro}
\end{table*}

The classification benchmarks are commonly used for NLP evaluation, with SST-2, CoLA, and MRPC appearing in GLUE \cite{wang2019glue} and WiC in SuperGLUE \mbox{\citep{sarlin2020superglue}}. They cover two classification paradigms (single-text and text-pair) and six distinct task objectives.

The 12 reasoning benchmarks are widely utilized in LLM evaluation \citep[][\textit{inter alia}]{zeroShotCoT, wei2023chainofthought, zhang2023automatic}. These benchmarks test symbolic reasoning (Coin Flips \& Last Letters), commonsense reasoning (StrategyQA, CommonsenseQA, Object tracking, \& Bigbench date), and arithmetic reasoning (AQuA, SVAMP, GSM8K, MultiArith, AddSub, \& SingleEq), and require three answer formats (Yes/No, multiple choice, and free-response).

\subsubsection{Evaluation Tasks and Prompt Design\label{sec:evalTasks}}

We separate the classification and reasoning problems, due to their different natures and to avoid confounding experiments, when designing multi-problem evaluation tasks.

The main ZeMPE experiments use zero-shot prompts. This setting allows us to examine multi-problem performance without supplying examples of how to organize the answers. It also reflects applications where obtaining exemplars can be costly or impractical \citep{ziems-etal-2024-large,zeroShotCoT,yasunaga2024largelanguagemodelsanalogical}.

Appendix~\ref{app:prompts} provides additional prompt templates.

\paragraph{Classification-Related Tasks} We call the standard classification task via SPP Single Classification or \textbf{SingleClf}, which serves as a baseline to be compared with MPE tasks. When an LLM is prompted to solve multiple \textit{homogeneous} classification problems through MPP, this task is known as Batch Classification or \textbf{BatchClf}. Index Selection One Label (\textbf{SelectOne}) and Index Selection All Labels (\textbf{SelectAll}) are two reformulations of BatchClf. Instead of making multiple classifications under BatchClf, these two tasks instruct LLMs to select indices of text falling into each class label, either independently in \textit{m} separate prompts (SelectOne) or altogether in a single prompt (SelectAll), where $m$ is the number of class labels in a benchmark.

These tasks hold the texts and labels fixed while varying how the model must organize its answers. Since selection tasks of size $n$ may have anywhere from 0 to $n$ correct indices per class, spurious correlations are less likely during our evaluation, given the combinatory answer space.

For each of the four tasks above, we start by describing the task in the prompt and then include one or multiple classification problems afterwards. LLMs are instructed to solve these problems according to the specific task requirements. Table~\ref{tab:SST-2-prompt-template} gives the four classification prompt templates for SST-2 as an example.

\begin{thesisdisplay}{table}
    \singlespacing
    \small
    \centering
    \begin{thesisfittable}[0.80]
\begin{tabular}{p{0.16\linewidth}p{\dimexpr0.84\linewidth-4\tabcolsep\relax}}
    \toprule
    Task & Prompt template \\
    \midrule
    SingleClf & Indicate the sentiment for the following line of text. The sentiment shall be either `Positive' or `Negative.'\newline \newline Text: \$text\newline Sentiment:  \\ \midrule
    
    BatchClf    & Indicate the sentiment for each of the \$num following lines of text. The sentiment shall be either `Positive' or `Negative.'\newline \newline Texts, one per line:\newline \newline \$texts\newline \newline The sentiments for each of the \$num lines of text, one per line: \\ \midrule

    SelectOne & Go over the \$num lines of text below and list the index numbers of the lines with \$polarity sentiment according to the following instructions: If none of the texts show \$polarity sentiment, write `None.' If all the texts show \$polarity sentiment, write `All.' Otherwise, provide the index numbers for each text with \$polarity sentiment.\newline \newline Output your responses in JSON format with the key `\$polarity'. A formatted example output is provided below.\newline \{`\$polarity': [None/All or index numbers for the texts with \$polarity sentiment]\}\newline \newline Texts, one per line:\newline \newline \$texts\newline \newline JSON output: \\ \midrule

    SelectAll & Go over the \$num lines of text below. First, list the index numbers of the lines with positive sentiment. Then, list the index numbers of the lines with negative sentiment. If none of the texts show a particular sentiment, write `None.' If all the texts show a particular sentiment, write `All.' Otherwise, provide the index numbers of the texts that fit a particular category.\newline \newline Output your responses in JSON format with two keys: `positive' and `negative.' A formatted example output is provided below.\newline \{`positive': [None/All or index numbers of positive sentences], `negative': [None/All or index numbers of negative sentences]\}\newline \newline Texts, one per line:\newline \newline \$texts\newline \newline JSON output: \\ \bottomrule
    
    \end{tabular}
\end{thesisfittable}
    \caption[Sentiment classification prompts for SST-2]{SST-2 prompts for labeling one review (SingleClf), labeling each review in a batch (BatchClf), or listing review indices for one sentiment (SelectOne) or both (SelectAll). Dollar signs mark placeholders. In \texttt{\$texts}, reviews appear one per line, numbered from 1.}
    \label{tab:SST-2-prompt-template}
\end{thesisdisplay}

\paragraph{Reasoning-Related Tasks} We first test on all the reasoning problems in each benchmark to establish LLM SPP baselines. Two MPE tasks are designed, i.e., single-source and mixed-source multi-problem reasoning, or \textbf{MultiReason$^{\mathrm{SS}}$} and \textbf{MultiReason$^{\mathrm{MS}}$}. For both tasks, we bundle multiple reasoning problems together with an indexed prefix ``Qi: ,'' where i is the index of each problem starting from ``Q1.'' We use two headers, namely, ``Questions,'' before the bundled questions, and ``Answers,'' before answers to be generated by LLMs. Unlike prompts designed for classification-related tasks, there is no shared task description, since each question already describes its own unique problem to be solved.

\subsubsection{ZeMPE Composition}

We define task size $n$ as the number of classification or reasoning problems included in a prompt. We construct a multi-problem prompt with all problems sampled from the same benchmark, except for MultiReason$^{\mathrm{MS}}$ where we sample one question from each of $k$ reasoning benchmarks to construct an $k$-problem prompt. In total, ZeMPE comprises 53,100 zero-shot multi-problem prompts containing classification and reasoning problems.

\paragraph{Classification-Related Tasks} For each classification benchmarks, we consider 5 task sizes and ensure that each task size has 100 distinct prompt instances: 5, 10, 20, 50, and 100 for single-text benchmarks and 3, 5, 10, 20, and 50 for text-pair benchmarks. To isolate the effect of task size, a larger task size only differs from a smaller one by having additional problems given a benchmark; and to isolate the effect of task, different MPE tasks share the same sets of problems given a task size and a benchmark. In total, this results in 13,500 prompts for classification-related MPE tasks.

\paragraph{Reasoning-Related Tasks} For reasoning, we also construct variants with a zero-shot CoT instruction \citep{zeroShotCoT}. Inspired by \citet{cheng-etal-2023-batch} as well as to control for the number of prompts generated, we consider smaller task sizes from 2 to 10. To ensure a reliable evaluation (e.g., sufficient parsable outputs), we increase the number of prompts from 100 to 300 for each benchmark/task size combination.

For each reasoning benchmark, we consider task sizes 2, 5, and 10 for MultiReason$^{\mathrm{SS}}$. To robustly examine an LLM's performance on mixed-source prompts, we create 6 distinct benchmark combinations based on the 12 benchmarks, each consisting of 10 different benchmarks. For each benchmark combination, we consider the first 2, 4, 6, 8, and 10 benchmarks (also equals the respective task sizes) in the combination for MultiReason$^{\mathrm{MS}}$. We also control the effects of task size and task with careful sampling, similar to what we did above. This results in 21,600 and 18,000 prompts for MultiReason$^{\mathrm{SS}}$ and MultiReason$^{\mathrm{MS}}$, respectively.

\subsection{Performance Metric}

We measure the average per-problem accuracy (PPA) to unify the evaluation across all proposed tasks. PPA, defined in Equation~\ref{eqn:ppa}, is the proportion of correct answers to $n$ problems in each prompt or, in the case of SelectOne, in each set of directly related prompts targeting different class labels.

\begin{equation}\label{eqn:ppa}
  \mathrm{PPA} = \frac{1}{n} \sum_{i=1}^{n} \delta(I(P_i), A_i)
\end{equation}

\noindent where $I(P_i)$ is the inferred LLM-generated answer to the $i${th} problem in the input prompt, $A_i$ is the ground truth, and $\delta(i,j)=1$ iff $i=j$ and 0 otherwise.

For SelectOne and SelectAll, $I(P_i)$ depends on where the model assigns index $i$ across all labels. In addition to assigning the wrong label, the model can assign more than one label (a contradiction error) or omit the index entirely (a non-excluded middle error).

For MultiReason$^{\mathrm{MS}}$, each batch contains one problem per included benchmark. For a given model and prompting condition, we average the single-problem accuracies of the $k$ included benchmarks to obtain the expected PPA for the batch configuration. We also compare the accuracy on each benchmark's questions in the mixed batches with that benchmark's own single-problem accuracy under the same model and prompting condition.

For classification, we use Mann--Whitney U tests to assess significance and Cohen's $d$ \citep{cohen1969statistical} to measure effect size.

\section{Classification and Index Selection\label{sec:clfResults}}

\begin{figure}[!htbp]
    \centering
    \includegraphics[width=\linewidth]{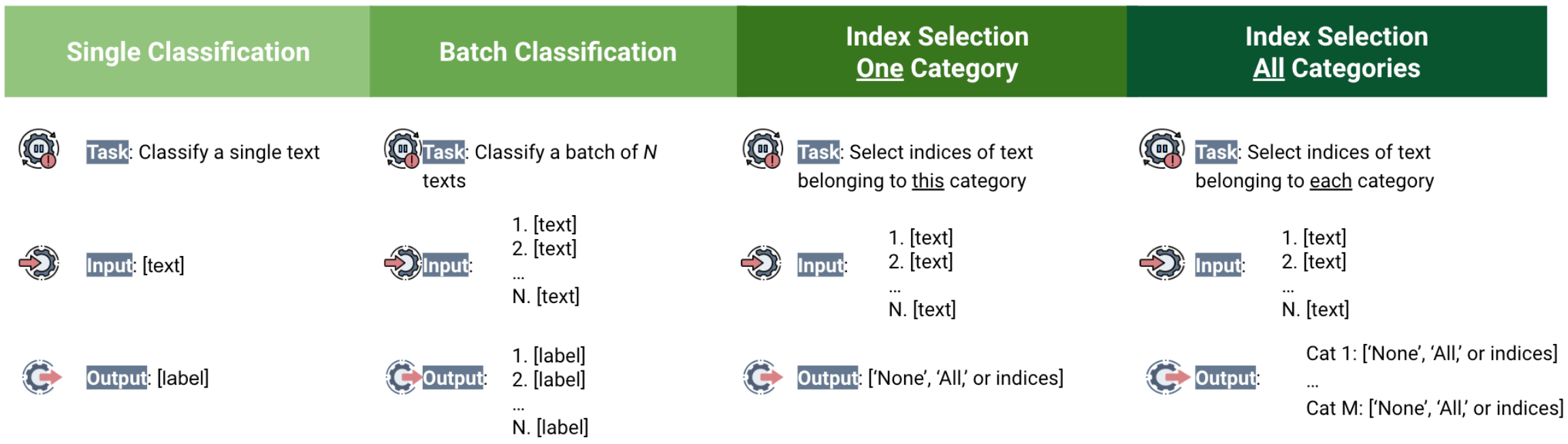}
    \caption[Prompt and response formats for four classification tasks]{Instructions, inputs, and outputs for four classification tasks, from left to right. SingleClf returns one label for one text. BatchClf returns one label per text in a batch of $N$ texts. SelectOne returns the indices for one requested class, and SelectAll returns an index list for each class. The labels \texttt{None} and \texttt{All} stand for no indices and every index, respectively.}
    \label{fig:tasks-illustration}
\end{figure}

We evaluate seven LLMs with greedy decoding on all four classification tasks: Vicuna \citep[13B,][]{vicuna2023}, Mistral 7B \citep{jiang2023mistral}, Mixtral 8x7B \citep{jiang2024mixtral}, Llama-3 8B and 70B \citep[Instruct,][]{dubey2024llama3herdmodels}, GPT-3.5, and GPT-4 \citep{openai2023gpt4}. See Appendix~\ref{app:llmDetails} for the details about the LLMs used. Figure~\ref{fig:tasks-illustration} illustrates the four task formats.

\subsection{Single and Batch Classification}

 Although the BatchClf accuracy generally declines as the task size increases (Fig~\ref{fig:overallAvgAccuEachBenchmark}), all 7 LLMs achieve accuracy of at least 90\% that of SingleClf across the benchmarks most of the time (see Table~\ref{tab:batchClfAccVersusSingleClfAcc} in Appendix~\ref{app:clfResults}). Overall, the SingleClf accuracy for the 7 LLMs on the 6 benchmarks is 75.5\% and the BatchClf accuracy is 72.3\%, a drop of 3.2 percentage points.

\begin{thesisdisplay}{figure}
    \centering
    \thesisgraphicpanel[1.000\linewidth]{0.0000}{0.1700}{0.4910}{0.0000}{figures/average_accuracy_of_the_7_llms_on_the_4_tasks_across_task_sizes.png}\par
    \thesisgraphicpanel[0.965\linewidth]{0.5090}{0.1700}{0.0000}{0.0000}{figures/average_accuracy_of_the_7_llms_on_the_4_tasks_across_task_sizes.png}\par
    \thesisgraphicpanel[0.815\linewidth]{0.3150}{0.0000}{0.2700}{0.8300}{figures/average_accuracy_of_the_7_llms_on_the_4_tasks_across_task_sizes.png}\par
    \caption[Mean accuracy by classification task, benchmark, and batch size]{Per-problem accuracy (\%) averaged across seven language models. Each panel is one benchmark. The dashed line is SingleClf (one item per prompt). The other lines show BatchClf (one label per item), SelectOne (indices for one class), and SelectAll (indices for all classes) as the number of items per prompt increases.}
    \label{fig:overallAvgAccuEachBenchmark}
\end{thesisdisplay}

Figure~\ref{fig:fullResults} breaks down accuracy by model, benchmark, and batch size. On SNLI, almost all models perform better in BatchClf than in SingleClf across batch sizes 3--50. GPT-4 consistently achieves BatchClf accuracy near or above SingleClf accuracy across benchmarks and batch sizes.

\begin{thesisdisplay}{figure}
    \centering
    \includegraphics[width=\linewidth]{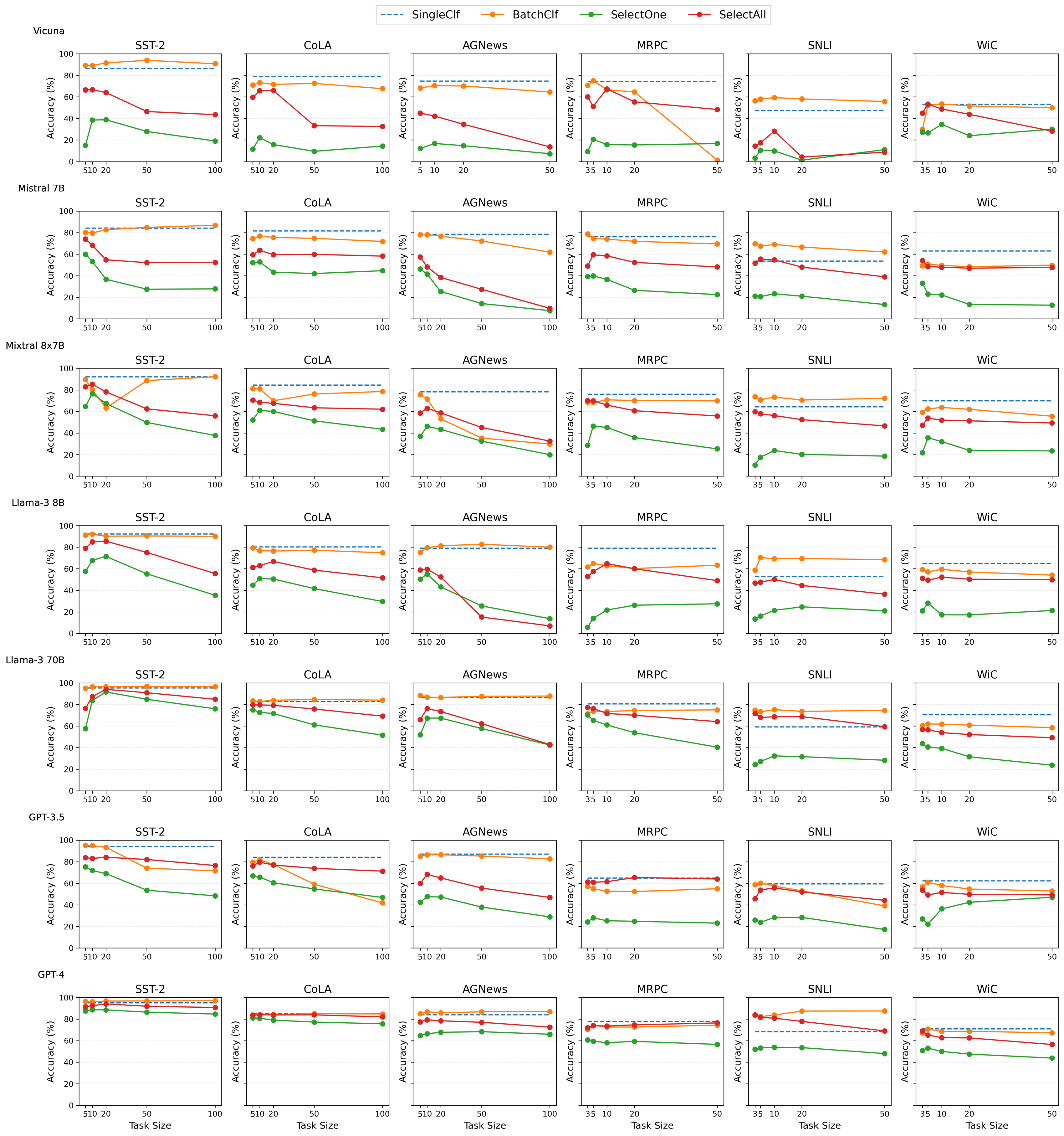}
    \caption[Full classification accuracy by model, benchmark, and batch size]{Per-problem accuracy (\%) by model (rows), benchmark (columns), and batch size. The dashed line shows single-item labeling (SingleClf). Solid curves show one label per item (BatchClf) or lists of item indices for one class (SelectOne) or all classes (SelectAll). Vicuna's size-100 AGNews prompt exceeded its context window.}
    \label{fig:fullResults}
\end{thesisdisplay}

\paragraph{Inference cost.} Single-problem prompting can waste input tokens by redundantly repeating a shared task instruction. Multi-problem prompting reduces this redundancy, and this saving is larger the more problems are combined in a single prompt. Because performance tends to decline slowly as the number of tasks increases, this yields a favorable cost-accuracy ratio as the batch size increases (Fig~\ref{fig:costAccuRatio}).

\begin{thesisdisplay}{figure}
    \centering
    \thesisgraphicpanel[1.000\linewidth]{0.0000}{0.1800}{0.4910}{0.0000}{figures/llm_cost_accu_ratio.png}\par
    \thesisgraphicpanel[0.965\linewidth]{0.5090}{0.1800}{0.0000}{0.0000}{figures/llm_cost_accu_ratio.png}\par
    \thesisgraphicpanel[1.000\linewidth]{0.0900}{0.0000}{0.0500}{0.8200}{figures/llm_cost_accu_ratio.png}\par
    \caption[Inference cost per unit of accuracy for single and batch classification]{Inference cost divided by per-problem accuracy, by benchmark and number of items per prompt. Cost is the mean input plus output token count per classification. Size~1 is SingleClf, and larger sizes are BatchClf. Colored curves show individual models and the black curve aggregates the seven models. Lower ratios indicate better efficiency. The MRPC vertical axis is logarithmic.}
    \label{fig:costAccuRatio}
\end{thesisdisplay}

We only encountered two outliers, Vicuna on MRPC with task size 50 where the average input is 3,645 tokens and the context window is 4,096 tokens, and Mixtral 8x7B at $\geq$ 50 on AGNews. The choice of batch size depends on the accuracy and cost requirements of the application.

To illustrate, we choose for each model/task combination the largest BatchClf task size that achieves at least 95\% SingleClf accuracy for that pair. We observe that the estimated savings range from 30.7\% to 82.0\% (see Fig~\ref{fig:saving} in Appendix~\ref{app:clfResults}).

\paragraph{Batch classification errors.} Given the strong BatchClf results, two natural questions arise: do LLMs make similar errors under MPP and how do their errors distribute across positions? For each one of the 180 LLM/benchmark/task size combinations, we use chi-squared tests to compare the proportional error distribution across class labels under SingleClf and BatchClf and compute the cumulative error density by position under BatchClf. We observe that (1) only in 9 out of 180 (or 5\%) cases, error labels are distributed significantly differently between SingleClf and BatchClf ($p < 0.05$); and (2) surprisingly, LLMs typically do not display a clear positional bias or a serial position effect as known in psychology \cite{Murdock1962}, when solving sufficiently many problems at once (Fig~\ref{fig:overall-error-pos-distribution}).

\begin{thesisdisplay}{figure}
    \centering
    \thesisgraphicpanel[1.000\linewidth]{0.0000}{0.1300}{0.4930}{0.0000}{figures/cumulative_err.png}\par
    \thesisgraphicpanel[0.972\linewidth]{0.5070}{0.1300}{0.0000}{0.0000}{figures/cumulative_err.png}\par
    \thesisgraphicpanel[1.000\linewidth]{0.0720}{0.0000}{0.0430}{0.8700}{figures/cumulative_err.png}\par
    \caption[Cumulative batch classification errors by input position]{Cumulative share of errors at or before each input position when models label a batch of texts (BatchClf). The dashed line is uniform error placement. Curves above it concentrate errors earlier in the prompt, and curves below it concentrate errors later. Size~3 averages over the three text-pair benchmarks, size~100 over the three single-text benchmarks, and the other sizes over all six.}
    \label{fig:overall-error-pos-distribution}
\end{thesisdisplay}

This is in contrast to previous studies based on single-problem prompts where LLMs are found to be better at using information from the beginning (primacy bias) or the end (recency bias) of the prompt \cite{liu2024, levy2024task}.

\subsection{Index Selection}
For the same sets of texts, BatchClf generally outperforms both selection tasks, even at batch sizes of three or five. The gaps tend to widen as batch size increases, although their trajectories vary by benchmark (Figure~\ref{fig:overallAvgAccuEachBenchmark}). The mean accuracy gaps are 32.0 percentage points for SelectOne and 12.1 for SelectAll. SelectAll outperforms SelectOne by 19.9 percentage points on average. All three differences are statistically significant, with absolute Cohen's $d$ values of at least 0.8 (Table~\ref{tab:calibrations}).

\begin{thesisdisplay}{table}
    \centering
    \normalsize

\begin{tabular}{l|p{.20\linewidth}p{.20\linewidth}p{.20\linewidth}}
\toprule
{} &  BatchClf vs  \newline SelectOne &  BatchClf vs \newline SelectAll &  SelectOne vs \newline SelectAll \\
\midrule
Mean Acc Dif &                  32.0 &                  12.1 &                  -19.9 \\
Std Dev      &                  16.9 &                  15.3 &                   12.0 \\
Cohen's $d$    &                   1.8 &                   0.8 &                   -1.0 \\
\bottomrule
\end{tabular}

    \caption[Pairwise differences in classification accuracy]{Mean and standard deviation of per-item accuracy differences across classification conditions, in percentage points (first task minus second). BatchClf labels each item. SelectOne and SelectAll list indices for one class and all classes, respectively. All three differences are statistically significant, with large standardized effects ($|d|\geq 0.8$).}
    \label{tab:calibrations}
\end{thesisdisplay}

Figure~\ref{fig:avgResultsEachLLM} shows the accuracy of each model averaged across the six benchmarks. The detailed results in Figure~\ref{fig:fullResults} include exceptions to the overall ordering of the three multi-problem tasks, such as Vicuna on MRPC at batch size 50.

\begin{thesisdisplay}{figure}
    \centering
    \includegraphics[width=\textwidth]{../paper01_multi_problem_limitations/figures/average_accuracy_on_the_4_tasks_for_the_7_llms.png}
    \caption[Classification accuracy averaged across benchmarks]{Per-problem accuracy (\%) averaged over six benchmarks. Bars compare labeling one item (SingleClf) or a batch (BatchClf) with listing indices for one class (SelectOne) or all classes (SelectAll). The \emph{Overall} group also averages across models.}
    \label{fig:avgResultsEachLLM}
\end{thesisdisplay}

Figure~\ref{fig:selection_tasks_comparison} shows that SelectOne produces more duplicate and missing index assignments than SelectAll. These error types occur in different proportions across models. In SelectOne, the response for each label is generated independently. In SelectAll, each assignment can condition on earlier assignments in the same response.

\begin{thesisdisplay}{figure}
    \centering
    \thesisgraphicpanel[1.000\linewidth]{0.0000}{0.1700}{0.4220}{0.0000}{figures/selection_tasks_comparison.png}\par
    \thesisgraphicpanel[0.730\linewidth]{0.5780}{0.1700}{0.0000}{0.0000}{figures/selection_tasks_comparison.png}\par
    \thesisgraphicpanel[0.747\linewidth]{0.2860}{0.0000}{0.2820}{0.8300}{figures/selection_tasks_comparison.png}\par
    \caption[Duplicate and missing index assignments in SelectOne and SelectAll]{Mean counts of index-assignment errors per batch, averaged over the classification benchmarks tested at each batch size. Each panel shows one model. Crosses mark contradictions (an index assigned to multiple classes) and open circles mark omissions (an index assigned to no class, labeled Non-Excluded Middles). Green is SelectOne, with a separate request for each class, and red is SelectAll, with all classes requested together.}
    \label{fig:selection_tasks_comparison}
\end{thesisdisplay}

\subsection{Classification Follow-up Experiments\label{sec:follow-up}}

\begin{figure}[!htbp]
    \centering
    \includegraphics[width=\linewidth]{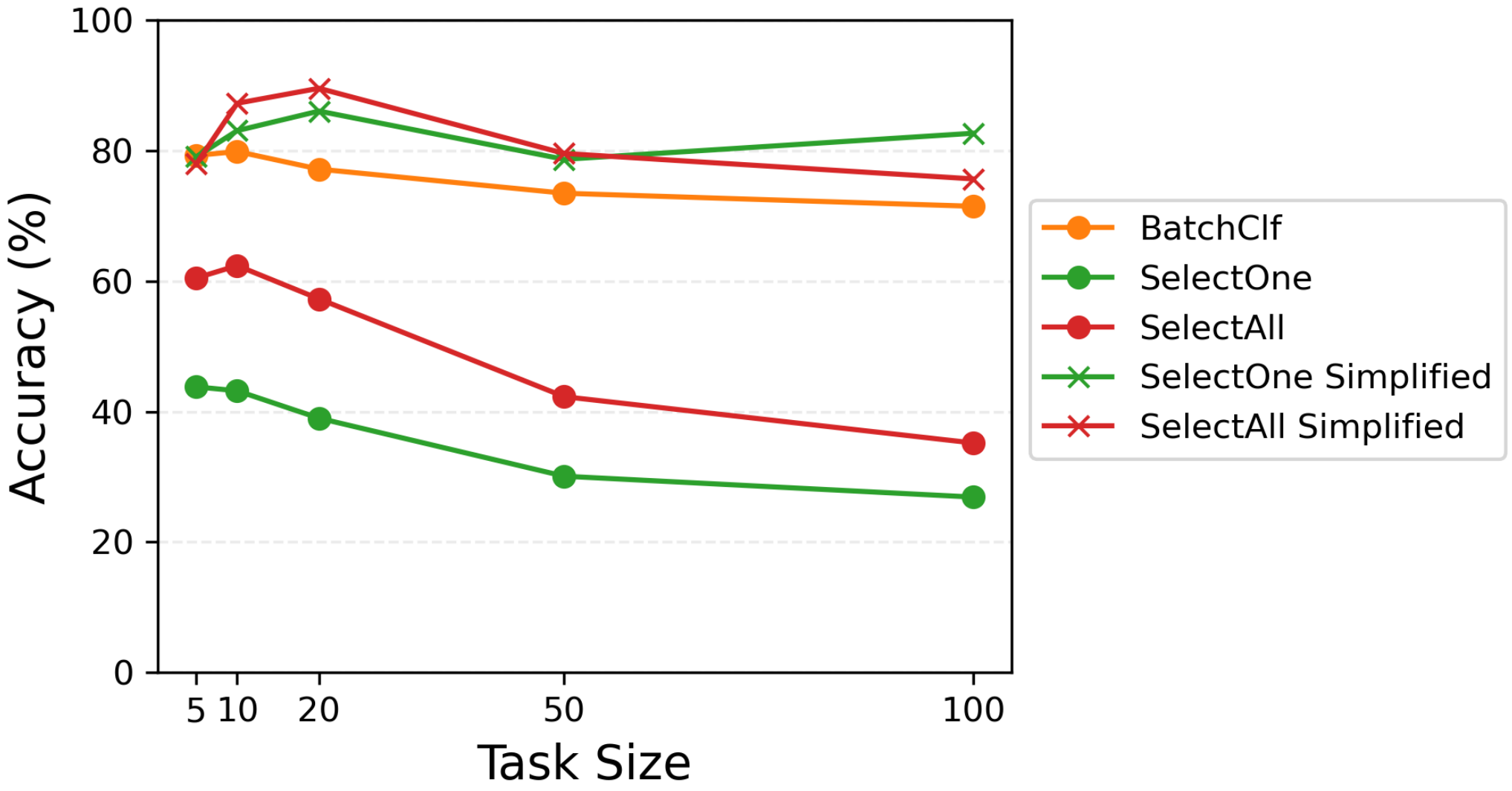}
    \caption[Mean AGNews accuracy in the gold-label control]{Mean per-item accuracy across seven language models on AGNews by number of items per prompt. Filled circles show classification from text by labeling each item (BatchClf) or listing item indices for one class (SelectOne) or all classes (SelectAll). Crosses show the two simplified selection tasks, which supply the correct topic labels in place of the texts and score only the resulting index assignments.}
    \label{fig:simplified-index-selection-results}
\end{figure}

\paragraph{Gold-label control.} To examine whether the selection gap reflects difficulty with index selection itself, we replace the AGNews texts with their gold labels and ask models to select indices under the same two task formats. All seven models perform better on these simplified tasks, and Llama-3 70B, GPT-3.5, and GPT-4 approach 100\% accuracy across task sizes. The SelectOne--SelectAll gap largely disappears. Figure~\ref{fig:simplified-index-selection-results} summarizes the results. This comparison suggests that the tested models have particular difficulty combining classification with index selection. Appendix~\ref{app:follow-up} reports the detailed results.

\paragraph{One-shot chain of thought.} We provide an example that classifies all items before selecting indices, using batches of 10 across the six classification benchmarks. Mean accuracy increases by 3.1 percentage points for SelectOne and 1.0 percentage point for SelectAll. The gains vary by model, and the overall ordering of the three tasks persists in Table~\ref{tab:CoTResults}.

\begin{table}[]
    \normalsize
    \centering

\begin{tabular}{lrrrrr}
\toprule
Task &  SelectOne &  + CoT &  SelectAll &  + CoT &  BatchClf \\
Model        &            &                &            &                &           \\
\midrule
Vicuna       &       23.0 &           25.8 &       53.2 &           57.6 &      68.7 \\
Mistral 7B   &       38.3 &           47.5 &       56.8 &           60.5 &      71.2 \\
Mixtral 8x7B &       47.4 &           38.7 &       65.1 &           58.4 &      73.4 \\
Llama-3 8B   &       39.0 &           41.8 &       62.4 &           59.0 &      73.3 \\
Llama-3 70B  &       59.4 &           67.1 &       72.9 &           79.2 &      79.4 \\
GPT-3.5      &       45.5 &           47.5 &       66.7 &           66.3 &      71.9 \\
GPT-4        &       66.3 &           71.8 &       78.8 &           81.8 &      81.9 \\ \midrule
Overall      &       45.5 &           48.6 &       65.1 &           66.1 &      74.3 \\
\bottomrule
\end{tabular}
    
    \caption[Effect of one worked example on index selection]{Mean per-item accuracy (\%) across six classification benchmarks with ten items per prompt. SelectOne lists indices for one class and SelectAll for all classes. Each +CoT column adds one worked example that labels items before selecting indices. BatchClf labels each item directly. Overall averages the seven models.}
    \label{tab:CoTResults}
\end{table}

\paragraph{Two-shot prompting.} We add two exemplars to the CoLA prompts and use a batch size of five for the multi-problem tasks. SelectOne drops from 58.1\% to 25.2\% on average. BatchClf also drops, and its mean accuracy falls below SelectAll in this setting. This comparison shows that the zero-shot ordering can change when exemplars are added. Table~\ref{tab:few-shot-results} in Appendix~\ref{app:follow-up} gives the results by model.

\paragraph{SST-2 sentiment-pair check.} We construct 1,000 distinct, label-balanced text pairs from SST-2 and ask whether each pair shares the same sentiment. We apply the same setup as for the other text-pair benchmarks. The results generally reproduce the main classification pattern on a new task built from familiar texts. Figure~\ref{fig:sst-2-inf-results} in Appendix~\ref{app:follow-up} gives the full results.

\section{Single-Source and Mixed-Source Reasoning\label{sec:reasonResults}}

The classification experiments vary how models return answers for the same set of texts. Here we keep the overall prompt structure fixed and vary whether the problems in a batch come from one benchmark or several. We evaluate GPT-3.5 and Llama-3 70B with greedy decoding. We test zero-shot CoT with GPT-3.5, since Llama-3 70B often generates reasoning steps without an explicit instruction to do so.

\subsection{Single-Source Reasoning}

On several benchmarks, both models answer batches of same-source problems with accuracy near or above their single-problem baselines, a pattern similar to that reported by \citet{cheng-etal-2023-batch}. The effect of batch size varies considerably across benchmarks (Figure~\ref{fig:reasoning-results}A). For example, Llama-3 70B stays near 82\% on CommonsenseQA across the tested sizes. On Object Tracking, its accuracy falls from about 96\% with one question to about 38\% with five. The other six benchmarks are reported in Appendix~\ref{app:reasonResults}.

\begin{thesisdisplay}{figure}
    \centering
    \thesisgraphicpanel[1.000\linewidth]{0.0000}{0.5440}{0.45967}{0.0000}{figures/reasoning-results.png}\par
    \hspace*{0.1468\linewidth}\thesisgraphicpanel[0.8532\linewidth]{0.5390}{0.5440}{0.0000}{0.0470}{figures/reasoning-results.png}\par
    \thesisgraphicpanel[1.000\linewidth]{0.0000}{0.0840}{0.45967}{0.4620}{figures/reasoning-results.png}\par
    \hspace*{0.1468\linewidth}\thesisgraphicpanel[0.8532\linewidth]{0.5390}{0.0840}{0.0000}{0.5040}{figures/reasoning-results.png}\par
    \thesisgraphicpanel[0.960\linewidth]{0.2700}{0.0000}{0.1760}{0.9160}{figures/reasoning-results.png}\par
    \caption[Single-source and mixed-source reasoning accuracy]{Per-question accuracy (\%) by prompt size for GPT-3.5 and Llama-3 70B. (A) Each batch draws questions from a single benchmark. Panels show six benchmarks. (B) Each batch draws one question per included benchmark. Panels show six benchmark mixtures. Observed accuracy (dots) is compared with the mean single-problem accuracy on the same benchmarks (crosses). Dashed curves use a zero-shot chain-of-thought (CoT) instruction with GPT-3.5.}
    \label{fig:reasoning-results}
\end{thesisdisplay}

\subsection{Mixed-Source Reasoning}

Figure~\ref{fig:reasoning-results}B plots observed and expected accuracy averaged across the benchmarks in each version at each batch size. To assess how broadly the decline occurs, we also compare each constituent benchmark's mixed-source accuracy with its corresponding single-problem accuracy. Counting each benchmark separately gives $3 \times 6 \times (2 + 4 + 6 + 8 + 10) = 540$ comparisons across six versions and three model and prompting conditions (GPT-3.5 with and without an explicit CoT instruction and Llama-3 70B without one).

Observed accuracy is lower in 81.7\% of those benchmark-level comparisons, with a mean shortfall of 13.5 percentage points (SD 12.7). In the remaining 18.3\%, observed accuracy is higher by an average of 2.9 points (SD 2.5). Lower accuracy also occurs in some batches of two or four problems. Those small-batch results concern the particular mixtures in Table~\ref{tab:mixed-source-combinations} of Appendix~\ref{app:reasonResults}.

\subsection{Zero-Shot Chain of Thought}

Zero-shot chain-of-thought prompting, which has been shown to improve single-problem reasoning \citep{zeroShotCoT}, generally improves GPT-3.5's accuracy on both same-source and mixed-source batches (Figure~\ref{fig:reasoning-results}).\footnote{\citet{cheng-etal-2023-batch} also report benefits from few-shot chain-of-thought prompting for batches of problems.}

\section{Exploratory Model-Level Comparisons\label{sec:factors}}

The preceding experiments examine how multiple problem handling varies with task formulation and problem composition. We now examine how this capability varies across models that differ in training, architecture, and size.

The main experiments use instruction-tuned decoder-only models. For comparison, we also test the following models with greedy decoding: (1) three FLAN-T5 models \cite{chung2022scaling}, i.e., Large, XL, XXL; and (2) three pretrained LLMs, i.e., Llama-3 8B \citep[Base,][]{dubey2024llama3herdmodels}, GPT-3 1.3B, and GPT-3 175B \cite{brown2020language}. We run these 6 LLMs on CoLA at task sizes 1 and 5 under zero-shot settings with results shown in Table~\ref{tab:modelDesignDecisionsResults}.

\begin{thesisdisplay}{table}
    \centering
\setlength{\emergencystretch}{1em}
    \normalsize

\begin{thesisfittable}
\begin{tabular}{l|rrr}
\toprule
{} &  SingleClf &  BatchClf & Avg \# Answers \\
\midrule
Llama-3 8B (Instruct) & 80.5 & 79.4 & 5.0 \\
GPT-3.5 & 84.2 & 79.6 & 5.0 \\ 
\midrule 
Llama-3 8B (Base) &                   78.5 &                  60.6 & 5.04 \\
GPT-3 1.3B     &                  63.0 & 0.0  & 0.03               \\
GPT-3 175B  &                   66.6 &                  64.4 & 5.08 \\ \midrule
FLAN-T5-Large (0.78B) &  76.0 &                  NA & 1.0 \\
FLAN-T5-XL (3B) &  80.2 &                  NA & 1.0 \\
FLAN-T5-XXL (11B) &  78.2 &                  4.0 & 1.2 \\
\bottomrule
\end{tabular}
\end{thesisfittable}

    \caption[Single-item and batch classification on CoLA]{Grammatical acceptability accuracy (\%) on CoLA with one sentence (SingleClf) or five sentences (BatchClf) per prompt. The last column gives the mean number of answers per batch, with five expected. NA marks models that returned only one answer per batch on average.}
    \label{tab:modelDesignDecisionsResults}
\end{thesisdisplay}

Experiments with Coin Flips show similar results, but the LLM outputs are less meaningful, as discussed in Appendix~\ref{app:factors}. We make the following observations from Table~\ref{tab:modelDesignDecisionsResults}.

\paragraph{Instruction tuning.} On the CoLA batch task, the two instruction-tuned decoder-only models in Table~\ref{tab:modelDesignDecisionsResults} score higher than the base models listed alongside them. However, unlike what \citet{laskar-etal-2023-systematic} suggests, instruction tuning may not be a necessary condition for MPP, since both Llama-3 8B and GPT-3 175B can perform reasonably well in BatchClf on CoLA.

\paragraph{FLAN-T5 can barely respond to MPP, regardless of model sizes.} We suspect that this may not be due to their encoder-decoder structures, but other factors such as training data and reinforcement learning from human feedback \cite{rlhf}, which FLAN-T5 models lack. We leave it for future investigation.

\paragraph{Scaling model size seems helpful.} With other factors being identical, larger models appear to perform better than the smaller ones under MPP. For example, FLAN-T5-Large is outperformed by both FLAN-T5-XL and -XXL. Furthermore, while GPT-3 1.3B and FLAN-T5-XL can perform SingleClf close to or even better than GPT-3 175B and FLAN-T5-XXL, only the larger models can do BatchClf to varying extents--the two smaller models cannot do the task at all.

\paragraph{Final remark.} These comparisons associate instruction tuning with better batch performance on CoLA. The models also differ in training and architecture, so the comparisons leave the contributions of those factors unresolved.

\begingroup
\setlength{\emergencystretch}{1em}
\section{Summary of the Dissertation}

This dissertation advances human-centered evaluation of large language models (LLMs) and their multimodal variants through six studies of everyday yet foundational language activities. Human-centered evaluation connects tasks and success criteria to the activities people need models to support. The studies move from controlled evaluations of language understanding and reasoning to practical writing needs and visual reference through dialogue. Across these domains, they contribute task formulations, benchmarks, and corpora; scalable and interpretable evaluation frameworks; and comparative evidence of model capabilities and limitations.

\subsection{Part I: Multi-Problem Reasoning}

Chapter~3 develops multi-problem evaluation to examine how LLMs handle several problems in a single context and respond to task reformulations. The results show that batching problems from a single source can retain performance close to single-problem prompting. For classification, suitably chosen batch sizes also reduce input and output tokens per problem, used as a proxy for inference cost. This makes multi-problem prompting a useful approach when batch size is chosen with attention to accuracy and cost.

The evaluations also reveal difficulties under particular changes to the task. Returning text indices grouped by class is substantially harder than assigning a label to each text. The simplified gold-label control in Chapter~3 helps investigate this gap: models perform much better when classification is removed and the correct labels are supplied, indicating difficulty in combining classification with index selection. The reasoning experiments identify a separate performance decline when a prompt mixes reasoning problems from different benchmarks. Together, the studies show how reformulating and composing existing problems can expose demands that single-problem evaluations leave unexplored.

\subsection{Part II: Writing Competence}

Chapters~4 and~5 evaluate two practical roles for writing assistance: analytic assessment and personalized generation. Chapter~4 provides evidence that LLMs can generate reasonably good and generally reliable multi-dimensional assessments of graduate-level literature reviews by second-language writers of English. Their feedback addresses writing problems across criteria, including organization and citation practices as well as grammar. Eliciting feedback for each criterion separately tends to produce more specific comments and corrections. The chapter introduces a problem-focused framework for evaluating feedback comments, called ProEval. It complements the analysis of scoring reliability by systematically examining the writing problems identified in comments, their specificity, associated suggestions or corrections, and correction relevance.

Chapter~5 finds that providing examples of an author's writing generally improves stylistic fidelity over generation from the same content summary alone. The extent to which models reproduce individual writing styles, however, varies across genres and evaluation measures. On the Blog dataset, for example, GPT-4o achieves high style accuracy with five examples, yet the authorship verification model rarely attributes the generated text and the corresponding original to the same author. Additional examples and alternative example-selection strategies yield limited or measure-dependent gains.

\subsection{Part III: Visual Referential Communication}

Chapters~6 and~7 extend the investigation to visual reference through dialogue. Chapter~6 evaluates large vision-language models (LVLMs) as overhearers of spontaneous human referential exchanges. As human partners repeatedly refer to the same objects and establish common ground, models show no consistent improvement from access to additional preceding conversations. The corpus and evaluation make it possible to examine reference interpretation in the presence of evolving human descriptions and shared conversational history.

Chapter~7 moves from interpreting other people's exchanges to actively acquiring target information. Follow-up questions can improve grounding when they refine or repair an initial description. Reducing the initial information produces mixed results, while starting without a description under the yes/no/unclear-answer protocol remains difficult for every tested model relative to static matching from an informative description. Models ask the most questions in this condition, and their confidence frequently exceeds their accuracy. Together, the two studies highlight the importance of participation role and access to information when evaluating visual referential communication.

The multi-round follow-up in Chapter~7 finds improvements in some settings, whereas Chapter~6 finds no consistent benefit from additional overheard dialogue. The chapters use different models and inputs: Chapter~6 supplies complete transcripts, while Chapter~7 supplies extracted target descriptions and permits questions in interactive conditions. Improvements also occur under Chapter~7's static protocol, so active participation alone cannot explain the difference. The comparisons do not establish which changes account for the different results.

\section{Lessons for Human-Centered Evaluation}

The six studies yield lessons about how task design, information availability, and evaluation measures affect the interpretation of model performance. The following five lessons build on the principles introduced in Chapter~1, organizing findings across the research areas into practical considerations for evaluation design.

\subsection{Design Tasks around Meaningful Requirements of Use}

The first step in designing a human-centered evaluation is to specify what people use language to accomplish and which requirements of that activity the task should preserve. These requirements can differ even when the same materials are used. A reader may want a judgment about each text in a collection or a list of all texts that meet a particular criterion. The two requests involve the same classification decisions but differ in how the answers must be organized.

The intended use of a response also determines what counts as successful performance. For a set of questions with verifiable answers, we can assess the correctness of each answer. For open-ended writing tasks, the specificity of the feedback a student receives or the extent to which a draft resembles the author's own writing may be central to the assessment. In interactive visual grounding, we can verify whether the model identifies the intended object and also examine how it obtains the information needed to do so.

\subsection{Address Data Contamination through Task and Dataset Design}

The studies address data contamination through newly constructed task instances and previously unpublished evaluation materials. Multi-problem evaluation changes how existing problems are combined and how answers must be returned, while the writing-assessment and overhearing studies introduce corpora that were not publicly available when the evaluations were conducted. These choices reduce reliance on familiar benchmark instances and presentations. Their protection differs, however: new combinations do not eliminate possible exposure to component items, and new evaluation settings may still reuse public materials. Credibility therefore depends on reporting data provenance and task construction clearly, alongside the protocols and reference conditions used to interpret performance.

\subsection{Use Controlled Comparisons and Task-Specific Measures}

Comparisons are especially informative when they vary a specified task demand. Chapter~3 evaluates the same texts under labeling and index selection, then uses gold-label inputs to investigate selection without classification. The same chapter compares each reasoning benchmark's performance in a mixed-source prompt with its single-problem baseline. These designs reveal how problem composition and answer formulation affect performance.

The same approach supports interpretation in the writing and visual studies. Chapter~5 compares generation from the same content summary with and without author examples. Chapter~7 compares static matching with interaction beginning from the same description, then varies the amount of initial information. Such comparisons connect observed differences to explicit features of the evaluation.

The choice of measures determines which differences become apparent. In Chapter~4, for example, the scores an LLM assigns to an essay vary relatively little across interaction modes, while the specificity of its feedback varies considerably. A comparison based on scores alone would therefore overlook a difference of potential interest to a writer revising the essay.

Throughout this dissertation, we interpret relative differences in light of the levels of performance achieved under each condition. In Chapter~5, for example, the gain in style accuracy from providing writing samples tells us how much the examples help distinguish the intended author from other authors. To assess how closely the generated texts resemble the author's writing, we also examine their distances from the author's style model and compare them with those of the author's own texts.

\subsection{Assess the Use of Additional Information and Interaction}

Additional information or opportunities for interaction do not guarantee better performance. Across multi-problem evaluation, style imitation, and visual reference, the value of additional inputs depends on how they are organized and what models must do with them. More problems, author examples, or dialogue turns can introduce demands for selection, task composition, or information seeking alongside potentially useful context.

These observations motivate evaluating both information organization and the operations required to use it. Comparing these conditions helps distinguish gains from additional context from difficulties introduced by selection, task composition, or information seeking. The studies do not establish a shared internal mechanism for these difficulties.

\subsection{Test Findings across Conditions and Support Broader Evaluation}

Testing across models and materials helps establish which findings recur and where they depend on the evaluation setting. The studies examine multiple benchmarks, writing genres, visual contexts, and prompting or interaction conditions. Automated task construction and evaluation procedures make these comparisons feasible at a broader scale. Generalizability remains bounded by this coverage: recurring findings across the tested conditions support conclusions within those settings, while additional languages, populations, genres, and interaction contexts require further evaluation.

\section{Scope and Limitations}

\paragraph{Model Development and the Timing of Evaluation.} The evaluations include leading models available at the time of each study, alongside models selected to examine differences across families and sizes. This coverage provides evidence about advanced model capabilities at successive stages of development and supports comparisons across the tested systems. Individual results remain specific to the evaluated versions and conditions. The tasks, datasets, and evaluation procedures nevertheless provide a reusable basis for assessing subsequent progress as models continue to develop.

\paragraph{Task Coverage and Conditions of Use.} The studies primarily concern English-language tasks and cover a limited range of genres, populations, and interaction settings. The ecological validity of the findings depends in part on how closely these conditions correspond to those of actual use. In particular, the simulated Directors in Chapter~7 may respond to clarification questions differently from human partners.

\paragraph{Evaluation Measures and User Outcomes.} The measures we use characterize model outputs and behavior. Their relationship to outcomes for users remains an empirical question. A comment may identify a specific problem and suggest a relevant correction, for example, without the writer understanding why the change is needed or learning to address similar problems in subsequent writing.

\paragraph{Data Quality and Experimental Conditions.} Recombining benchmark items leaves open the possibility that models have encountered individual items or their solutions during training. Any annotation errors in the original benchmarks also carry over to the new tasks. The results remain subject to the choice of prompts, examples, and interaction protocols, only a subset of which we could examine in each study.

\paragraph{Behavioral Evidence and Mechanistic Explanation.} The controlled comparisons identify conditions under which performance changes, but several mechanisms may account for the same pattern. For example, a model that fails to identify an object after several exchanges may have asked uninformative questions, failed to integrate the answers, or misinterpreted the visual evidence. Matching accuracy alone cannot distinguish among these explanations.

\section{Future Directions}

\subsection{Extend Multi-Problem Evaluation to Natural Requests}

A useful next step is to connect controlled problem composition with naturally occurring requests containing several tasks. Future evaluations could vary problem number, task heterogeneity, ordering, and answer-organization requirements while retaining comparisons with the component tasks. This would help establish which features of a multi-problem request affect accuracy and inference efficiency. Further controls could separately examine classification, selection, and input--answer alignment, extending the diagnostic approach developed in Part~I.

\subsection{Evaluate Writing Assistance through Use and Interaction}

For writing assessment, future studies could examine how writers interpret generated feedback, which suggestions they adopt, and how their revisions change. Combining problem-focused comment analysis with revision outcomes would connect properties of the feedback to its practical value. For personalization, evaluations could incorporate authors' judgments of stylistic resemblance and usefulness alongside computational measures, and examine whether personalization transfers across genres and topics.

Both directions can be extended to sustained interaction. A writing assistant may clarify a writer's goals, respond to a revision, or adapt to feedback about personal style. Studying these exchanges would expand the current evaluations from individual assessment or generation requests to writing assistance that develops over time.

\subsection{Study Visual Grounding with Richer Interaction}

Chapter~7 already examines repeated reference using expressions from human--human dialogues. A next step is to study how human and model partners jointly develop new referring expressions through sustained interaction, and whether they retain and reuse these conventions in later exchanges. Comparing reuse with the same partner and transfer to a new partner would help examine the role of shared experience. Further evaluations could compare restricted and open-ended answers and use human as well as simulated partners in the Director role, providing target information and answering questions. Protocol-matched human and model comparisons would provide a clearer basis for assessing their respective performance.

More detailed analyses could examine the information gained from individual questions, how answers are incorporated into a target representation, and when a model decides that it has enough information to select an object. Connecting these processes with accuracy and confidence would help distinguish difficulties in visual matching from those in information seeking and synthesis.

\section{Concluding Remarks}

A recurring observation across the six studies is that the capabilities we attribute to LLMs depend in part on how we evaluate them. Models that perform well under one formulation of a task may struggle under another, and improvements according to one measure may be less apparent according to others. The significance of these differences depends on what people are trying to accomplish and the conditions under which they use language.

As LLMs continue to advance, understanding their capabilities will require attention to both the range of tasks they can perform and how well they meet the demands of human language use. Human-centered evaluation brings these questions together by taking people's purposes in using language as the starting point for selecting tasks and defining success.
\endgroup

\section{Implications for Human-Centered Evaluation}\label{sec:human-centered-implications}

People may pose several problems of the same or different types in a single prompt. For example, a student may submit an entire problem set to an LLM, and an instructor may ask it to assess an essay along several criteria, as in Chapter~\crossref{p03:ch:analytic-writing-assessment}. In their analysis of prompts from LMSYS-Chat-1M and WildChat, \citet{kolawole2025parallelprompt} identified 37,070 of the 358,000 prompts examined (10.3\%) as containing subtasks that could be performed in parallel. One such prompt asks for acceptability judgments for several English sentences, much like BatchClf on CoLA. The proportion reported in their study pertains to parallelizable requests in their sample. It provides no estimate of how frequently users combine problems from different sources as we do in ZeMPE.

Multiple judgments may also be implicit in a single question. Assessing a speaker's overall sentiment in a long conversation, for example, may involve tracking changes in sentiment across turns. MPE addresses one aspect of this activity, i.e., how well an LLM can make the individual judgments when presented with the relevant texts together. How the model integrates these judgments into an overall assessment is a separate question.

How users pose these problems may depend on what they intend to do with the answers. For example, a user interested only in the texts belonging to a particular class may ask the LLM for their indices. Our comparison of BatchClf with SelectOne and SelectAll suggests a simple alternative. The user could ask for a label for each text and then use a script to retrieve the indices associated with the desired label. For reasoning problems from different sources, the results for the two models we tested suggest that users may obtain more accurate answers by posing the questions separately.

For users who need a complete set of correct answers, per-problem accuracy alone can be misleading. Consider ten prompts with ten questions each. Suppose one LLM makes one error per prompt and another makes all ten errors on the same prompt. Both achieve 90\% per-problem accuracy. For the first LLM, every response contains an error. For the second, nine of the ten responses are entirely correct. Reporting the proportion of prompts answered entirely correctly alongside per-problem accuracy would indicate how often a user receives a complete set of correct answers.

\section*{Chapter-Specific Limitations}

The evaluations cover a finite set of models, benchmarks, and prompt formats. The reasoning results come from two models, and the few-shot classification results come from one benchmark at one batch size. Recombining existing examples can reduce exposure to exact prompts, but the individual examples and their labels may already be familiar to the models or contain annotation errors. The estimates of inference cost are based on token counts and, in the savings analysis, the pricing used in the original study. The model-level comparisons are exploratory because model families differ in training and architecture.

\beginchapterappendix
\section{LLM Details\label{app:llmDetails}}

We use a total of 13 LLMs in our study. Table~\ref{tab:llms} describes the specific versions for these LLMs and highlights their differences in terms of architecture, open weights, Supervised Fine-Tuning \citep[SFT,][]{wei2022finetuned}, and Reinforment Learning from Human Feedback \citep[RLHF,][]{rlhf} etc.

\begin{table*}[htb]
    \centering
    \footnotesize
    \setlength{\tabcolsep}{3pt}
    \begin{thesisfittable}
\begin{tabular}{llccccccc}
    \toprule
    Model & Version & Architecture & \shortstack{Open\\Weights} & SFT & RLHF & MoE & \shortstack{\#\\Parameters} & \shortstack{Context\\Length} \\ \midrule

    Vicuna \citep{vicuna2023} & v1.5 & decoder-only & \cmark &  \cmark & \xmark & \xmark & 13B & 4,096 \\ 
    
    Mistral 7B \citep{jiang2023mistral} & Instruct-v0.2 & decoder-only & \cmark & \cmark & \xmark & \xmark & 7B & 8,192 \\

    Mixtral 8x7B \citep{jiang2024mixtral} & Instruct-v0.1 & decoder-only & \cmark & \cmark & \xmark & \cmark & 47B & 8,192 \\

    Llama-3 8B \citep{dubey2024llama3herdmodels} & Instruct & decoder-only & \cmark & \cmark & \cmark & \xmark & 8B &  8,192\\

    Llama-3 70B \citep{dubey2024llama3herdmodels} & Instruct & decoder-only & \cmark & \cmark & \cmark & \xmark & 70B & 8,192 \\

    GPT-3.5 & turbo-0125 & decoder-only & \xmark & \cmark & \cmark & \xmark & Unknown & 16,385 \\
    
    GPT-4 \citep{openai2023gpt4} & turbo-2024-04-09 & decoder-only & \xmark & \cmark & \cmark & \xmark & Unknown & 128,000 \\

    GPT-3 1.3B \citep{brown2020language} & babbage-002 & decoder-only & \xmark & \xmark & \xmark & \xmark & 1.3B & 16,384 \\

    GPT-3 175B \citep{brown2020language} & davinci-002 & decoder-only & \xmark & \xmark & \xmark & \xmark & 175B & 16,384 \\

    Llama-3 8B \citep{dubey2024llama3herdmodels} & Base & decoder-only & \cmark & \xmark & \xmark & \xmark & 8B &  8,192 \\

    FLAN-T5 \citep{chung2022scaling} & Large & encoder-decoder & \cmark & \cmark & \xmark & \xmark & 0.78B &  512 \\

    FLAN-T5 \citep{chung2022scaling} & XL & encoder-decoder & \cmark & \cmark & \xmark & \xmark & 3B &  512 \\

    FLAN-T5 \citep{chung2022scaling} & XXL & encoder-decoder & \cmark & \cmark & \xmark & \xmark & 11B &  512 \\
    
    \bottomrule
    \end{tabular}
\end{thesisfittable}
    \caption{Details about the 13 LLMs used in the study. For Mixtral 8x7B, a Mixture of Experts (MoE) LLM, although each token has access to 47B parameters, but only uses 13B active parameters during inference.}
    \label{tab:llms}
\end{table*}

\subsection{LLM Output Parsing Code}

The LLM output parsing code contains over 200 lines of regular expressions to parse LLM outputs for the classification tasks. The code accounts for the following five variables during parsing: task type, benchmark, model, task size, and target label (for SelectOne). This is to ensure our code can handle cases when LLMs generate undefined labels, un-instructed explanations, or even wrong answer format (e.g., a non-JSON output for SelectOne and SelectAll).

Overall, our code achieves about 99.9\% overall parsing rate. The unparsable cases mostly come from SingleClf outputs where LLMs output undefined labels, such as ``Mixed'' or ``Neutral'' for SST-2. For BatchClf outputs, we implement a series of rules to extract both defined and undefined labels, because of the order of the extracted labels affects the final evaluation. For SelectOne and SelectAll, our code extracts JSON object, fixes cases where the JSON object has formatting issues, or extracts a series of text indices when there is no JSON object identified in the output.

\section{Classification-Related Results\label{app:clfResults}}

This section contains additional details for Section~\ref{sec:clfResults}. The prompt details for the experiments can be found in Appendix~\ref{app:prompts}.

\subsection{Single and Batch Classification}

Table~\ref{tab:batchClfAccVersusSingleClfAcc} reports how often each model reaches the indicated fraction of its corresponding SingleClf accuracy, across benchmarks and batch sizes.

\begin{table}
    \centering
    \small

\begin{tabular}{lrrr}
\toprule
{} &  > 90\% SCAcc &  > 80\% SCAcc &  > 75\% SCAcc \\
\midrule
Vicuna 13B   &             79.3 &             93.1 &             93.1 \\
Mistral 7B   &             76.7 &             83.3 &            100.0 \\
Mixtral 8x7B &             63.3 &             83.3 &             86.7 \\
Llama-3 8B   &             73.3 &             90.0 &            100.0 \\
Llama-3 70B  &             80.0 &            100.0 &            100.0 \\
GPT-3.5      &             56.7 &             83.3 &             90.0 \\
GPT-4        &            100.0 &            100.0 &            100.0 \\
\midrule
Overall      &             75.6 &             90.4 &             95.7 \\
\bottomrule
\end{tabular}
    \caption{Percent of time that BatchClf performance surpasses a threshold percent of SingleClf accuracy (SCAcc) across benchmarks.}
    \label{tab:batchClfAccVersusSingleClfAcc}
\end{table}

\subsection{Estimated Cost Savings}

\begin{figure}[!htbp]
    \centering
    \includegraphics[width=\linewidth]{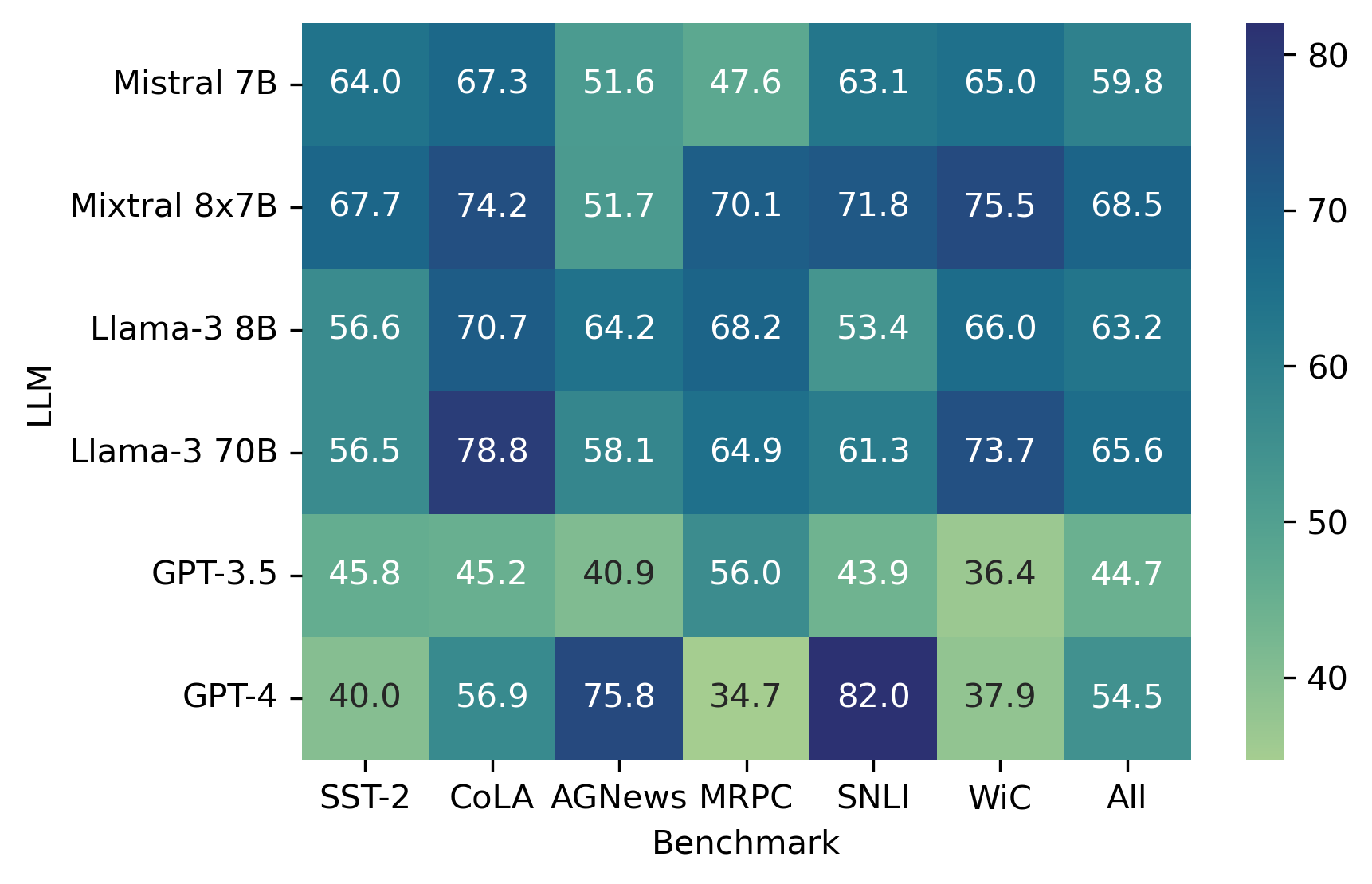}
    \captionof{figure}[Estimated cost savings from batch classification]{Estimated percentage savings per classification relative to SingleClf. Each model--benchmark cell uses the largest BatchClf size that retains at least 95\% of that pair's SingleClf accuracy. The cost estimate weights input and output token counts by provider prices at the time of evaluation. The \emph{All} column summarizes the six benchmarks. Darker cells show larger savings.}
    \label{fig:saving}
\end{figure}

Fig~\ref{fig:saving} shows the cost saving rate for each model/task pair at the largest BatchClf task size that achieves at least 95\% SingleClf accuracy for that pair.

\clearpage
\subsection{Positional Errors under BatchClf}

Fig~\ref{fig:positionalErrorsFullResults} shows the full results regarding the positional errors 7 LLMs make across benchmarks and task sizes. We note that (1) distribution of the positional errors becomes more random (or even) as the task size increases for all LLMs; (2) in most cases, the positional errors distribute nearly randomly, showing no evidence of obvious positional biases, if any; (3) some LLMs may display more severe positional biases on some benchmarks with a certain task size, such as GPT-3.5 on SST-2 with task size 50, but overall this is rare.

\begin{thesisdisplay}{figure}
    \centering
    \renewcommand{\thesisfloatheight}{0.83\textheight}
    \includegraphics[width=\linewidth]{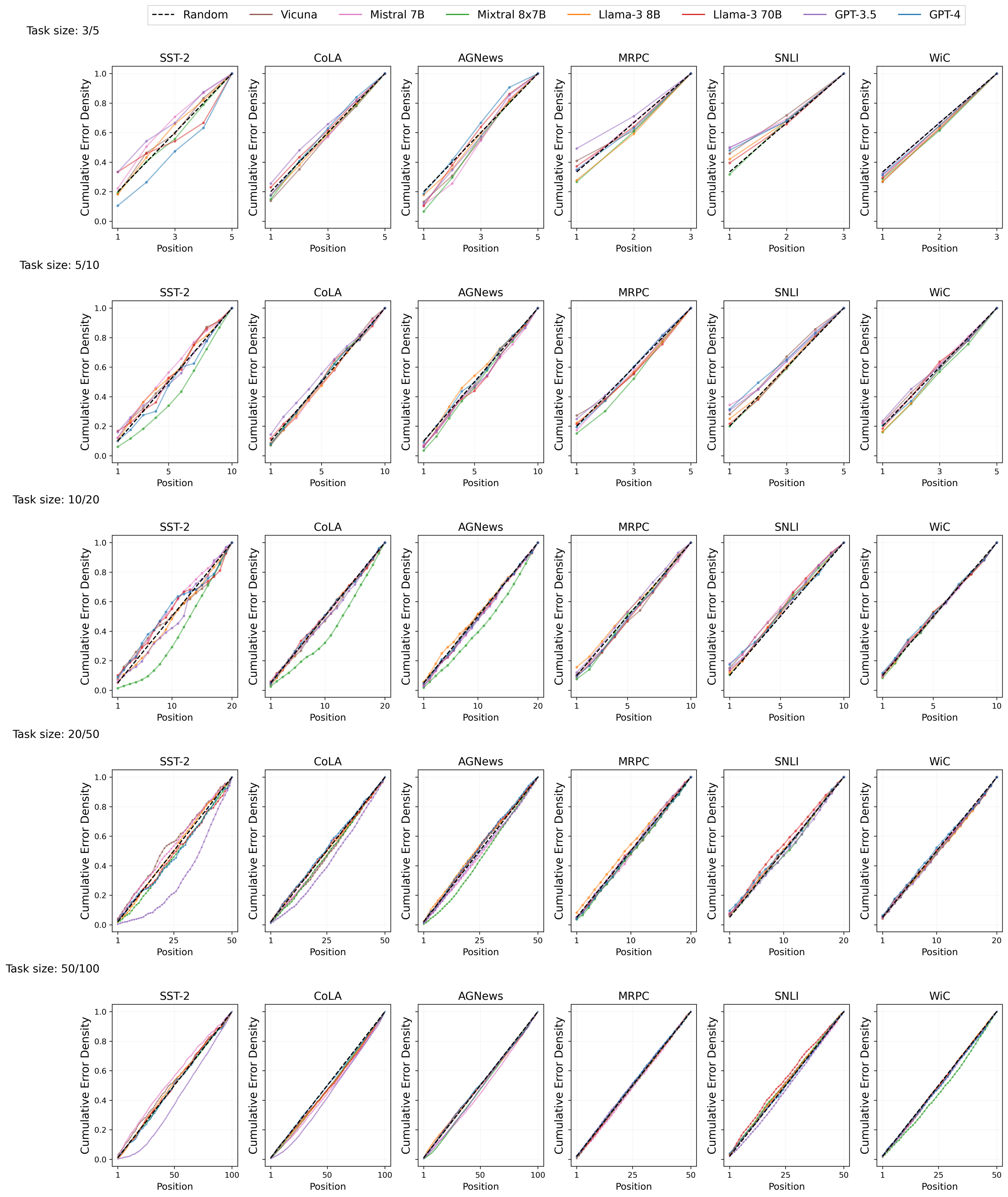}
    \caption[Full cumulative batch classification errors by position]{Cumulative share of BatchClf errors up to each input position. Columns are benchmarks and colored curves are models. Row labels show batch sizes for text pairs (MRPC, SNLI, WiC) followed by single texts (SST-2, CoLA, AGNews). The dashed line is uniform error placement. Curves above it put more errors early in the prompt.}
    \label{fig:positionalErrorsFullResults}
\end{thesisdisplay}

\subsection{Prompt Variations}

The earlier prompts requested line-by-line indices for SelectOne and omitted a formatted output example for SelectAll. Table~\ref{tab:limitedPromptEffect} compares these prompts with the final versions. The mean differences are small, although SelectOne accuracy for GPT-3.5 varies from 28.3\% to 41.4\%.

\begin{table}[]
    \small
    \centering

\begin{tabular}{lrrrr}
\toprule
task &  SelectOne (Early) &  SelectAll (Early) \\
model        &                   &                  \\
\midrule
Vicuna       &       17.9 (15.4 ) &       43.2 (44.5) \\
Mistral 7B   &       31.5 (31.8) &       51.5 (44.2) \\
Mixtral 8x7B &       38.4 (39.1) &       60.1 (60.5) \\
Llama-3 8B   &       33.0 (34.5) &       54.6 (56.8)     \\
Llama-3 70B  &       54.2 (54.7) &       70.0 (70.4) \\
GPT-3.5      &       41.4 (28.3) &       63.4 (61.3) \\
GPT-4        &       65.4 (64.7)  &       78.0 (76.7) \\
Overall      &       40.4 (38.5)  &       60.2 (59.2) \\
\bottomrule
\end{tabular}

    \caption{Model performance on the two selecting tasks using the finalized prompts and early prompts.}
    \label{tab:limitedPromptEffect}
\end{table}

\clearpage
\section{Classification Follow-up Results\label{app:follow-up}}

\subsection{Gold-Label Control}

\begin{figure*}[!htbp]
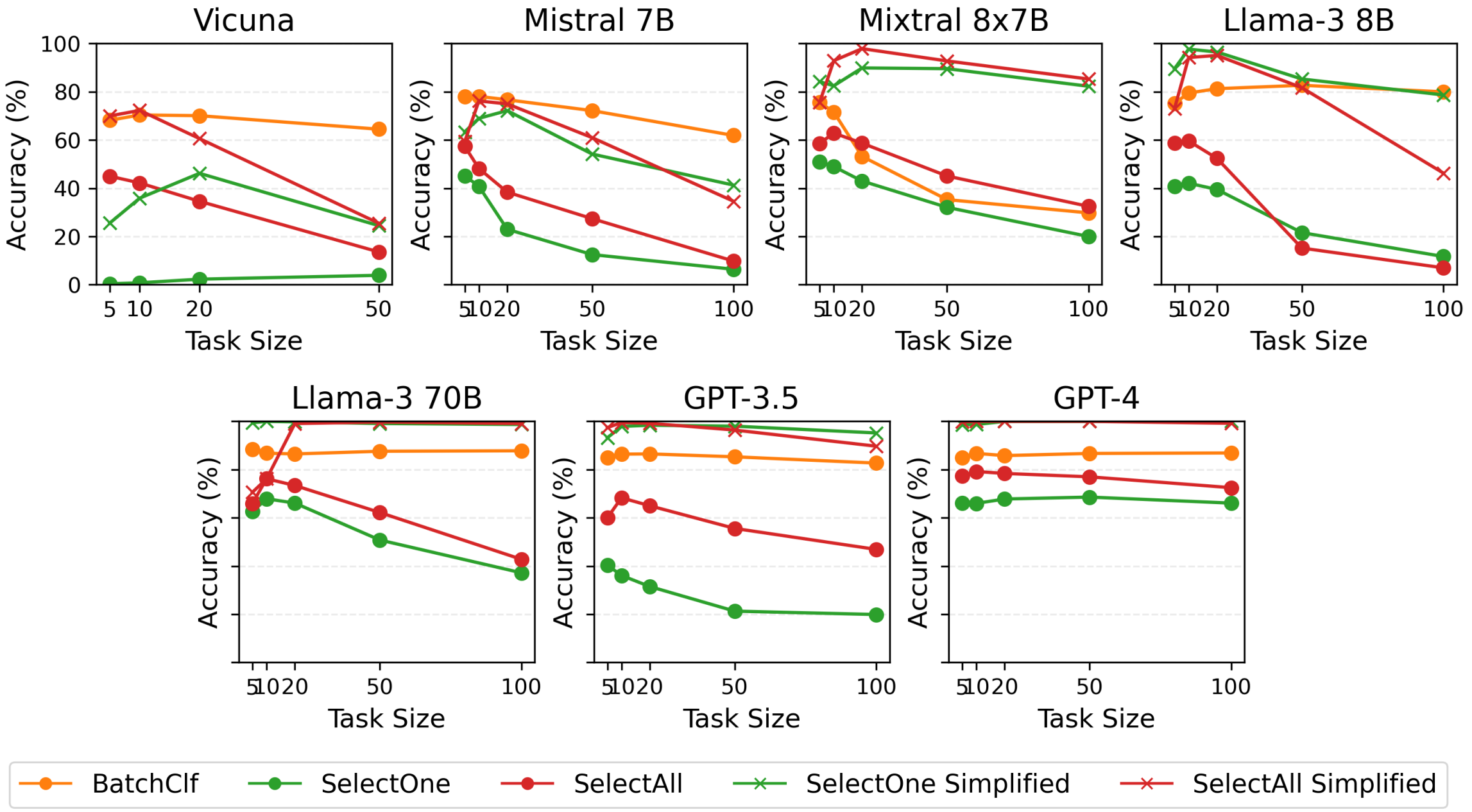

    \centering
    \thesisgraphicpanel[1.000\linewidth]{0.0000}{0.1900}{0.4210}{0.0000}{../paper01_multi_problem_limitations/figures/simplified-index-selection-full-results.png}\par
    \thesisgraphicpanel[0.727\linewidth]{0.5790}{0.1900}{0.0000}{0.0000}{../paper01_multi_problem_limitations/figures/simplified-index-selection-full-results.png}\par
    \thesisgraphicpanel[1.000\linewidth]{0.1650}{0.0000}{0.1430}{0.8100}{../paper01_multi_problem_limitations/figures/simplified-index-selection-full-results.png}\par
    \captionof{figure}[AGNews gold-label control by model]{Per-item AGNews accuracy (\%) by batch size, with one panel per model. Filled circles show BatchClf and the two index-selection tasks using the original texts. Crosses show how the same models assign indices for one class (SelectOne) or all classes (SelectAll) when given the correct topic labels. These simplified tasks isolate the index assignments from text classification.}
    \label{fig:simplified-index-selection-full-results}
\end{figure*}

Figure~\ref{fig:simplified-index-selection-full-results} shows the AGNews gold-label results by model. The difference between SelectOne and SelectAll largely disappears for most models, with Vicuna showing a more persistent gap.

\subsection{One-Shot and Two-Shot Prompting}

Table~\ref{tab:1-shot-CoT-full-results} breaks down the one-shot chain-of-thought results by model and benchmark. Table~\ref{tab:few-shot-results} gives the two-shot results on CoLA alongside the zero-shot baselines.

\begin{table*}[]
    \small
    \centering

\begin{thesisfittable}[0.86]
\begin{tabular}{llrrrrrr}
\toprule
        & Benchmark &  SST-2 &  CoLA &  AGNews &  MRPC &  SNLI &   WiC \\
Model & Task &        &       &         &       &       &       \\
\midrule
Vicuna & SelectOne &   38.5 &  22.2 &    16.8 &  15.8 &   9.9 &  34.5 \\ 
        & + CoT &   52.6 &  53.9 &    12.1 &  12.1 &  11.5 &  12.5 \\ [1ex]
        & SelectAll &   66.7 &  65.7 &    42.2 &  67.4 &  28.2 &  48.8 \\
        & + CoT &   81.7 &  69.2 &    40.9 &  63.9 &  40.9 &  48.9 \\ [1ex]
        & BatchClf &   89.1 &  73.2 &    70.4 &  66.7 &  59.3 &  53.4 \\ \noalign{\vskip 1ex}\hdashline\noalign{\vskip 1ex}
        
Mistral 7B & SelectOne &   53.3 &  52.8 &    41.5 &  36.6 &  23.3 &  22.2 \\
        & + CoT &   66.5 &  55.1 &    44.8 &  59.4 &  29.5 &  29.5 \\ [1ex]
        & SelectAll &   68.3 &  63.6 &    48.2 &  58.4 &  54.7 &  47.9 \\
        & + CoT &   74.4 &  68.2 &    57.0 &  68.5 &  47.6 &  47.3 \\ [1ex]
        & BatchClf &   79.6 &  76.8 &    78.1 &  74.0 &  69.1 &  49.6 \\ \noalign{\vskip 1ex}\hdashline\noalign{\vskip 1ex}
        
Mixtral 8x7B & SelectOne &   76.5 &  61.0 &    46.2 &  45.2 &  23.8 &  32.0 \\
        & + CoT &   41.5 &  67.3 &    12.9 &  48.4 &  25.1 &  37.2 \\ [1ex]
        & SelectAll &   85.3 &  68.4 &    62.9 &  65.9 &  56.2 &  52.0 \\
        & + CoT &   49.0 &  67.4 &    57.8 &  66.5 &  58.9 &  51.1 \\ [1ex]
        & BatchClf &   80.2 &  80.9 &    71.6 &  70.8 &  73.3 &  63.7 \\ \noalign{\vskip 1ex}\hdashline\noalign{\vskip 1ex}
        
Llama-3 8B & SelectOne &   67.8 &  50.8 &    55.1 &  21.7 &  21.4 &  17.3 \\
        & + CoT &   85.0 &  48.9 &    22.1 &  50.7 &  22.3 &  22.0 \\ [1ex]
        & SelectAll &   85.0 &  62.9 &    59.6 &  64.8 &  50.1 &  52.2 \\
        & + CoT &   85.8 &  66.5 &    45.3 &  64.5 &  39.8 &  52.3 \\ [1ex]
        & BatchClf &   92.0 &  76.8 &    79.5 &  62.8 &  69.2 &  59.5 \\ \noalign{\vskip 1ex}\hdashline\noalign{\vskip 1ex}
        
Llama-3 70B & SelectOne &   83.6 &  72.7 &    67.4 &  61.0 &  32.3 &  39.3 \\
        & + CoT &   94.7 &  79.7 &    75.2 &  67.9 &  69.4 &  15.8 \\ [1ex]
        & SelectAll &   87.3 &  79.6 &    76.2 &  71.7 &  68.6 &  53.9 \\
        & + CoT &   96.1 &  83.7 &    85.5 &  73.9 &  77.3 &  58.4 \\ [1ex]
        & BatchClf &   96.4 &  82.8 &    86.8 &  73.5 &  75.2 &  61.7 \\ \noalign{\vskip 1ex}\hdashline\noalign{\vskip 1ex}
        
GPT-3.5 & SelectOne &   71.9 &  65.8 &    47.6 &  25.2 &  28.4 &  33.8 \\
        & + CoT &   80.2 &  71.7 &    57.9 &  26.8 &  26.5 &  22.1 \\ [1ex]
        & SelectAll &   83.1 &  79.7 &    68.3 &  61.5 &  55.8 &  51.6 \\
        & + CoT &   89.5 &  77.5 &    58.8 &  70.2 &  50.5 &  51.2 \\ [1ex]
        & BatchClf &   95.0 &  81.8 &    86.4 &  52.7 &  57.4 &  58.0 \\ \noalign{\vskip 1ex}\hdashline\noalign{\vskip 1ex}
        
GPT-4 & SelectOne &   88.6 &  80.8 &    66.4 &  58.1 &  53.8 &  50.0 \\
        & + CoT &   84.5 &  81.9 &    67.8 &  60.1 &  77.0 &  59.6 \\ [1ex]
        & SelectAll &   92.4 &  84.0 &    79.2 &  73.5 &  80.8 &  62.8 \\
        & + CoT &   91.3 &  83.7 &    85.4 &  76.2 &  83.3 &  71.0 \\ [1ex]
        & BatchClf &   96.0 &  84.0 &    86.7 &  72.6 &  83.8 &  68.4 \\ \midrule
        
Overall & SelectOne &   68.6 &  58.0 &    48.7 &  37.7 &  27.6 &  32.7 \\
        & + CoT &   72.1 &  65.5 &    41.8 &  46.5 &  37.3 &  28.4 \\ [1ex]
        & SelectAll &   81.2 &  72.0 &    62.4 &  66.2 &  56.3 &  52.7 \\
        & + CoT &   81.1 &  73.7 &    61.5 &  69.1 &  56.9 &  54.3 \\ [1ex]
        & BatchClf &   89.8 &  79.5 &    79.9 &  67.6 &  69.6 &  59.2 \\
\bottomrule
\end{tabular}
\end{thesisfittable}

    \caption{Full 1-shot-CoT results for all benchmarks and LLMS. The task size is fixed at 10.}
    \label{tab:1-shot-CoT-full-results}
\end{table*}

\begin{table*}[]
    \small
    \centering

\begin{tabular}{llrrrr}
\toprule
       & Task &  SingleClf &  BatchClf &  SelectOne &  SelectAll \\
Model & Benchmark &            &           &            &            \\
\midrule

Vicuna & CoLA &       78.8 &      71.0 &       48.6 &       59.6 \\
       & + 2-shot &       69.0 &      50.4 &       14.8 &       64.0 \\ \noalign{\vskip 1ex}\hdashline\noalign{\vskip 1ex}

Mistral 7B & CoLA &       81.5 &      74.4 &       47.4 &       59.4 \\
       & + 2-shot &       80.2 &      65.0 &       25.0 &       60.4 \\ \noalign{\vskip 1ex}\hdashline\noalign{\vskip 1ex}
Mixtral 8x7B & CoLA &       84.4 &      81.2 &       65.0 &       70.6 \\
       & + 2-shot &       81.8 &      73.2 &       19.8 &       72.4 \\ \noalign{\vskip 1ex}\hdashline\noalign{\vskip 1ex}

Llama-3 8B & CoLA &       80.2 &      79.4 &       33.4 &       61.2 \\
       & + 2-shot &       74.3 &      46.6 &        0.6 &       63.8 \\ \noalign{\vskip 1ex}\hdashline\noalign{\vskip 1ex}

Llama-3 70B & CoLA &       82.8 &      83.4 &       71.2 &       79.6 \\
       & + 2-shot &       81.8 &      82.0 &       29.2 &       80.8 \\ \noalign{\vskip 1ex}\hdashline\noalign{\vskip 1ex}

GPT-3.5 & CoLA &       84.2 &      79.6 &       63.4 &       76.2 \\
       & + 2-shot &       79.5 &      76.8 &       38.2 &       72.8 \\ \noalign{\vskip 1ex}\hdashline\noalign{\vskip 1ex}
       
GPT-4 & CoLA &       85.1 &      83.8 &       77.8 &       83.6 \\
       & + 2-shot &       85.7 &      80.8 &       48.6 &       81.0 \\ \midrule 

Overall & CoLA &       82.4 &      79.0 &       58.1 &       70.0 \\
       & + 2-shot &       78.9 &      67.8 &       25.2 &       70.7 \\

\bottomrule
\end{tabular}

    \caption{Full 2-shot results on CoLA. We use a fixed task size 5 for tasks other than SingleClf, whose task size is 1 by default. We provide the related zero-shot results for easy comparisons.}
    \label{tab:few-shot-results}
\end{table*}

\clearpage
\subsection{SST-2 Sentiment-Pair Check}

Figure~\ref{fig:sst-2-inf-results} reports the full results on the sentiment-pair task described in Section~\ref{sec:follow-up}.

\begin{thesisdisplay}{figure}
    \centering
    \thesisgraphicpanel[1.000\linewidth]{0.0000}{0.1800}{0.4210}{0.0000}{../paper01_multi_problem_limitations/figures/sst-2-inf-results.png}\par
    \thesisgraphicpanel[0.727\linewidth]{0.5790}{0.1800}{0.0000}{0.0000}{../paper01_multi_problem_limitations/figures/sst-2-inf-results.png}\par
    \thesisgraphicpanel[0.713\linewidth]{0.3030}{0.0000}{0.2840}{0.8200}{../paper01_multi_problem_limitations/figures/sst-2-inf-results.png}\par
    \caption[Classification and index selection on SST-2 sentiment pairs]{Per-pair accuracy (\%) by model and batch size on 1,000 label-balanced SST-2 text pairs. The label indicates whether the two texts express the same sentiment. The dashed blue line denotes one pair per prompt (SingleClf). The orange, green, and red curves denote batched labeling, indices for one class, and indices for both classes, respectively.}
    \label{fig:sst-2-inf-results}
\end{thesisdisplay}

\clearpage
\section{Reasoning-Related Results\label{app:reasonResults}}

This section provides additional details for Section~\ref{sec:reasonResults}. The prompt details for the experiments can be found in Appendix~\ref{app:prompts}.

\subsection{Construction of Mixed-Source Prompts}

We construct six versions, each with a list of ten distinct benchmarks. At batch size two, the six versions use six disjoint pairs that together cover all twelve benchmarks. A starting pair may include at most one benchmark from the five free-response arithmetic benchmarks (SVAMP, GSM8K, MultiArith, AddSub, and SingleEq). This rule avoids pairing two benchmarks from that subset in the smallest batches. AQuA uses multiple-choice answers and is outside that subset.

For each version, we sample one question per benchmark to construct 300 ten-question batches, shuffling the benchmark order within each batch. To obtain shorter batches, we keep the sampled questions belonging to the first $k$ benchmarks in the version's list and preserve their relative order from the larger batch. Thus the questions in the shorter batches are subsets of the questions in the longer batches, and the same sampled questions are used with and without the chain-of-thought instruction. Table~\ref{tab:mixed-source-combinations} reports the benchmark pairs added at each size, based on the released prompts and generation notebook.\footnote{\url{https://github.com/jaaack-wang/multi-problem-eval-llm/blob/d74e12bf71c80ee08b2e98536c6dd3adb94efa3c/notebooks/reasoning/make_mixed_multi_question_prompts.ipynb}.}

\begin{table}[!htbp]
    \centering
    \footnotesize
    \setlength{\tabcolsep}{3pt}
    \begin{thesisfittable}
    \begin{tabular}{@{}l*{5}{>{\raggedright\arraybackslash}p{0.172\linewidth}}@{}}
        \toprule
        & \multicolumn{5}{c}{Benchmarks added at each batch size} \\
        \cmidrule(lr){2-6}
        Version & 2 & 4 & 6 & 8 & 10 \\
        \midrule
        1 & SingleEq\newline StrategyQA & AddSub\newline MultiArith & Object Tracking\newline AQuA & Last Letters\newline GSM8K & CommonsenseQA\newline Coin Flips \\
        \addlinespace
        2 & BigBench Date\newline AQuA & SingleEq\newline GSM8K & SVAMP\newline Object Tracking & StrategyQA\newline Coin Flips & CommonsenseQA\newline AddSub \\
        \addlinespace
        3 & SVAMP\newline Last Letters & CommonsenseQA\newline AQuA & StrategyQA\newline BigBench Date & MultiArith\newline Object Tracking & GSM8K\newline Coin Flips \\
        \addlinespace
        4 & CommonsenseQA\newline AddSub & StrategyQA\newline MultiArith & Last Letters\newline Object Tracking & AQuA\newline SVAMP & Coin Flips\newline SingleEq \\
        \addlinespace
        5 & Coin Flips\newline GSM8K & SingleEq\newline MultiArith & AddSub\newline Last Letters & CommonsenseQA\newline Object Tracking & AQuA\newline StrategyQA \\
        \addlinespace
        6 & MultiArith\newline Object Tracking & AddSub\newline GSM8K & AQuA\newline Last Letters & CommonsenseQA\newline SVAMP & Coin Flips\newline SingleEq \\
        \bottomrule
    \end{tabular}
    \end{thesisfittable}
    \caption{Benchmark composition of the six mixed-source versions. Each batch size includes the benchmarks listed under that size and all smaller sizes in the same row. Question order varies across prompts.}
    \label{tab:mixed-source-combinations}
\end{table}

\subsection{More Single-Source Results}

\begin{figure*}[!htbp]
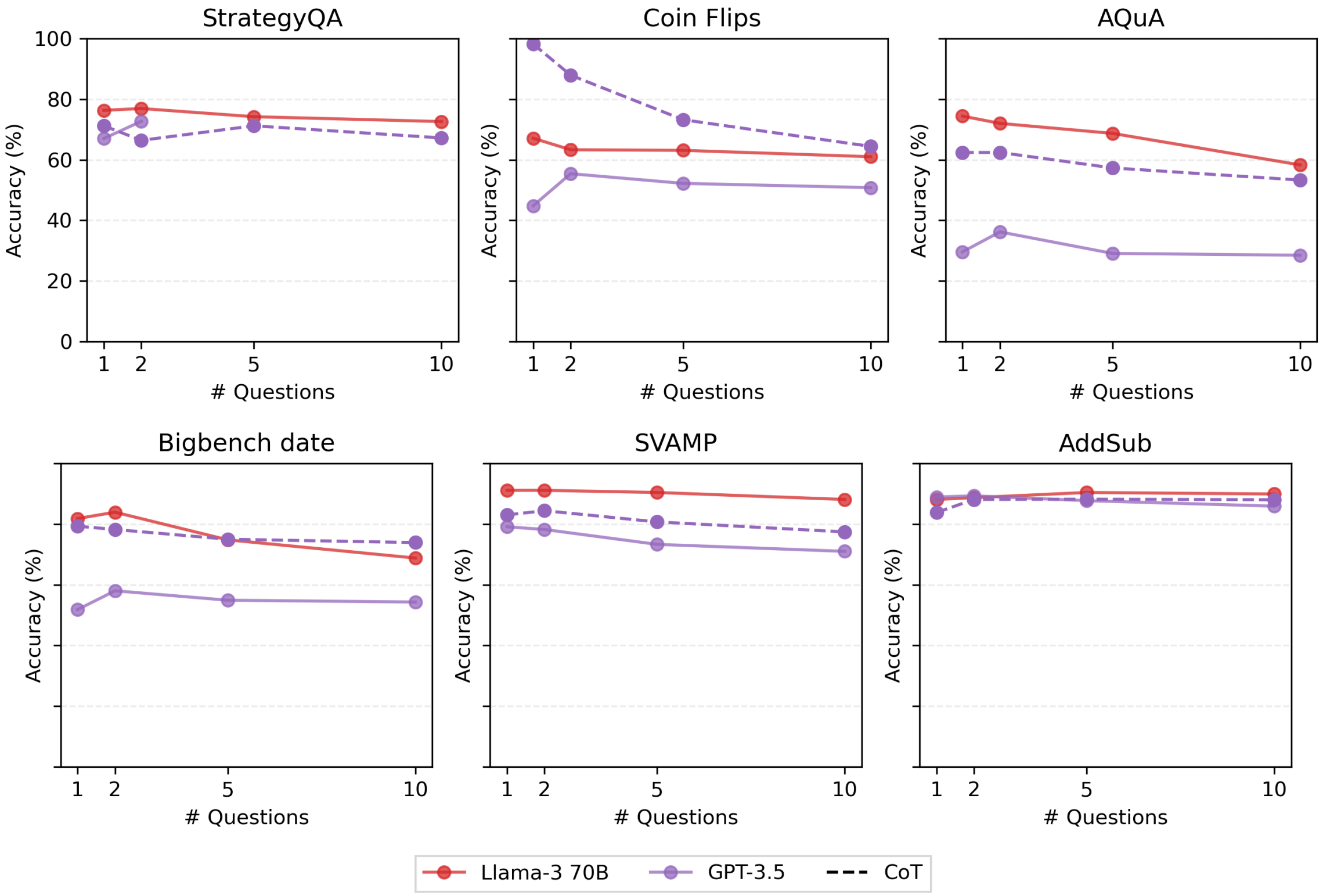

    \centering
    \thesisgraphicpanel[1.000\linewidth]{0.0000}{0.1300}{0.4910}{0.0000}{figures/more-single-source-reasoning-results.png}\par
    \thesisgraphicpanel[0.965\linewidth]{0.5090}{0.1300}{0.0000}{0.0000}{figures/more-single-source-reasoning-results.png}\par
    \thesisgraphicpanel[0.432\linewidth]{0.4060}{0.0000}{0.3740}{0.8700}{figures/more-single-source-reasoning-results.png}\par
    \captionof{figure}[Additional single-source reasoning benchmark results]{Per-question accuracy (\%) by number of questions per prompt on six additional benchmarks, with all questions in a prompt drawn from the same benchmark. Colors identify GPT-3.5 and Llama-3 70B. Dashed curves use a zero-shot chain-of-thought (CoT) instruction with GPT-3.5. Conditions with fewer than 50 parsable outputs are omitted.}
    \label{fig:more-single-source-results}
\end{figure*}

Fig~\ref{fig:more-single-source-results} shows MultiReason$^{\mathrm{SS}}$ results on the other 6 reasoning benchmarks not presented in Fig~\ref{fig:reasoning-results}.

\section{Model-Level Results\label{app:factors}}

This section describes the results of the three pretrained base LLMs and three FLAN-T5 models on Coin Flips at task sizes 1 and 2 from Section~\ref{sec:factors}, shown in Table~\ref{tab:coinFlips}. Similar to Table~\ref{tab:modelDesignDecisionsResults}, Table~\ref{tab:coinFlips} shows that instruction-tuned models perform much better on multi-problem prompts and that FLAN-T5 models can barely handle multi-problem prompts.

However, after manual inspection, we find that the outputs of the three pretrained models, are often not very sensical with repetitions of the prompts (either partially or entirely). In particular, as shown in Table~\ref{tab:coinFlips}, the two GPT-3 models tend to produce more answers than needed (we set max output tokens to be 200). The answer can also be non-sensical even when well formatted, such as the example output from GPT-3 175B below. Llama-3 8B (Base) overall produce more meaningful outputs, but similar problems also apply. We thus discourage over-interpreting the results in Table~\ref{tab:coinFlips}.

\begin{tcolorbox}
\small

Q1: Yes. The coin is still heads up. \\

Q2: No. The coin is now tails up. \\

Explanation \\

Q1: The coin is still heads up because the coin is not flipped. The coin is flipped only when someone flips the coin. If no one flips the coin, the coin is not flipped. \\

Q2: The coin is now tails up because the coin is flipped. The coin is flipped only when someone flips the coin. If no one flips the coin, the coin is not flipped. \\

Discussion \\

This is a very interesting question. It is a question about the meaning of ``flip''. The meaning of ``flip'' is not clear. It is not clear whether ``flip'' means ``reverse'' or ``flip''. It is not clear whether "flip" means "flip" or "flip"...\{The last sentence repeated for three more times.\}...
\end{tcolorbox}

\begin{table}[]
    \centering
    \small

\begin{tabular}{p{2.5cm}|p{1.25cm}p{1cm}p{1.5cm}}
\toprule
{} &  \# P = 1 &  \# P = 2 & Avg \# Answers \\
\midrule
Llama-3 8B (Instruct) & 46.8 & 50.0 & 2.1 \\
GPT-3.5 & 44.8 & 55.4 & 2.0 \\ 
\midrule 
Llama-3 8B (Base) & 45.9 (20.4) & 33.7 & 2.7  \\
GPT-3 1.3B     & 49.0 & 45.0 & 6.3 \\
GPT-3 175B  & 50.0 (43.4) & 28.4 & 6.6  \\ \midrule
FLAN-T5-Large (0.78B) &  46.6 & NA & 1.0  \\
FLAN-T5-XL (3B) &  49.4 & NA & 1.0 \\
FLAN-T5-XXL (11B) &  57.2 & NA & 1.0 \\
\bottomrule
\end{tabular}

    \caption{Accuracy (\%) of three pretrained LLMs and three FLAN-T5 models on Coin Flips with 1 and 2 problems. ``\# P'': number of problems. When computing accuracy, we treat an LLM response with more than 2 answers as a wrong answer. The numbers in the two parentheses are accuracies when treating ``uncertain'' answers  as wrong answers, instead of discarding them.}
    \label{tab:coinFlips}
\end{table}

\clearpage
\section{Full Prompts\label{app:prompts}}

\subsection{Classification Prompts}

Table~\ref{tab:SST-2-prompt-template} gives the SST-2 templates in Section~\ref{sec:evalTasks}. Tables~\ref{tab:CoLA-prompt-template}--\ref{tab:WiC-prompt-template} give the templates for SingleClf, BatchClf, SelectOne, and SelectAll on the other five classification benchmarks.

\begin{table*}[htb]
    \small
    \centering
    \begin{thesisfittable}[0.87]
\begin{tabular}{p{0.16\linewidth}p{\dimexpr0.84\linewidth-4\tabcolsep\relax}}
    \toprule
    Task & Prompt template \\
    \midrule
    SingleClf & Indicate the grammatical acceptability for the following line of text. The acceptability shall be either `Acceptable' or `Unacceptable.'\newline \newline Text: \$text\newline Grammatical acceptability: \\ \midrule
    
    BatchClf    & Indicate the grammatical acceptabilities for each of the \$num following lines of text. The acceptability shall be either `Acceptable' or `Unacceptable.'\newline \newline Texts, one per line:\newline \newline \$texts\newline \newline Grammatical acceptabilities for each of the \$num lines of text, one per line: \\ \midrule

    SelectOne & Go over the \$num lines of text below and list the index numbers of the lines that are grammatically \$acceptability according to the following instructions: If none of the texts are grammatically \$acceptability, write `None.' If all the texts are grammatically \$acceptability, write `All.' Otherwise, provide the index numbers for each grammatically \$acceptability text.\newline \newline Output your responses in JSON format with the key `\$acceptability'. A formatted example output is provided below.\newline \{`\$acceptability': [None/All or index numbers of \$acceptability sentences]\}\newline \newline Texts, one per line:\newline \newline \$texts\newline \newline JSON output: \\ \midrule

    SelectAll &  Go over the \$num lines of text below. First, list the index numbers of the lines that are grammatically acceptable. Then, list the index numbers of the lines that are grammatically unacceptable. If none of the sentences show a particular acceptability, write `None.' If all the sentences show a particular acceptability, write `All.' Otherwise, provide the index numbers of the texts that fit a particular category.\newline\newline Output your responses in JSON format with two keys `acceptable' and `unacceptable.' A formatted example output is provided below. \newline \{`acceptable': [None/All or index numbers of acceptable texts], `unacceptable': [None/All or index numbers of unacceptable texts]\}\newline \newline Texts, one per line:\newline \newline \$texts\newline \newline JSON output: \\ \bottomrule
    
    \end{tabular}
\end{thesisfittable}
    \caption{Prompt templates for CoLA.}
    \label{tab:CoLA-prompt-template}
\end{table*}

\begin{table*}[htb]
    \small
    \centering
    \begin{thesisfittable}[0.87]
\begin{tabular}{p{0.16\linewidth}p{\dimexpr0.84\linewidth-4\tabcolsep\relax}}
    \toprule
    Task & Prompt template \\
    \midrule
    SingleClf & Classify which news category the following line of text belongs to among the following four categories: `Business,' `Sports,' `World,' and `Sci/Tech.'\newline \newline Text: \$text\newline News category: \\ \midrule
    
    BatchClf    & Classify which news category each of the \$num following lines of text belongs to among the following four categories: `Business,' `Sports,' `World,' and `Sci/Tech.'\newline \newline Texts, one per line:\newline \newline \$texts\newline \newline News categories for each of the \$num lines of text, one per line: \\ \midrule

    SelectOne & This is a news classification task in which each line of text belongs to one of four categories `Business,' `Sports,' `World,' and `Sci/Tech.'\newline \newline Go over the \$num lines of text below and list the index numbers of the lines that can be classified as \$category according to the following instructions: If none of the texts can be classified as \$category, write `None.' If all the texts can be classified as \$category, write `All.' Otherwise, provide the index numbers of the texts that can be classified as \$category.\newline \newline Output your responses in JSON format with the key `\$category'. A formatted example output is provided below.\newline \{`\$category': [None/All or index numbers of the texts that can be classified as \$category]\}\newline \newline Texts, one per line:\newline \newline \$texts\newline \newline JSON output: \\ \midrule

    SelectAll &  This is a news classification task in which each line of text belongs to one of four categories `Business,' `Sports,' `World,' and `Sci/Tech.'\newline \newline Go over the \$num lines of text below and list the index numbers of the lines that belong to each category according to the following instructions: If none of the texts can be classified as a particular category, write `None.' If all the texts can be classified as a particular category, write `All.' Otherwise, provide the index numbers of the texts that can be classified as the category.\newline\newline Output your responses in JSON format with the following keys: `business,' `sports,' `world,' and `sci/tech.' A formatted example output is provided below.\newline \{`business': [None/All or index numbers of texts in `business' category], `sports': [None/All or index numbers of texts in `sports' category], `world': [None/All or index numbers of texts in `world' category], `sci/tech': [None/All or index numbers of texts in sci/tech category]\}\newline \newline Texts, one per line:\newline \newline \$texts\newline \newline JSON output: \\ \bottomrule
    
    \end{tabular}
\end{thesisfittable}
    \caption{Prompt templates for AGNews.}
    \label{tab:AGNews-prompt-template}
\end{table*}

\begin{table*}[htb]
    \small
    \centering
    \begin{thesisfittable}[0.87]
\begin{tabular}{p{0.16\linewidth}p{\dimexpr0.84\linewidth-4\tabcolsep\relax}}
    \toprule
    Task & Prompt template \\
    \midrule
    SingleClf & Compare text A with text B and determine if text A is a paraphrase of text B. Respond with `Yes' if text A is a paraphrase, and `No' if it is not.\newline \newline \$text\newline Answer: \\ \midrule
    
    BatchClf    & Compare text A with text B for the following \$num text pairs and determine if text A is a paraphrase of text B line by line. Respond with `Yes' if text A is a paraphrase, and `No' if it is not. Provide your answers line by line.\newline \newline \$texts\newline Answers: \\ \midrule

    SelectOne & Go over the \$num text pairs below and list the index numbers of the text pairs where text A \$be a paraphrase of text B according to the following instructions: If none of the text pairs satisfy this condition, write `None.' If all the text pairs satisfy this condition, write `All.' Otherwise, provide the index numbers of the text pairs where text A \$be a paraphrase of text B.\newline \newline Output your responses in JSON format with the key `answer'. A formatted example output is provided below.\newline \{`answer': [None/All or index numbers of the text pairs where text A \$be a paraphrase of text B]\}\newline \newline Here are the text pairs:\newline \newline \$texts\newline JSON output: \\ \midrule

    SelectAll &  Go over the \$num text pairs below. First, list the index numbers of the text pairs that contain paraphrases. Then, list the index numbers of the text pairs that contain non-paraphrases. If none of the text pairs satisfy a condition, write `None.' If all the text pairs satisfy a condition, write `All.' Otherwise, provide the index numbers of the text pairs that satisfy each condition.\newline \newline Output your responses in JSON format with two keys: `yes' for paraphrases and `no' for non-paraphrases. A formatted example output is provided below.\newline \{`yes': [None/All or index numbers of text pairs that contain paraphrases], `no': [None/All or index numbers of text pairs that contain non-paraphrases]\}\newline \newline Here are the text pairs:\newline \newline \$texts\newline JSON output: \\ \bottomrule
    
    \end{tabular}
\end{thesisfittable}
    \caption{Prompt templates for MRPC. For the text-pair classification task (MRPC, SNLI, WiC), the sequence of text pairs in the place of `\$texts' are indexed starting with `1' and each text pair is separated by two newlines (each text pair ends with a newline be design, followed by another newline before the next text pair).}
    \label{tab:MRPC-prompt-template}
\end{table*}

\begin{table*}[htb]
    \small
    \centering
    \begin{thesisfittable}[0.87]
\begin{tabular}{p{0.16\linewidth}p{\dimexpr0.84\linewidth-4\tabcolsep\relax}}
    \toprule
    Task & Prompt template \\
    \midrule
    SingleClf & Given the following premise and hypothesis, determine the inference relation between them. Respond with `Entailment' if the hypothesis logically follows from the premise, `Contradiction' if they are in direct opposition, and `Neutral' if neither applies. \newline \newline \$text\newline Inference relation: \\ \midrule
    
    BatchClf    & Given the following \$num pairs of premises and hypotheses, determine the inference relation for each pair line by line. Respond with `Entailment' if the hypothesis entails the premise, and `Contradiction' if they contradict. If neither is the case, respond with `Neutral.' Provide your answers line by line.\newline \newline \$texts\newline Inference relations for the \$num text pairs provided above: \\ \midrule

    SelectOne & Go over the \$num text pairs below and list the index numbers of the text pairs where the inference relation between the premise and the hypothesis is \$relationship according to the following instructions: If none of the text pairs contain \$relationship inference relation, write `None.' If all text pairs contain \$relationship inference relation, write `All.' Otherwise, provide the index numbers of the text pairs where the inference relation between the premise and the hypothesis is \$relationship.\newline \newline Output your responses in JSON format with the key `\$relationship'. A formatted example output is provided below. \newline {`\$relationship': [None/All or index numbers of text pairs that contain \$relationship inference relation]} \newline \newline
    Here are the text pairs:\newline \newline \$texts\newline JSON output: \\ \midrule

    SelectAll &  Go over the \$num text pairs below. First, list the index numbers of the text pairs that contain entailment inference relation. Then, select all text pairs that contain contradiction inference relation. Finally, select all text pairs that contain neutral inference relation. If none of the text pairs satisfy a condition, write `None.' If all the text pairs belong satisfy a condition, write `All.' Otherwise, provide the index numbers of the text pairs that satisfy each condition.\newline \newline Output your responses in JSON format with three keys: `entailment', `contradiction', and `neutral'. A formatted example output is provided below.\newline \{`entailment': [None/All or index numbers of text pairs that contain entailment inference relation], `contradiction': [None/All or index numbers of text pairs that contain contradiction inference relation], `neutral': [None/All or index numbers of text pairs that contain neutral inference relation]\}\newline \newline Here are the text pairs:\newline \newline \$texts\newline JSON output: \\ \bottomrule
    
    \end{tabular}
\end{thesisfittable}
    \caption{Prompt templates for SNLI.}
    \label{tab:SNLI-prompt-template}
\end{table*}

\begin{table*}[htb]
    \small
    \centering
    \begin{thesisfittable}[0.87]
\begin{tabular}{p{0.16\linewidth}p{\dimexpr0.84\linewidth-4\tabcolsep\relax}}
    \toprule
    Task & Prompt template \\
    \midrule
    SingleClf & Analyze the usage of the given target word in the two subsequent contexts. The target word may appear in various grammatical forms in each context. Respond with `Yes' if it maintains the same meaning across both contexts, and `No' if it does not.\newline \newline \$text\newline Answer: \\ \midrule
    
    BatchClf    & Analyze the usage of the following \$num target words in the two contexts that immediately follow them. These target words may appear in different grammatical forms across the two subsequent contexts. Determine if each target word maintains the same meaning in the two subsequent contexts. Provide your answers line by line, indicating `Yes' if it does and `No' if it does not.\newline \newline \$texts\newline Answers: \\ \midrule

    SelectOne & Analyze the following \$num target words and determine the index numbers of the target words where the same meaning \$be maintained across the two contexts that immediately follow them. These target words may appear in different grammatical forms in each context. If none of the target words satisfy this condition, write `None.'. If all the target words satisfy this condition, write `All.' Otherwise, provide the index numbers.\newline \newline Output your responses in JSON format with the key `answer'. A formatted example output is provided below.\newline \{`answer': [None/All or index numbers of the target words where the same meaning \$be maintained in the two subsequent contexts]\}\newline \newline Here are the target words along with their contexts:\newline \newline \$texts\newline JSON output: \\ \midrule

    SelectAll &  Analyze the following \$num target words, which may appear in different grammatical forms in the two subsequent contexts. First, list the index numbers of target words that maintain the same meaning in the two subsequent contexts. Then, list the index numbers of target words that do not maintain the same meaning in the two subsequent contexts. If none of the target words satisfy a condition, write `None.' If all the target words satisfy a condition, write `All.' Otherwise, provide the index numbers of the target words that satisfy each condition.\newline \newline Output your responses in JSON format with two keys: `yes' for target words used with consistent meanings and `no' for those used with inconsistent meanings. A formatted example output is provided below.\newline \{`yes': [None/All or index numbers of target words used with consistent meanings], `no': [None/All or index numbers of target words used with inconsistent meanings]\}\newline \newline Here are the target words along with their contexts:\newline \newline \$texts\newline JSON output: \\ \bottomrule
    
    \end{tabular}
\end{thesisfittable}
    \caption{Prompt templates for WiC.}
    \label{tab:WiC-prompt-template}
\end{table*}

\subsection{Gold-Label and One-Shot Chain-of-Thought Prompts}

Table~\ref{tab:simplified-index-select-template} gives the gold-label selection templates for AGNews. For the one-shot chain-of-thought condition, we draw an exemplar of ten items per benchmark from outside the test examples. Its answer first assigns a label to each item and then lists indices by class. Table~\ref{tab:1-shot-CoT-ans-template} gives the answer templates.

\begin{table*}[htb]
    \small
    \centering
    \begin{thesisfittable}
\begin{tabular}{p{0.16\linewidth}p{\dimexpr0.84\linewidth-4\tabcolsep\relax}}
    \toprule
    Task & Prompt template \\
    \midrule

    SelectOne Simplified & Go over the \$num lines of text below and list the index numbers of the lines that contain the word `\$category' according to the following instructions: If none of the texts contain the word `\$category,' write `None.' If all the texts contain the word `\$category,' write `All.' Otherwise, provide the index numbers of the texts that contain the word `\$category' each on a separate line. \newline \newline Texts, one per line:\newline \newline \$texts\newline \newline `None,' `All,' or the index numbers of the texts that contain the word `\$category,' one per line: \\ \midrule

    SelectAll Simplified &  In this task, each line of text contains one of four words 'Business,' 'Sports,' 'World,' and 'Sci/Tech.'\newline\newline Go over the \$num lines of text below and list the index numbers of the lines that contain each word according to the following instructions: If none of the texts contain a particular word, write `None.' If all the texts contain a particular word, write `All.' Otherwise, provide the index numbers of the texts that contain each word.\newline\newline Output your responses in JSON format with the following keys: `business,' `sports,' `world,' and `sci/tech.' A formatted example output is provided below.\newline \{`business': [None/All or index numbers of texts containing `Business'], `sports': [None/All or index numbers of texts containing `Sports'], `world': [None/All or index numbers of texts containing `World'], `sci/tech': [None/All or index numbers of texts containing `Sci/Tech']\}\newline \newline Texts, one per line:\newline \newline \$texts\newline \newline JSON output: \\ \bottomrule
    
    \end{tabular}
\end{thesisfittable}
    \caption{Prompt templates for simplified SelectOne and SelectAll based on AGNews. For SelectOne Simplified, we used an earlier prompt template that asks LLMs to produce outputs line by line, instead of a JSON object. As illustrated earlier, we find the effect of the two output formats for SelectOne to be minimal. Therefore, having a JSON output should not make a meaningful difference.}
    \label{tab:simplified-index-select-template}
\end{table*}

\begin{table*}[htb]
    \scriptsize
    \centering
    \begin{thesisfittable}[0.86]
\begin{tabular}{p{3cm}p{2cm}p{10cm}}
    \toprule
    Benchmark & Task & Answer template \\
    \midrule

    SST-2 & SelectOne & To solve this task, let's first classify the 10 lines of text above, one per line: \{labels\} \newline From here, we see that lines \{indices\} show positive sentiment. Therefore, the answer in JSON format is as follows: \{final answer\} \\ \\
    SST-2 & SelectAll & To solve this task, let's first classify the 10 lines of text above, one per line: \{labels\} \newline From here, we see that lines \{indices\} show positive sentiment, and lines \{indices\} show negative sentiment. Therefore, the answer in JSON format is as follows: \{final answer\} \\ \midrule

    CoLA & SelectOne & To solve this task, let's first classify the 10 lines of text above, one per line: \{labels\} \newline From here, we see that texts in lines \{indices\} are unacceptable. Therefore, the answer in JSON format is as follows: \{final answer\} \\ \\
    
    CoLA & SelectAll & To solve this task, let's first classify the 10 lines of text above, one per line: \{labels\} \newline From here, we see that texts in lines \{indices\} are acceptable and texts in lines \{indices\} are unacceptable. Therefore, the answer in JSON format is as follows: \{final answer\} \\ \midrule

    AGNews & SelectOne & To solve this task, let's first classify the 10 lines of text above, one per line: \{labels\} \newline From here, we see that texts in lines \{indices\} can be classified as `Sports.'. Therefore, the answer in JSON format is as follows: \{final answer\} \\ \\
    AGNews & SelectAll & To solve this task, let's first classify the 10 lines of text above, one per line: \{labels\} \newline From here, we see that texts in lines \{indices\} can be classified as `Business,' texts in lines \{indices\} can be classified as `Sports,' texts in lines \{indices\} can be classified as `World,' and texts in lines \{indices\} are `Sci/Tech.' Therefore, the answer in JSON format is as follows: \{final answer\} 
 \\ \midrule

    MRPC & SelectOne & To solve this task, let's first determine if text A  is a paraphrase of text B for the 10 lines of text above, one per line: \{labels\} \newline From there, we see that text pairs in lines \{indices\} are paraphrases. Therefore, the answer in JSON format is as follows: \{final answer\} \\ \\
    MRPC & SelectAll & To solve this task, let's first determine if text A  is a paraphrase of text B for the 10 lines of text above, one per line: \{labels\} \newline From there, we see that text pairs in lines \{indices\} are paraphrases and text pairs in lines \{indices\} are not. Therefore, the answer in JSON format is as follows: \{final answer\} \\ \midrule

    SNLI & SelectOne & To solve this task, let's first determine the inference relation between the premise and the hypothesis for the 10 lines of text above, one per line: \{labels\} \newline From there, we see that text pairs in lines \{indices\} contain entailment inference relation. Therefore, the answer in JSON format is as follows: \{final answer\} \\ \\
    SNLI & SelectAll & To solve this task, let's first determine the inference relation between the premise and the hypothesis for the 10 lines of text above, one per line: \{labels\} \newline From there, we see that text pairs in lines \{indices\} contain entailment inference relation, text pairs in lines \{indices\} contain contradiction inference relation, and text pairs in lines \{indices\} contain neutral inference relation. Therefore, the answer in JSON format is as follows: \{final answer\} \\\midrule

    WiC & SelectOne & To solve this task, let's first determine if the target word is used with consistent meanings in the two subsequent contexts for the {num} lines of text above, one per line: \{labels\} \newline From there, we see that text pairs in lines \{indices\} contain use the target words with inconsistent meanings. Therefore, the answer in JSON format is as follows: \{final answer\} \\ \\
    WiC & SelectAll & To solve this task, let's first determine if the target word is used with consistent meanings in the two subsequent contexts for the {num} lines of text above, one per line: \{labels\} \newline From there, we see that text pairs in lines \{indices\} contain use the target words with inconsistent meanings and text pairs in lines \{indices\} do not. Therefore, the answer in JSON format is as follows: \{final answer\} \\ \bottomrule
    
    \end{tabular}
\end{thesisfittable}
    \caption{Answer templates for the two selection tasks for each classification benchmark. \{indices\}: a list of indices seperated by comma. \{final answer\}: answer in a JSON format specified by the SelectOne or SelectAll prompt.}
    \label{tab:1-shot-CoT-ans-template}
\end{table*}

\subsection{Prompt Template for Multi-problem Prompts for Reasoning Problems}

The prompt template for a multi-problem prompt made up of reasoning problems is straightforward, as described in Section~\ref{sec:evalTasks}. Below is a simple example prompt made up of 2 reasoning problems from CommonsenseQA.

\begin{tcolorbox}
\small

Questions \\

Q1: The person wasn't bothered by the weather, she had remembered to bring her what?

Answer Choices: (A) read book (B) own house (C) apartment (D) more rice (E) warm coat \\

Q2: After working on the car, what did it end up doing?

Answer Choices: (A) going too fast (B) last several years (C) honk the horn (D) go fast (E) start running \\

Answers
\end{tcolorbox}

To enable zero-shot-CoT, we simply append the string ``Let's think step by step.'' \cite{zeroShotCoT} to a zero-shot prompt like the one shown above in a newline (after ``Answers'').

\finishchapterappendix
\clearpaperprefix

\part{Writing Competence}

\setpaperprefix{p03:}
\chapter{LLMs can Perform Multi-Dimensional Analytic Writing Assessments: A Case Study of L2 Graduate-Level Academic English Writing}
\label{ch:analytic-writing-assessment}

\section{Corpus\label{sec:corpus}}

\paragraph{Overview} Our corpus consists of 141 literature reviews written in English by 51 L2 graduate students, with an average word count of 1321 (930 excluding references). The reviews cover five broad topics from the humanities and social sciences, chosen to minimize the need for specialized disciplinary knowledge: (1) the social consequences of legalized cannabis, (2) the Canadian linguistic landscape, (3) online learning, (4) lessons from the COVID-19 pandemic, and (5) pacifism. Essays on topics 1, 3, and 5 were written individually, while those on topics 2 and 4 were completed collaboratively by 2-4 authors.

The corpus is a result of a large research project conducted at the University of Saskatchewan, a Canadian public research university, in 2021 with an aim to examine the developmental trajectory of literature review writing skills among L2 graduate students. The project involved three rounds of a 5-unit online tutorial series conducted over the course of 2021, with each round lasting 13 weeks (see Appendix~\ref{app:corpus} for details). Participation was voluntary, with 31 participants completing all five writing tasks across all rounds, and 20 further students completing at least one task before withdrawing.

\paragraph{Our Previous Studies}
The corpus has been used in our previous studies \citep{li2023assessment, li2023developing, makarova2024can}, although it has not been made public until now. These three studies only use a subset of the corpus, namely essays written individually or those based on topics 1, 3, and 5. 

Among these studies, \citet{li2023assessment, li2023developing} focus on individual writing development without examining feedback comments, placing their work within English for Academic Purposes rather than AWE. While \citet{makarova2024can} explore ChatGPT’s ability to assess L2 academic writing, they only compare model output to averaged human scores and aggregated comments, lacking criterion-level analysis. Their analysis is limited to surface features (e.g., word count, type-token ratio, comment length) and does not consider different prompting conditions. In contrast, this study offers a broader evaluation using the full corpus, distinct methodologies, and a more fine-grained analysis, with no substantial overlap with our prior work.

\paragraph{Essay Authors} The corpus authors comprise a diverse group of L2 learners, representing a wide range of first languages and enrolled in graduate programs across various disciplines at multiple Canadian universities. Their English proficiency ranged from upper-intermediate to advanced, with an average score equivalent to IELTS band score\footnote{\url{https://ielts.org/take-a-test/your-results/ielts-scoring-in-detail}.} 7 based on conversions from various standardized English language tests. Scores varied from IELTS 6.5 to 8.5, with a standard deviation of 0.55.

To support their writing, authors received a curated bibliography for each writing task, designed to facilitate literature review writing while reducing the burden of bibliographic searches. Before submitting their final drafts for expert assessments, they participated in peer review (for topics 1, 3, and 5) or group collaboration (for topics 2 and 4). These two measures were intended to enhance the overall quality of the submitted essays.

\paragraph{Human Assessments} Most essays in the corpus were assessed by three (94.3\%) or two (5.0\%) independent human experts. As illustrated in Fig.~\ref{fig:illustraion}, the assessments consist of scores on a 10-point scale and comments based on 9 analytic assessment criteria. While scores were required, comments were optional for the assessors. Six assessors with professional experience in English language teaching assessed at different stages of the research project. Table~\ref{tab:feedbackRate} provides basic information about them.

\begin{table}[!htbp]
    \centering
    \small
    \begin{tabular}{lllllll}
    \toprule
    Code & Role & Rounds & Topics & \# Essays \\
    
    \midrule
    A & Graduate RA & 1 & 1-5  &  27 \\
    B & Graduate RA &  1-3 & 1-5 &   141  \\
    C & Faculty Member & 1-3 & 1, 2, 5 &  93 \\
    D & Faculty Member & 1 & 2 &  4 \\
    E & Faculty Member & 1-3 & 3, 4 &  43 \\
    F & Graduate RA & 2, 3 & 1-5 & 106  \\
    \bottomrule
    \end{tabular}
    
    \caption[Human assessors and their coverage of graduate essays]{Six human assessors (A--F) rated graduate literature reviews. Each row lists the assessor’s role, assessment rounds, writing topic IDs, and number of essays assessed. RA denotes research assistant. Assessors C and E never rated the same essay.}
    \label{tab:feedbackRate}
\end{table}

    
    

The 9 assessment criteria include: (C1) material selection; (C2) material integration and citation; (C3) quality of key components; (C4) logic of structure; (C5) content and clarity of ideas; (C6) coherence (flow of ideas) ; (C7) cohesion (use of connectors); (C8) grammar and sentence structure; and (C9) academic vocabulary. Comparatively, criteria C2, C8, and C9 are more technical and objective, since there are clearer rules and conventions governing proper citation practices, grammatical correctness, and appropriate academic word usage. In contrast, other criteria require more interpretive judgment, making them relatively more subjective in nature. See Table~\ref{tab:assessmentCriteria} in Appendix~\ref{app:criteria} for details about these criteria.

\paragraph{Assessment Quality}  The 31 students who completed all writing tasks evaluated the quality of human assessments on a 4-point scale in an anonymous final project survey. Based on the 30 submitted survey responses, all participants agreed that the assessments were at least ``useful'' (rating = 3), with 24 participants (80\%) rating them as ``very useful'' (rating = 4). 

\paragraph{Data Contamination} Since the corpus was created prior to the release of ChatGPT and has never been made public, it contains no LLM-generated contents and is free from the risk of data contamination \citep{jacovi-etal-2023-stop, sainz-etal-2023-nlp}, making it an ideal resource for LLM evaluation.









\section{ProEval: A Novel Feedback Comment Quality Evaluation Framework\label{sec:evalOfComments}}

A common approach to evaluating feedback comment quality for an
essay uses manual judgments (e.g., rating on a Likert scale), since generating essay-level feedback is an open-ended task. However, this approach is expensive, time-consuming, not scalable, and may not always be reproducible. 

For L2-related feedback comments, common criteria for assessing comment quality include specificity, relevance, helpfulness \citep{han-etal-2024-llm, stahl-etal-2024-exploring, behzad-etal-2024-assessing, behzad-etal-2024-leaf}, and the ability to identify writing problems \citep{stahl-etal-2024-exploring, behzad-etal-2024-assessing, behzad-etal-2024-leaf}. These criteria reflect a common and practical need of L2 learners to be shown specific problems in their essays and how to correct them to improve their writing quality.

\subsection{The Framework}

\begin{figure*}[!htbp]
    \centering
    \small
    \includegraphics[width=1\linewidth]{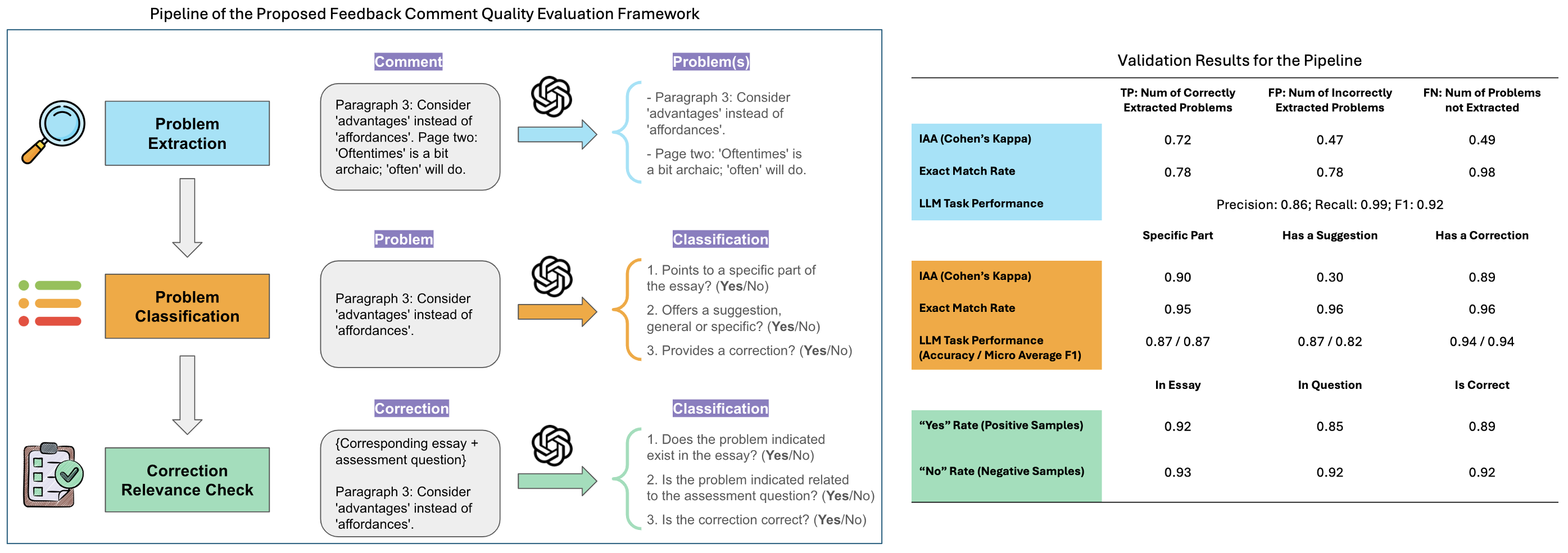}
    \caption[ProEval feedback evaluation pipeline and validation]{Left, ProEval extracts problems from a sample vocabulary comment, classifies each problem by specificity, suggestion, and correction, and checks whether the correction is relevant and correct. Right, extraction and classification report agreement between two human annotators (Cohen's kappa and exact matches) alongside model performance against adjudicated annotations. Extraction counts correct, spurious, and missed problems and reports precision, recall, and their harmonic mean (F1). Classification reports accuracy and micro-F1. For the relevance check, expected answers are yes for matched essay--question pairs and no for randomly mismatched pairs.}
    \label{fig:novelCommentEvalFramework}
\end{figure*}

To address the issues of manual judgment, we propose \textbf{ProEval}, an automatic \textbf{pro}blem-focused \textbf{eval}uation framework that \textit{evaluates the quality of a feedback comment in terms of its ability to effectively identify relevant writing problems within the assessed essay.} As illustrated in Fig.~\ref{fig:novelCommentEvalFramework} (left), the framework utilizes LLMs to extract problems identified in feedback comments and to characterize their specificity and potential helpfulness. Rather than prompting an LLM to directly rate comment quality, which raises concerns about the reliability of LLM-based evaluators \cite{doddapaneni-etal-2024-finding}, our approach prioritizes transparency and interpretability by grounding evaluation in concrete, observable features.

More concretely, ProEval consists of the following three steps, with the first two steps automated by \textsc{GPT-4o-2024-11-20} \cite{openai2024gpt4ocard} and the last step by \textsc{GPT-4-Turbo-2024-04-09} \cite{openai2023gpt4}. See Appendix~\ref{app:framework} for additional details and explanations.

\paragraph{Problem Extraction} We start out by extracting any writing problems stated or implied in assessment comments, along with any relevant contextual information for each problem, such as further explanations, suggestions for improvement, concrete corrections, or clarifying questions. We define a problem as any writing-related issue that affects the quality of the writing, such as citation errors, logical flaws, or grammatical mistakes.

\paragraph{Problem Classification} The extracted problems are further characterized along three dimensions: whether an extracted problem \textbf{(1)} points to a specific part of the essay, \textbf{(2)} includes any form of suggestion (general or specific), and \textbf{(3)} provides a concrete correction that can be directly applied to fix an identified problem. These classifications offer a quantifiable way to assess the \textit{specificity} and \textit{potential helpfulness} of related comments.

\paragraph{Correction Relevance Check} We perform a sanity check to determine whether the proposed correction (and thus the comment) is in fact relevant to the original essay. The Correction Relevance Check also contains three binary classification questions for a more nuanced relevance analysis: \textbf{(1)} does the problem indicated in the correction exist in the essay? \textbf{(2)} is the indicated problem related to the given assessment question? and \textbf{(3)} is the correction correct? 

The results show that both human- and LLM-provided corrections are highly relevant, with answers to those three questions being ``Yes'' typically above 90\% time (see Table~\ref{tab:overallRelevanceCheckResults} in Appendix~\ref{app:relevanceCheck}). We thus focus on the Problem Classification results in the next two sections.  


\subsection{Validations of the Framework}


The basic idea of ProEval is to break down a complex and inherently subjective evaluation task into multi-level subtasks that are easy for humans to verify and well-suited for LLMs to perform. To validate that, the first author and a paid graduate student in Linguistics (native speaker) first annotated some held-out samples for training and developing the annotation guidelines. Each then independently annotated at least another 200 samples containing human- and LLM-generated comments or problems for Problem Extraction and Problem Classification. Afterward, they met to resolve disagreements before the inter-annotator agreement (IAA) was calculated.

We measure IAA using Cohen's Kappa. As is known \cite{Feinstein1990}, Cohen's Kappa can provide misleading values with highly imbalanced class distributions. We therefore also provide exact match rates which have not been corrected for random agreement. Fig.~\ref{fig:novelCommentEvalFramework} (right) shows that the IAA is typically high. When the Cohen's Kappa is low due to class imbalance (i.e., problems being incorrectly or not extracted is uncommon or rare and nearly all extracted problems contain a suggestion), the exact match rates are high. LLM task performance, evaluated based on the resolved annotations, is also notably high (e.g., 0.92 F1 for Problem Extraction and at least 87\% accuracy for the classification tasks in Problem Classification).

We automatically evaluate LLM performance on the Correction Relevance Check by assuming that human-identified corrections are generally relevant. Specifically, we assess whether the LLM classifies these corrections as mostly \textit{relevant} when presented with their corresponding essays and assessment questions (positive samples), and as mostly \textit{irrelevant} when paired with random essays and questions (negative samples). As shown in Fig.~\ref{fig:novelCommentEvalFramework} (right), our results confirm this expectation.

\section{Further Analyses\label{sec:furtherAnalyses}} 

This section reexamines the assumption underlying our proposed feedback comment quality evaluation framework, i.e., ProEval, and evaluates the reliability of LLM-generated assessments.

\subsection{Re-examining Our Assumption about Feedback Comment Quality} 

ProEval assumes that the quality of a feedback comment is related to how well it identifies relevant writing problems of an assessed essay. The framework extracts and characterizes problems of assessed essays identified in comments to evaluate the specificity and helpfulness of these comments.

To assess this assumption, we adopt an LLM-as-a-judge approach \cite{zheng2023judgingllmasajudge}, prompting \textsc{openai-o1-mini-2024-09-12} (o1-mini, \citealp{openai2024openaio1card}) to directly assess the specificity and helpfulness of a feedback comment, given the corresponding essay and assessment question on a 10-point scale. We do not define specificity and helpfulness to avoid injecting biases and choose all comments, generated by humans and LLMs, from one subjective criterion (C6: coherence or flow of ideas) and one objective criterion (C9: academic vocabulary) to balance our examination. We then calculate the average Spearman rank correlations between these two scores produced by o1-mini and the number of different types of problems identified by ProEval under varying conditions. 

The results in Table~\ref{tab:specificityHelpfulnessCorr} shows that the characteristics extractable from applying ProEval correlate very well with the o1-mini-assigned specificity and helpfulness scores. In particular, the number of problems that mention specific essay parts and offer corrections appears to be overall stronger signals of specificity and helpfulness than the mere number of problems, which shows negligible correlations for comments from IM 1 or IM 2. This shows the potential of ProEval in providing a more fine-grained and interpretable measurement of specificity and helpfulness levels of comments.

\begin{table}[!htbp]
    \centering
    \normalsize

\begin{tabular}{llrrr}
\toprule
        &             &  \#Problems &  \#Specific &  \#Corrections \\
Condition &  &            &                 &               \\
\midrule
Humans & Specificity &       0.57 &            0.66 &          0.63 \\
        & Helpfulness      &       0.65 &            0.70 &          0.62 \\
LLMs & Specificity      &       0.62 &            0.80 &          0.61 \\
        & Helpfulness      &       0.64 &            0.77 &          0.58 \\ \midrule
        
C6 & Specificity &       0.68 &            0.78 &          0.51 \\
        & Helpfulness &       0.72 &            0.74 &          0.48 \\

C9 & Specificity &       0.59 &            0.79 &          0.77 \\
        & Helpfulness &       0.64 &            0.76 &          0.74 \\ \midrule

IM 1 & Specificity &       -0.02 &            0.63 &          0.43 \\
        & Helpfulness &      -0.03 &            0.50 &          0.44 \\

IM 2 & Specificity &       -0.02 &            0.63 &          0.43 \\
        & Helpfulness &     0.09 &            0.48 &          0.38 \\

IM 3 & Specificity &     0.22 &            0.33 &          0.31 \\
        & Helpfulness &     0.23 &            0.30 &          0.24 \\

\bottomrule
\end{tabular}

    \caption[Correlations between feedback ratings and problem counts]{Mean Spearman correlations of o1-mini feedback ratings with counts of all problems, passage-specific problems, and problems with corrections. C6 and C9 assess coherence and academic vocabulary. Models assess criteria jointly (IM 1), sequentially (IM 2), or independently (IM 3).}
    \label{tab:specificityHelpfulnessCorr}
\end{table}

\subsection{Reliability of LLM-generated Assessments} 

We evaluate the reliability of LLM-generated assessments across different realistic conditions that mirror potential real-world use cases. To prevent experimental confounding, we change only one condition at a time for a given LLM in a specific interaction mode, assuming that users tend to interact with their chosen LLM in a consistent manner.

First, we consider \textsc{gpt-4o-2024-08-06} (GPT-4o-Aug) in IM 1 with the default prompt setting from Section~\ref{sec:prompting} as the baseline. To test the effect of model variant, we run the same experiment but with \textsc{gpt-4o-2024-05-13} (GPT-4o-May). We also prompt GPT-4o-Aug while varying one of the four conditions in the default prompt setting (see Section~\ref{sec:prompting}) by (1) removing the helpful information from the system prompt, (2) excluding references in the input essays, (3) instructing LLMs to produce a comment before a score, or (4) setting temperature to 1 to increase output randomness. 

To ensure the comprehensiveness of our experiments, we prompt GPT-4o-May in IM 2 and IM 3 under default prompt setting to study the effect of model variant under other interaction modes. We also prompt Llama-3 in IM 1 changing the first three conditions in the default prompt setting mentioned in the last paragraph. The baselines here are GPT-4o-Aug and Llama-3 prompted under respective interaction modes from Section~\ref{sec:prompting}.

We use QWK and AAR1 and three widely adopted machine translation metrics, i.e., BLEU \citep{papineni2002bleu}, ROUGE-L \citep{lin-2004-rouge}, and BERTScore \citep{bert-score}, to evaluate the reliability of the generated scores and comments between contrastive condition pairs, respectively. 

The results in Table~\ref{tab:reliabilityResults} show that LLMs are capable of generating highly stable scores, with an AAR1 score at least 0.81 and mostly above 0.9 across all conditions. Their generated comments are also decently similar with BERTScore typically no lower than 0.67. A small-scale manual check and a correlation analysis performed in Appendix~\ref{app:furtherAnalyses} further verify the validity of BERTScore in measuring comment similarity.

\begin{table}[!htbp]
    \centering
    \normalsize
    
\begin{tabular}{l|cc}
\toprule            
                   &  Scores &  Comments \\
\midrule
                 GPT-4o-May & 0.82 / 0.98 &  0.21 / 0.39 / 0.70  \\
           SP Simplification & 0.78 / 0.98 &  0.24 /    0.43 /       0.72 \\
                Exclusion of References & 0.69 / 0.95 &  0.26 /    0.44 /       0.73 \\
               Comment First & 0.75 / 0.96 &  0.19 /    0.32 /       0.58 \\
                  Temperature=1, run\#1 & 0.73 / 0.96 &  0.10 /    0.30 /       0.67 \\
                  Temperature=1, run\#2 & 0.79 / 0.98 &  0.10 /    0.31 /       0.67 \\ \midrule \midrule
             GPT-4o-May (IM 2) & 0.81 / 0.99 &  0.15 /    0.29 /       0.70 \\
             GPT-4o-May (IM 3) & 0.83 / 1.00 &  0.20 /    0.31 /       0.71 \\ \midrule \midrule
Llama3: SP Simplification & 0.66 / 0.88 &  0.25 /    0.44 /       0.73 \\
Llama3: Exclusion of Refs & 0.71 / 0.90 &  0.25 /    0.44 /       0.74 \\

Llama3: Comment First & 0.51 / 0.81 &  0.24 /    0.44 /       0.72 \\
\bottomrule
\end{tabular}
    
    \caption[Stability of essay scores and comments under changes in assessment conditions]{Agreement with default GPT-4o-Aug or Llama-3 (bottom) within each mode. Scores give quadratic weighted kappa / fraction within one point. Comments give BLEU / ROUGE-L / BERTScore. SP means system prompt. Criteria are assessed jointly unless sequential (IM 2) or independent (IM 3).}
    \label{tab:reliabilityResults}
\end{table}

\section*{Chapter-Specific Limitations}

\paragraph{Generality of Findings} This study focuses on L2 graduate-level academic writing, specifically literature reviews in the humanities and social sciences. While this domain represents a significant subset of academic writing, the findings may not generalize to other genres (e.g., technical reports, creative writing) or proficiency levels (e.g., undergraduate or professional writers). Additionally, our study is limited to English, a high-resource language, which means our results may not be indicative of LLMs' capabilities in other languages, particularly low-resource ones. Future research should explore the applicability of our findings across diverse writing contexts and linguistic backgrounds.

\paragraph{Weakness of Our Assumption About Feedback Quality} A key limitation of our approach is that it does not account for other factors that may influence the \textit{perceived} quality of a feedback comment, such as politeness (e.g., rude comments may not be well received) or the logical coherence of the argument (e.g., illogical comments could be misleading). However, this concern is less pronounced for LLM-generated feedback comments, as LLMs are trained to align with human preferences and social norms \citep{ouyang2022traininglanguagemodelsfollow}. Moreover, these factors could potentially be incorporated into our framework by adding additional steps focused on politeness and argumentation etc.

\paragraph{Indirect Evaluation of Feedback Quality} While our approach to measuring the general quality of LLM-generated assessments is intuitive and simple, it is inherently indirect. A large-scale manual evaluation remains necessary to more accurately assess and compare the quality of human- and LLM-generated multi-dimensional analytic assessments. Due to resource constraints, we leave this investigation to future studies.

\paragraph{Limited Validation and Reliability Testing} Due to time and resource constraints, we were unable to comprehensively validate our proposed feedback comment quality evaluation framework. As a result, we may have overlooked some potential issues with the framework or the LLM outputs. Similarly, the reliability assessments we conducted are limited, with only one factor being changed at a time in each evaluation. More extensive experiments are needed to further validate our claim that LLM-generated assessments are generally reliable and to explore the conditions influencing this reliability.

\beginchapterappendix

\finishchapterappendix
\clearpaperprefix

\setpaperprefix{p04:}
\chapter{Catch Me If You Can? Not Yet: LLMs Still Struggle to Imitate the Implicit Writing Styles of Everyday Authors}

\section{Methodology\label{sec:methodology}}

This study evaluates whether LLMs can mimic a user's implicit writing style using only a few prior examples without any explicit stylistic instructions. We consider a realistic scenario, as visualized in Figure~\ref{fig:styleMimickingIllustration}, where users provide a handful of writing samples and a content summary, reflecting typical few-shot prompting, without describing their style in detail (which may also be challenging if feasible). This setup requires no model customization and offers a scalable path to personalization. While writing styles can evolve, a phenomenon studied in stylochronometry \citep{can2004change}, they primarily focus on long-term changes in the writing of novelists or public figures \citep{stamou2007stylochronometry, klaussner2015stylochronometry}. In our context, we assume that individuals tend to maintain a relatively stable style in everyday writing, making this assumption both practical and justified.

\begin{figure*}[!htbp]
    \centering
    \includegraphics[width=\linewidth]{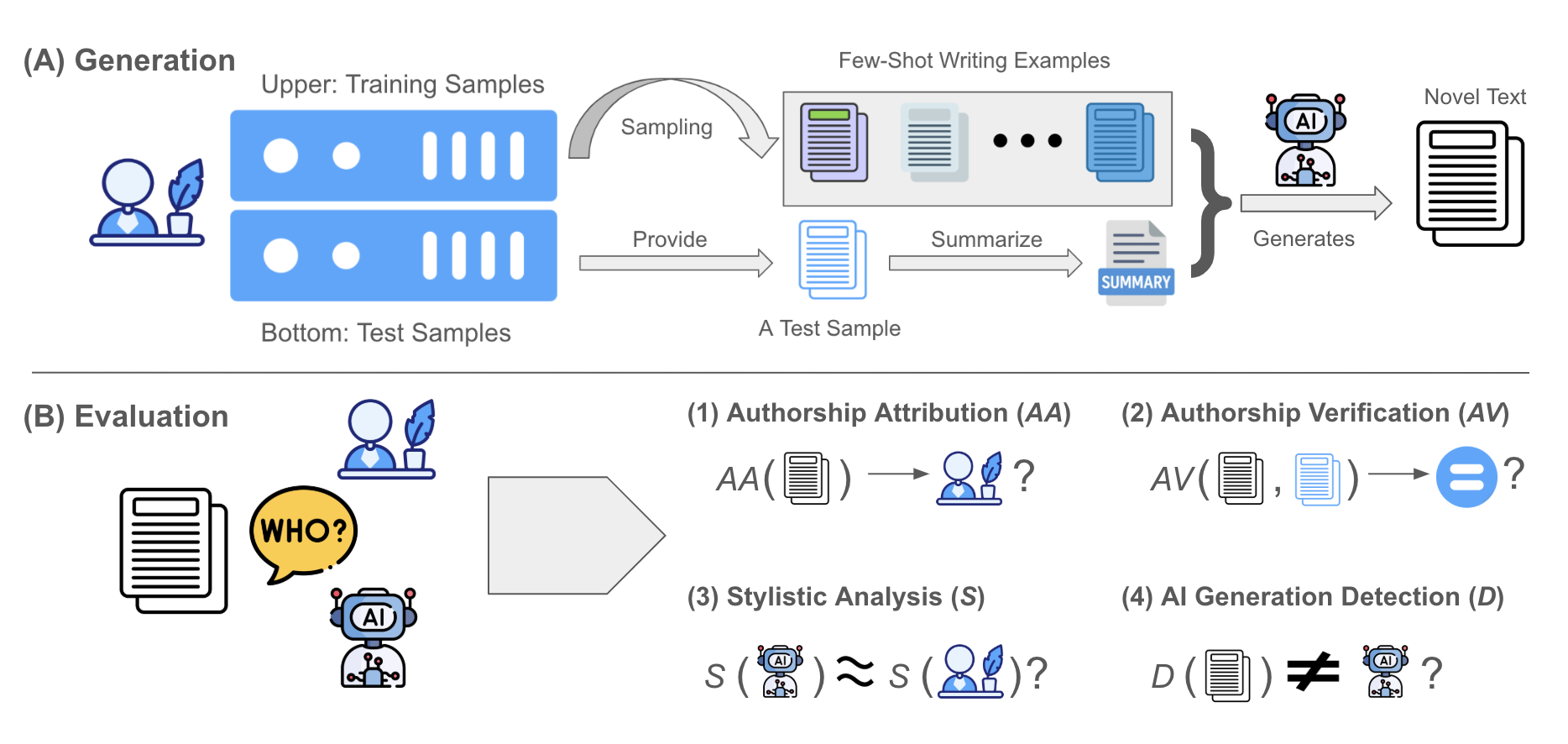}
    \caption[Personal-style generation and four evaluation methods]{(A) The language model receives samples from an author's training split and a content summary of a held-out test text. (B) Authorship attribution (AA) predicts the author of the generated text. Authorship verification (AV) tests whether it and the held-out text appear to share an author. Stylistic analysis compares the generation with the author's style model, and GPTZero tests whether it is classified as human-written.}
    \label{fig:methodologyIllustration}
\end{figure*}

Figure~\ref{fig:methodologyIllustration} provides an overall visual illustration of our methodology with the rest of the section structured as follows. Section \ref{subsec_task_setup} defines the task setup, \ref{sec:evaluation} presents the evaluation framework, \ref{subsec_dataset} describes the datasets, and
\ref{subsec_task_rationales} discusses our design choices and limitations.

\subsection{Task Setup and Notations}
\label{subsec_task_setup}

We formalize the task of implicit personalized writing imitation  and describe the task setup and notations. Given a human author $a \in A$, where $A$ is the set of all authors, let $T_a$ denote the collection of distinct writing samples available from author $a$. We split $T_a$ into a training set $T_a^{tr}$ for sampling few-shot writing examples and a test set $T_a^{te}$ for evaluation. For any sample $t_a \in T_a^{te}$, we prompt an LLM $L$ with $n$ writing samples $T_a^{tr'} \subseteq T_a^{tr}$ and a content summary $S_{t_a}$ of $t_a$ to generate a new text $t_a^L$, or formally, $L(T_a^{tr'}, S_{t_a}) \rightarrow t_a^L$. See Figure~\ref{fig:methodologyIllustration} (A) for an illustration. Here, the summary $S_{t_a}$ is used to fix the content (or semantics) of the generated text, so that we can focus our evaluation on how well $t_a^L$ aligns with the author's writing style in a semantically controlled condition. 

We evaluate the implicit personalized writing imitation capabilities of an LLM $L$ by assessing both the stylistic fidelity of the generated text $t_a^L$ to the overall writing style of author $a$ and how closely $t_a^L$ aligns with the specific test sample $t_a$ in terms of inherent style.

\subsection{Personalized Writing Evaluation Framework}
\label{sec:evaluation}

To assess the extent to which LLMs can replicate implicit personal writing style, we propose a multi-angle evaluation framework grounded in computational authorship analysis and human-likeness detection, illustrated in Figure~\ref{fig:methodologyIllustration} (B). This framework contains four components as follows.

\begin{itemize}
    \item An \textbf{authorship attribution model} $\text{AA}(t) \rightarrow a$, which predicts the most likely author $a \in A$ for a given text $t$. It is trained on human-authored texts (training samples from authors, $T_a^{tr}$) and used to test whether the generated text is correctly attributed to the target author.
    
    \item An \textbf{authorship verification model} $\text{AV}(t, t') \rightarrow \{0, 1\}$, which returns 1 if both texts $t$ and $t'$ are judged to be written by the same author, and 0 otherwise. This model is applied to compare each generation with its corresponding human-written reference text.

    \item A \textbf{style model} $X_a$ for each author $a \in A$, built from the distributional and stylistic features of their writing samples $T_a$. For each test text $t$, we compute its Mahalanobis distance to each author's style model in the same dataset. We define \textbf{style accuracy} as the percentage of test texts for which this distance is smallest for the target author. For a human-written text, the target author is its original author, whereas for a generated text, it is the author whose writing style the LLM is prompted to imitate. In contrast to AA and AV models, which capture \textit{implicit} style patterns through fine-tuning, this approach provides an explicit criterion for evaluating whether the generated text mimics an individual’s style.

   \item An \textbf{AI generation detector} $D(t)$ that classifies whether a text $t$ appears human-written or AI-generated. We use GPTZero\footnote{\url{https://gptzero.me/}.}
 for its strong performance in AI text detection. This complements the other three metrics by assessing human-likeness, providing an additional perspective beyond stylistic fidelity.

\end{itemize}

Together, these metrics allow us to computationally probe whether LLM-generated text exhibits stylistic consistency with the target author, enabling reliable evaluation of personalized generation.

\subsection{Data Domains}
\label{subsec_dataset}

We use portions of the four datasets listed in Table~\ref{tab:datasets} for our evaluation: Enron \cite{klimt2004enron}, Blog \cite{schler2006blog_corpus}, CCAT50 \cite{liu2011reuter}, Reddit \cite{volske-etal-2017-reddit_dataset}. These datasets cover emails, blogs, news articles, and online forums from 400 authors in total.

\begin{table*}[!htbp]
    \centering
    \small
    \setlength{\tabcolsep}{3pt}
    \begin{tabular}{lllllllll}
    \toprule
    Dataset & Genre & \shortstack{\#\\Authors} & \shortstack{\#\\Samples} & \shortstack{Avg\\Length} & \shortstack{AV Acc.\\(\%)} & \shortstack{AA Top-5\\Acc. (\%)} & \shortstack{Style Acc.\\(\%)} & \shortstack{\%\\Human} \\ \midrule

    Enron & Emails & 150 & 3,884 & 309 & 88.9 & 79.8 & 79.4 & 99.2 \\
    Blog & Blogs & 100 & 25,224 & 319 & 91.4 & 95.5 & 81.9 & 99.5 \\

    CCAT50 & News articles & 50 & 2,500 & 584 & 89.2 & 94.9 & 69.1 & 100\\

    Reddit & Online forums & 100 & 8,451 & 333 & 87.7 & 89.7 & 73.8 & 100 \\
    
    \bottomrule
    \end{tabular}
    \caption[Human writing samples and baseline performance by dataset]{Human test texts by genre, with mean length in words. Authorship verification (AV) measures correct same-author and different-author decisions. Authorship attribution (AA) credits the true author among the top five predictions. Style accuracy counts texts closest to their own author's style model. The final column gives the percentage GPTZero classified as human-written.}
 
    \label{tab:datasets}
\end{table*}

Their communicative settings differ, but the genre labels do not by themselves establish a single ordering of formality or structural constraint. Appendix~\ref{app:genre-analysis} analyzes the human-authored samples used in this study. The measured features distinguish news from personal and conversational writing most clearly, while email and forum writing show overlapping properties. These contrasts provide context for evaluating stylistic imitation across the four datasets.

We perform careful sampling with length control on the original datasets and evenly split the selected samples into train and test sets (See Appendix \ref{appendix_data_split} for details). Besides length control, our sampling is randomized. This helps ensure the representativeness of the obtained samples, considering the large scale of the sampling.

\subsection{Discussion of Task Design Rationale}
\label{subsec_task_rationales}
While fine-tuning is often viewed as a reliable method for achieving personalized generation \cite{tan2024democratizing, zhang2024personalization}, we intentionally avoid it in our study. First, real-world users typically provide only a limited number of writing samples, which is insufficient for effective fine-tuning. Second, maintaining separate fine-tuned models for each user is costly and impractical at scale \cite{han2024parameter}. 

Finally, complex prompting techniques that involve multiple back-and-forth iterations with the LLMs \citep[e.g.,][]{cho-etal-2025-tuning,bhandarkar2024emulating} would introduce significant latency and API overhead, making them unsuitable for real-time use \cite{shekhar2024towards}.

Instead, we adopt a more practical approach grounded in how users typically interact with LLMs via a graphical interface, using only a few prior writing samples stored from earlier interactions. We focus on few-shot prompting, requiring just a single API call, and compare with the zero-shot scenario, used as a baseline to contextualize the effectiveness of few-shot prompting. As emphasized throughout this chapter, our primary goal is to rigorously evaluate how well LLMs can imitate an individual's writing style, given minimal guidance. While we rely on random sampling for few-shot examples in our main experiments, we also conduct follow-up analyses exploring whether sampling based on topic or length similarity can further enhance stylistic similarity, among others.

\section*{Chapter-Specific Limitations}

Our study presents several limitations. First, while we propose a comprehensive computational evaluation framework, we do not include large-scale human evaluations. Manual assessments may reveal aspects of stylistic fidelity or perceived authorship not captured by automated metrics.

Second, our analysis is constrained to within-genre personalization; that is, the writing genre of the prompt examples matches that of the generated text. Cross-genre style transfer remains unexplored due to the lack of multi-genre corpora authored by the same individual.

Third, the generality of our findings is bounded by the four English-language datasets used, which, although diverse in domain, may not capture the full variability of real-world writing.

Finally, our authorship analysis models are trained on relatively small sample sizes per author, which could limit their robustness, especially for authors with minimal stylistic consistency.

Future work should incorporate broader linguistic and demographic diversity, include human evaluations, and explore personalization across modalities and genres.

\beginchapterappendix

\finishchapterappendix
\clearpaperprefix

\part{Visual Referential Communication}

\setpaperprefix{p05:}
\chapter{LVLMs are Bad at Overhearing Human Referential Communication}
\label{ch:overheard-visual-reference}

\section{Results\label{sec:results}}

\begin{figure*}[!htbp]
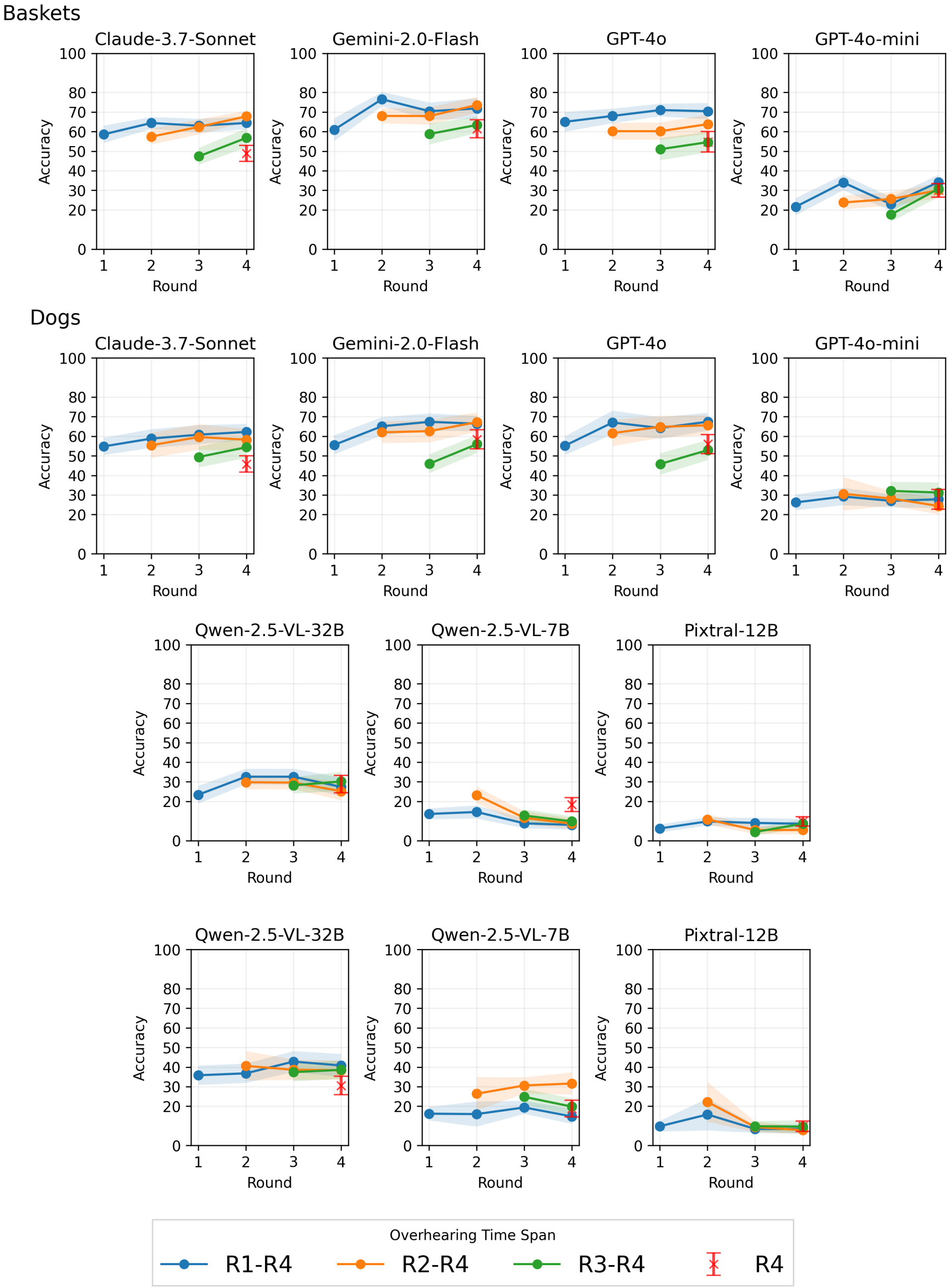

    \centering
    \thesisgraphicpanel[0.840\linewidth]{0.0000}{0.1320}{0.4190}{0.0000}{figures/main_results.png}\par
    \thesisgraphicpanel[0.606\linewidth]{0.5810}{0.1320}{0.0000}{0.0420}{figures/main_results.png}\par
    \thesisgraphicpanel[0.578\linewidth]{0.3200}{0.0000}{0.2700}{0.8730}{figures/main_results.png}\par
    \caption[Overhearer matching accuracy by model, image set, and start round]{Mean percentage of target cards matched correctly by each model. In each block, the top row shows baskets and the bottom row shows dogs. Columns show models. A trajectory starts where the overhearer first receives a transcript and continues through round~4. The red point uses round~4 alone. Shading and error bars show 95\% confidence intervals. Human partners who took part in the dialogue achieved 100\% in every round.}
    \label{fig:main_results}
\end{figure*}

Figure~\ref{fig:main_results} shows the average accuracy (with 95\% confidence intervals) of various LVLMs on the overhearer matching task across multiple rounds. We compare performance among the models for a single round and for sequences of rounds with different starting points. The latter captures the experience of ``late overhearers'' \citep{Schober1989}.

To interpret these results, we first examine the performance of the LVLMs at single rounds to evaluate how well they 
resolve real-world object references in spontaneous, interactive conversations. We then analyze how their performance evolves when initialized from different starting rounds, providing insights into their potential as embodied agents. Lastly, we conduct a robustness analysis.

\subsection{Performance at Single Rounds}

\paragraph{Proprietary LVLMs substantially outperform open-weight models.} As Figure~\ref{fig:main_results} shows, the large proprietary LVLMs (i.e. GPT-4o, Gemini-2.0-Flash, and Claude-3.7-Sonnet) achieve an average accuracy ranging from 45.8\%\ (Claude-3.7-Sonnet at R4 with a R4 start for dogs) to 76.5\% (Gemini-2.0-Flash at R2 with a R1 start for baskets). In contrast, the open-weight models achieve only 42.8\% accuracy at best (Qwen-2.5-VL-32B at R3 with a R1 start for dogs), and 4.4\% at worst (Pixtral-12B at R3 with a R3 start for baskets).

\paragraph{Model scaling appears beneficial for language grounding.} 
Model sizes of proprietary LVLMs are not publicly disclosed. But available information suggests that size and performance are correlated. Specifically, GPT-4o consistently outperforms GPT-4o-mini, and Qwen-2.5-VL-32B outperforms Qwen-2.5-VL-7B.
Furthermore, proprietary LVLMs are likely larger than other models, suggesting that larger models perform better.

\paragraph{LVLMs underperform human matchers.} Recall that in our corpus, all human director-matcher pairs completed the matching task with 100\% accuracy in every round, substantially outperforming all tested LVLMs, regardless of LVLM starting round. Prior research has shown that human overhearers also perform worse than interacting partners in matching tasks \citep{Schober1989, fox1999listening, tree2008overhearing, wilkes1992coordinating}. 
But unlike human overhearers, LVLM overhearers in our experiments can access the entire conversation for every matching decision, thanks to their built-in attention mechanisms. Despite this advantage, even state-of-the-art LVLMs fail to reliably exploit this additional conversational context to match human-level performance. This suggests that \textit{grounding spontaneous, naturalistic descriptions to visual referents remains a substantial challenge for LVLMs.}

\subsection{Performance Dynamics Across Rounds}


\paragraph{LVLMs fail to show consistent improvement 
on the same matching task over time.} 
To measure how each model's performance evolves over time, we use ordinary least squares (OLS) regression to model the overall performance trend shown in Figure~\ref{fig:main_results}. A run shows improvement only if the regression line has a positive coefficient with a \textit{p}-value less than $0.05$. The results in Table~\ref{tab:performanceOverRounds} confirm the performance gap between proprietary LVLMs and open-weight LVLMs, with the former  showing more desirable performance trends. However, even for the proprietary LVLMs, overall performance does not consistently improve for every starting round (the only exception is, surprisingly, the smallest proprietary model, GPT-4o-mini, 
for baskets). Often, the open-weight models even decrease.

\begin{table}[!htbp]
    \centering
    \normalsize
    
\begin{tabular}{lllll}
\toprule
 & Starting Round & R1 & R2 & R3 \\
Source & Model &  &  &  \\
\midrule
\multirow[t]{7}{*}{Baskets} & Claude-3.7-Sonnet & 1.6 & {\textcolor{ForestGreen}{5.2***}} & {\textcolor{ForestGreen}{9.4**}} \\
 & Gemini-2.0-Flash & {\textcolor{ForestGreen}{2.6*}} & 2.8 & 4.6 \\
 & GPT-4o & {\textcolor{ForestGreen}{1.9*}} & 1.8 & 3.6 \\
 & GPT-4o-mini & {\textcolor{ForestGreen}{2.7**}} & {\textcolor{ForestGreen}{3.1*}} & {\textcolor{ForestGreen}{13.2***}} \\
 & Qwen-2.5-VL-32B & 1.2 & -2.3 & 2.0 \\
 & Qwen-2.5-VL-7B & {\textcolor{red}{-2.3***}} & {\textcolor{red}{-7.3***}} & -3.0 \\
 & Pixtral-12B & 0.6 & {\textcolor{red}{-2.7**}} & {\textcolor{ForestGreen}{4.2**}} \\

\midrule \midrule

\multirow[t]{7}{*}{Dogs} & Claude-3.7-Sonnet & {\textcolor{ForestGreen}{2.4*}} & 1.4 & 5.0 \\
 & Gemini-2.0-Flash & {\textcolor{ForestGreen}{3.5***}} & 2.6 & {\textcolor{ForestGreen}{10.0**}} \\
 & GPT-4o & {\textcolor{ForestGreen}{3.4**}} & 2.0 & 7.1 \\
 & GPT-4o-mini & 0.3 & -3.1 & -0.8 \\
 & Qwen-2.5-VL-32B & 2.1 & -1.1 & 1.2 \\
 & Qwen-2.5-VL-7B & -0.1 & 2.6 & -5.0 \\
 & Pixtral-12B & -1.2 & {\textcolor{red}{-7.2**}} & -0.2 \\
\bottomrule
\end{tabular}


    \caption[Change in overhearer accuracy over successive rounds]{Ordinary least squares slopes for the percentage of targets matched correctly as a model overhears successive rounds of human dialogue. Columns indicate the first transcript supplied. Each slope gives the change in percentage points per round from that start through round 4. Green marks significant gains and red marks significant losses ($^{*}p<.05$, $^{**}p<.01$, $^{***}p<.001$).}
    \label{tab:performanceOverRounds}
\end{table}

We also analyze the overall performance trend using Spearman and Kendall rank correlations, which further validate these findings and show that even for a positive performance trend, the overall correlations remain small (see Appendix~\ref{app:overallPerformanceTrend}).  

We further measure the performance trend for the dialogues of each human pair, using  the same method. We then compute the percentage of human pairs for whom the LVLMs show consistent improvement over the  starting rounds. 
The results show that the models tested fail to show an overall improvement on at least 70\% of the human pairs (see also Table~\ref{tab:performanceOverTimeAcrossHumanPairs} in Appendix~\ref{app:overallPerformanceTrend}). 

Lastly, as a sanity check, we simply compute the percentage of times an LVLM shows monotonically increasing 
performance for each starting round across the two datasets. The results show that all LVLMs struggle to achieve a smooth, incremental performance improvement over time, since, for example, when starting from R1, the best model exhibits a monotonically increasing performance curve only 46\% of the time. See Table~\ref{tab:performanceMonotonicity} in Appendix~\ref{app:overallPerformanceTrend} for details.

\paragraph{LVLMs do not consistently benefit from an early start, unlike humans.} Given the characteristics of our corpus where object descriptions used in R1 tend to be much more elaborate than the subsequent rounds (see Figure~\ref{fig:corpus_example}), we expected LVLMs to perform better in their starting round if they begin with R1 than with R2 (or other later rounds).  However, no models 
show a significantly better performance in R1 than R2 as their starting rounds in paired t-tests (see Table~\ref{tab:startingRoundsDifsTTestsBaskets} in Appendix~\ref{app:results}). In fact, several LVLMs perform significantly better in their starting round when beginning with R2 rather than R1, including Gemini-2.0-Flash for baskets (7\% mean accuracy gain for R2, $p < 0.05$.) 

To study the overall performance differences between starting at an earlier round versus a later round, we use OLS regression to analyze the overall performance trend across the four starting 
points (i.e., R1, R2, R3, and R4). Table~\ref{tab:performanceOverStartingRounds} shows that two proprietary LVLMs (GPT-4o and Claude-3.7-Sonnet) generally perform better the earlier overhearing starts, but none of the 
other LVLMs show such a performance pattern. 

\begin{table}[!htbp]
    \centering
    \small 

    

\begin{tabular}{lll}
\toprule
Source & Baskets & Dogs \\
Model &  &  \\
\midrule
Claude-3.7-Sonnet & {\textcolor{red}{-3.9***}} & {\textcolor{red}{-3.3**}} \\
Gemini-2.0-Flash & -0.8 & -0.8 \\
GPT-4o & {\textcolor{red}{-4.0***}} & -1.3 \\
GPT-4o-mini & {\textcolor{ForestGreen}{1.9*}} & 0.6 \\
Qwen-2.5-VL-32B & 1.5 & -1.9 \\
Qwen-2.5-VL-7B & 0.4 & 0.6 \\
Pixtral-12B & 0.4 & -1.2 \\

\bottomrule
\end{tabular}
\caption[Change in overhearer accuracy with later starts]{Ordinary least squares slopes for matching accuracy as the model's first transcript shifts from round 1 to round 4. Each slope gives the change in percentage points per round of delay. Negative slopes favor earlier starts. Green and red mark significant positive and negative slopes, respectively ($^{*}p<.05$, $^{**}p<.01$, $^{***}p<.001$).}

    \label{tab:performanceOverStartingRounds}
\end{table}

In principle, with an earlier start, an LVLM reads in more conversation between the human director and matcher, so it should better understand the subsequent rounds of conversations, compared to when it begins at a later round. We compare the mean accuracy differences of overlapping rounds between an early start and a late start using paired t-tests 
(see Table~\ref{tab:meanDiffBetweenOverlappingRounds} in Appendix~\ref{app:results}).
Proprietary LVLMs tend to benefit more from an early start, in terms of performance gain over subsequent rounds, than open-weight models. This suggests that these open-weight models are less able to use previous discourse effectively to capture the dynamics of language use over time.


\subsection{Robustness Analysis\label{sec:robustness}} 




An AI 
agent should understand not only the dynamically-evolving entrained-upon expression used by a human pair for a referent, but also that
different pairs of human discourse participants entrain upon different expressions for the same referent. The agent should also be robust to object ordering in the input image. We tested matching performance on R1 for the two best-performing LVLMs, GPT-4o and Gemini-2.0-Flash, across human pairs, using different object orderings in each of 30 runs
for each pair. 

\begin{figure}[!htbp]
    \centering
    \includegraphics[width=\linewidth]{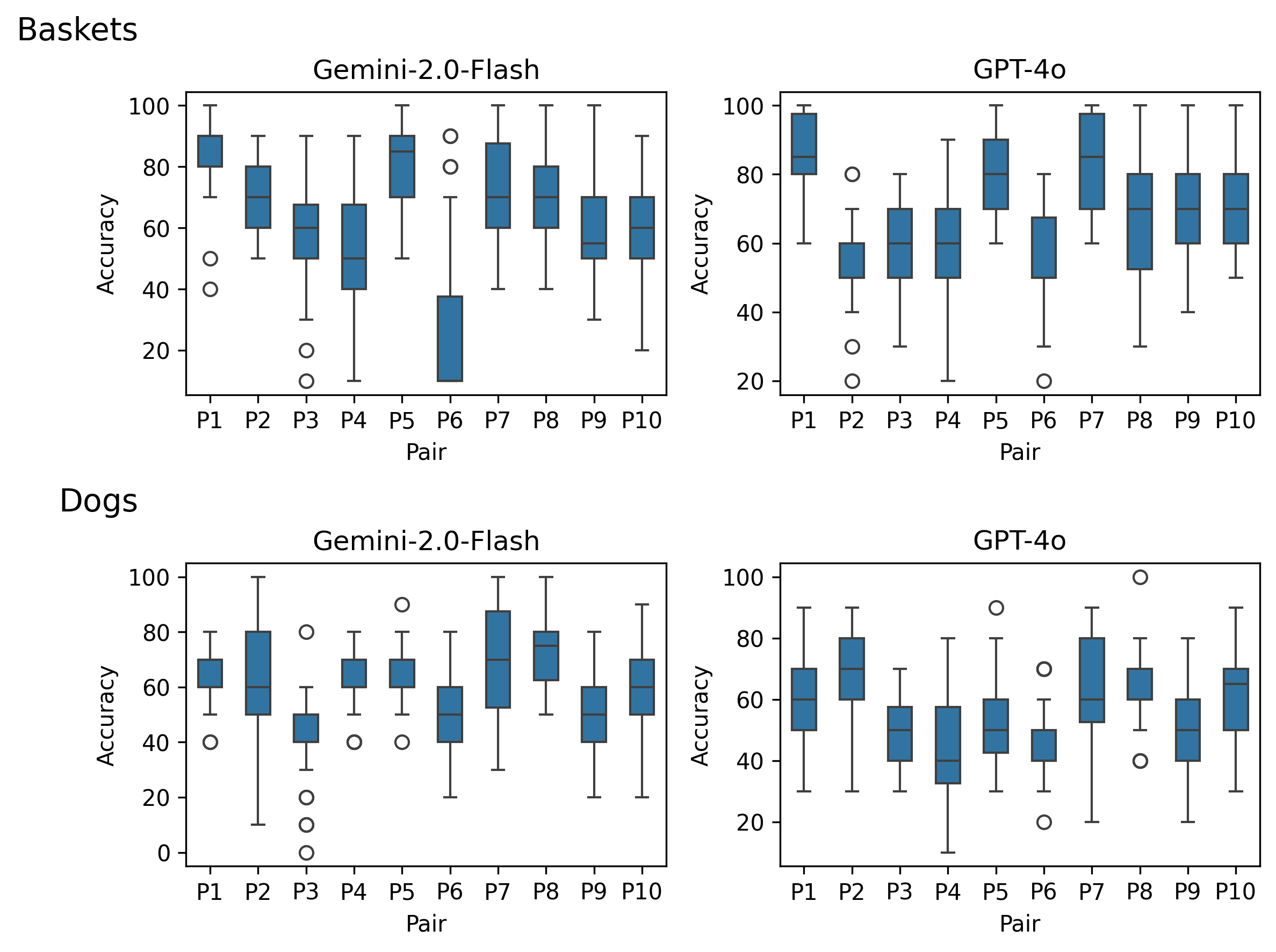}
    \caption[Round 1 accuracy across human pairs and object orderings]{Round 1 overhearing accuracy (\%) for Gemini-2.0-Flash (left) and GPT-4o (right), using baskets (top) or dogs (bottom). Each box summarizes 30 differently ordered image grids for one human pair (P1--P10). The box edges mark the 25th and 75th percentiles, the center line marks the median, the whiskers span the non-outlying runs, and open circles mark outliers.}
    \label{fig:R1_30_runs_accu_boxplot}
\end{figure}

Figure~\ref{fig:R1_30_runs_accu_boxplot} shows substantial performance variation of model performance 
with dialogue from different pairs of people and different object orderings.

We use the difference between the 25th and 75th percentile of each boxplot as a proxy to measure performance variations and find that for the baskets (dogs) datasets, there is at least a 10.0\% (10.0\%) 
difference in these percentiles, with an average difference of 21.5\% (18.5\%). 

Furthermore, both models perform better on some pairs' conversations than others. For example, GPT-4o performs better with human Pair 1 than Pair 2 for their R1 conversations about baskets, with a significant difference between the means of 32.0\% (\textit{p} < 0.001). See Table~\ref{tab:meanDifferencesAcrossPairsOnR1} in Appendix~\ref{app:meanDifferenceAcrossPairs} for exhaustive pairwise comparison across pairs.

We hypothesize that 
these performance variations may be caused by different levels of information density in transcripts of different human pairs. However, we find no significant correlation between the average model performance and five proxy features we use, 
namely, number of words, number of sentences, number of utterances, number of director turns, and number of matcher turns. See Table~\ref{tab:correlationAnalysesAvgPerformanceVersusInfoDensity} in Appendix~\ref{app:meanDifferenceAcrossPairs} for details. We leave further analysis for future studies.

\section*{Chapter-Specific Limitations}

Due to resource constraints, our corpus is relatively small (80 dialogues from 10 pairs of human conversation partners). However, our corpus represents high-quality human-human spontaneous conversational data collected in a controlled experiment with a meaningful range of referential complexity (dogs and baskets) and without data contamination.

For the same reason, we were unable to include human baselines by conducting experiments with participants acting as overhearers for the same tasks. While we agree that this would have been ideal, we make no direct statistical comparisons between LVLMs and humans as overhearers in this chapter. We also note that the observations that human overhearers improve in efficiency over time, and yet perform more poorly than actual participants in the dialogue, is well established in existing psycholinguistic literature \cite{Schober1989,fox1999listening,tree2008overhearing,wilkes1992coordinating}.

Additionally, the non-deterministic nature of large vision-language models (LVLMs) introduces challenges for evaluation; while we ran each experiment five times to reduce variability, further repetitions might yield different results.

Our study also does not exhaustively cover all existing LVLMs---particularly some open-weight models that may perform well on these tasks---but we believe the models we selected are representative of the current state-of-the-art.

\beginchapterappendix

\finishchapterappendix
\clearpaperprefix

\setpaperprefix{p06:}
\chapter[When Seeing Is Not Enough: Benchmarking Interactive Visual Grounding in LVLMs]{When Seeing Is Not Enough: Benchmarking Interactive \mbox{Visual} Grounding in LVLMs}
\label{ch:interactive-visual-grounding}



\section{Interactive Visual Grounding}\label{sec:interactive_vg}

\begin{figure*}[!htbp]
    \centering    \includegraphics[width=1\linewidth]{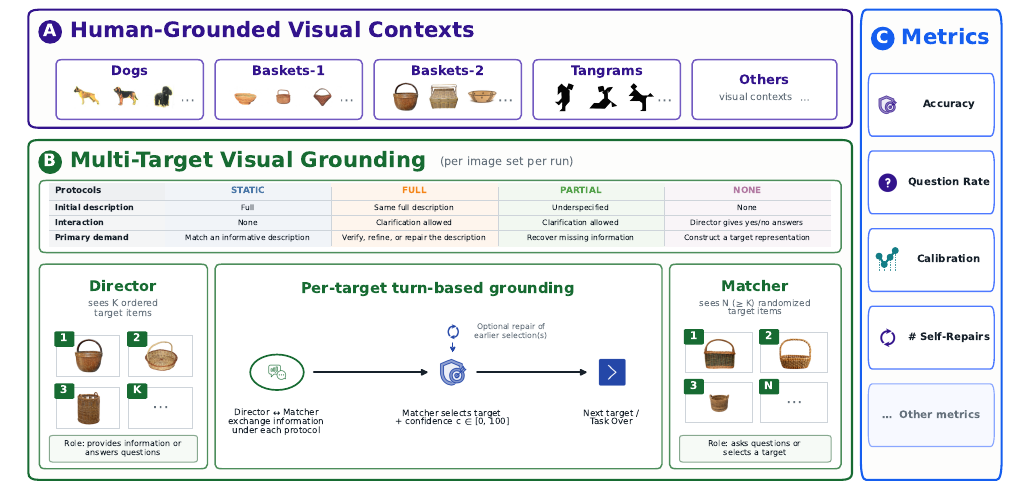}
    \caption[Interactive visual grounding contexts, protocols, and metrics]{(A) The test uses dogs, two basket sets, and tangrams. (B) For each item in the Director's ordered target set, the Matcher chooses from a separate, shuffled candidate grid. Static gives a full description with no questions, Full allows questions after the same description, Partial starts with an underspecified description, and None starts without a description and limits the Director to yes/no/unclear answers. (C) Metrics track correct matches, questions per item, agreement between confidence and accuracy, and revisions of earlier selections.}
    \label{fig:methodology}
\end{figure*}

Figure~\ref{fig:methodology} visualizes our proposed evaluation framework, connecting the visual contexts (Panel A), multi-target visual grounding (Panel B), and evaluation metrics (Panel C). This section details the core designs for the overall task, the interaction protocols, and the evaluation metrics. 

\paragraph{Task Formalization} A \emph{Director} sees an ordered target set $D=(d_1,\ldots,d_k)$; a \emph{Matcher} sees a separately indexed candidate set $M=(m_1,\ldots,m_n)$ containing the targets and possibly additional distractors. The players do not see each other's view, and indices are randomized independently.

For each target position $j$, the players exchange utterances until the Matcher selects $\hat{d}_j\in M$. The Matcher may first ask clarification questions and may later revise a selection. The final output is the ordered sequence $\hat{D}=(\hat{d}_1,\ldots,\hat{d}_k)$. Thus, the task adds clarification, cross-turn integration, and revision to one-shot matching under partial observability \cite{Clark1986}.

\paragraph{Interaction Protocols}
We instantiate four protocols that vary how much target information is provided upfront and how much the Matcher must acquire through interaction.

In \staticprotocol{}, the Matcher receives one full human-produced target description at a time and selects without interaction. 
\fullprotocol{} provides the same description but permits optional follow-up questions, testing whether clarification can verify, refine, or repair an initially informative input. ``Full'' means that the description comes from a high-accuracy human dialogue and is therefore expected to be sufficiently informative, not that it exhaustively specifies the target. \partialprotocol{} instead begins with an underspecified attribute, requiring the Matcher to seek missing information. \oracleprotocol{} provides no initial description; the Director returns only yes/no/unclear answers, so the Matcher must decide what to request and construct a target representation through questions \cite{Vries2017CVPR}. Together, the protocols progress from matching an informative description (\staticprotocol{}) to optional clarification (\fullprotocol{}), recovery from underspecification (\partialprotocol{}), and fully question-driven grounding (\oracleprotocol{}).

A description drawn from a high-performing human dialogue may still leave an LVLM or even another human uncertain or with an incorrect prediction, motivating optional interaction even in the \fullprotocol{} condition.

\paragraph{Evaluation Metrics} 

We primarily consider \textbf{accuracy} and \textbf{question rate} as our main metrics, reflecting models' visual matching ability and tendency to seek information in interactive settings. Accuracy is the percentage of correctly matched items within a task round. Question rate is the average number of questions asked per item; by definition, it is 0 under \staticprotocol{}. As a baseline, random accuracy is $1/n$ for a Matcher view with $n$ candidates.

We also analyze \textbf{calibration} to assess whether models know when they have enough information to make a selection. Each Matcher is prompted to report a confidence score with its final selection, and we compare these stated confidence scores against empirical accuracy using calibration plots.\footnote{We also compute Expected Calibration Error (ECE), which is strongly correlated with accuracy in our setting (Spearman's $\rho=-0.96$), making it less informative as a separate measure of calibration. See Appendix~\ref{app:ece} for details.} 

Finally, we consider \textbf{self-repairs} as a secondary behavioral signal. Self-repairs occur when a Matcher revises an earlier selection after receiving additional information, indicating whether models can recognize and correct earlier grounding decisions during interaction.

\section*{Chapter-Specific Limitations}

\paragraph{Simulated Directors and Director Dependence.} We use simulated rather than human Directors for scale and experimental control. Repeating \fullprotocol{} and \partialprotocol{} with Gemini-3.1-Flash produces highly stable Matcher rankings, reducing concern that the main conclusions are specific to GPT-5.4. That said, this robustness check does not establish equivalence to human Directors, and individual model--protocol outcomes can still vary with the Director.

\paragraph{Attribution.} The four protocols vary how much information must be acquired interactively. They are designed to create a controlled way to separate visual matching from information seeking and question-driven grounding, but do not uniquely isolate question selection, answer integration, dialogue memory, and visual matching etc. Our claim is also limited: these protocols increase the need for information seeking and synthesis beyond static visual matching, rather than attributing each failure to one precise subcomponent, which we leave to future studies.

\paragraph{Visual Context Coverage.} The main testbed contains four object-level contexts, and the face follow-up adds another fine-grained within-category setting. Neither covers cluttered scenes, spatial or relational grounding, or open-world visual search. Our conclusions therefore concern proactive interactive grounding in controlled, fine-grained matching contexts rather than visual grounding in all settings.

\paragraph{Constrained Interaction under {\oracleprotocol{}}.} The Director provides yes/no answers under \oracleprotocol{} to create a controlled information-seeking setting, following \citet{Vries2017CVPR}. Open-ended Director answers may support different questioning strategies and should be studied separately.

\beginchapterappendix

\finishchapterappendix
\clearpaperprefix

\chapter{Conclusion}

\clearpage
\phantomsection
\addcontentsline{toc}{chapter}{\bibname}
\bibliographystyle{acl_natbib}
\bibliography{references/thesis_references}

\end{document}